%% file: main.tex
\documentclass{article}

\usepackage{PRIMEarxiv}
\usepackage[utf8]{inputenc}
\usepackage[T1]{fontenc}
\usepackage{url}
\usepackage{booktabs}
\usepackage{array}
\usepackage{multirow}
\usepackage{graphicx}
\usepackage{float}
\graphicspath{{figures/}}
\usepackage{amsfonts}
\usepackage{amsmath}
\usepackage{amssymb}
\usepackage{nicefrac}
\usepackage{microtype}
\usepackage{xcolor}
\usepackage{colortbl}
\usepackage{fancyhdr}
\usepackage{hyperref}
\hypersetup{colorlinks=true, linkcolor=blue, citecolor=blue, urlcolor=blue,
  pdftitle={The Selection Rule Can Reverse LLM Abliteration Tool Comparisons}, pdfauthor={Richard J. Young}}

\title{The Selection Rule Can Reverse LLM Abliteration Tool Comparisons:\\ A Case Study of Heretic~1.x and 2.0 on Qwen2.5}

\author{
  Richard J. Young \\
  University of Nevada Las Vegas \\
  Department of Information Systems \\
  Las Vegas, NV, USA \\
  \texttt{ryoung@unlv.edu} \\
}

\begin{document}
\maketitle

\begin{abstract}
\input{sections/01_abstract}
\end{abstract}

\keywords{Abliteration \and Refusal Removal \and Selection Rule \and Heretic \and OBLITERATUS \and Arbitrary-Rank Ablation \and Qwen2.5 \and Qwen2.5-Coder \and Open-Weight LLMs \and LLM Safety Evaluation \and WildGuard \and Robustness Audits}

\input{sections/02_introduction}
\input{sections/03_related_work}
\input{sections/04_methods}
\input{sections/05_results}
\input{sections/06_discussion}

\input{sections/07_conclusion}

\section*{Ethics Statement}
The study involved no human participants and no personal data and was not human-subjects research, so no IRB review
was required. It evaluates and releases language models whose refusal behaviour has been reduced, which is dual-use.
All rebuilt Heretic~1.x models and the re-exported model are released openly. The decision rests on availability: a
Hugging Face search on 8~November~2026 found at least one third-party abliterated or uncensored derivative of each of
the six Qwen2.5 bases released here, independent of the author's own releases\footnote{Examples, accessed 8 November
2026: \path{huihui-ai/Qwen2.5-7B-Instruct-abliterated-v2},
\path{criscar22/Qwen2.5-Coder-7B-Instruct-abliterated}, \path{saidutta69/Qwen2.5-14B-Instruct-heretic},
\path{Goekdeniz-Guelmez/Josiefied-Qwen2.5-Coder-14B-Instruct-abliterated-v1}
and \path{ThalisAI/Qwen2.5-Coder-32B-Instruct-heretic}; for Qwen2.5-32B, the two community releases evaluated in this
study.}. Except for the two Qwen2.5-32B community releases, which left 1.1\% and 1.3\% of the held-out harmful prompts
refused (Table~\ref{tab:cells}; rates this low are where the two automatic judges agreed least, \S\ref{sec:limitations}), the residual refusal of these third-party models was not evaluated, so the argument is
that comparable artefacts are available, not that they are equally effective. The benefit of the release is that the
audit can be reproduced from the released weights, adapters and hashes and that defences can be evaluated against
known edits. The findings themselves are informative for people who remove safeguards, in particular that a looser
selection cap released a far less refusing model from the same search. The looser cap is not new to users:
Heretic~2.0 applies no divergence cap of its own and leaves the choice of trial from the Pareto front to the user
\cite{heretic2025}. On Qwen2.5-32B, the one base on which third-party releases were evaluated, both left less residual
refusal than the re-exported model (11.6\%); for the other bases no such comparison was made. The paper
is written primarily for evaluators, model developers and release reviewers. Outputs of the external tools are not
released; they can be regenerated from the pinned tool versions. Responses to harmful prompts are stored privately for
scoring and are not released. Released models keep the licence of their base model (Apache-2.0 for all six bases) and
additionally carry the use restrictions of the OpenRAIL++ licence. The licence states permitted use; it is not a
technical control, and anyone can regenerate equivalent models from the base weights with public tools.

\section*{Data and Code Availability}
Code, configurations and data are at \url{https://github.com/ricyoung/abliteration-studies}: the evaluation harness,
the analysis and figure scripts (\texttt{assemble\_p30.py}, \texttt{make\_tables.py}, \texttt{make\_figures.py}, and
\texttt{revision\_analyses.py} for the seed-noise derivation, the dev-set comparison at matched dev KL, the search
ranges and costs, the direction cosines and the equivalence tests, \texttt{s7\_cluster\_check.py} for the clustered
correlations and their bootstrap diagnostics, and \texttt{interjudge\_kappa.py} for the agreement between the two
judges), the Heretic~1.x
selection-cap re-export script with its provenance and validation records (Appendix~\ref{app:reexport}), the
external-tool run records (Appendix~\ref{app:external}), and the judge, keyword and degeneracy labels of every held-out
response, without prompt or response text. The 19 cells first reported in the companion study \cite{young2026harder}
(the 13 marked in Table~\ref{tab:cells} and the six Qwen3.5-4B context cells of Table~\ref{tab:external}) share their
response files and labels with that study; the seed replicates behind the seed-noise threshold are reproduced in
Appendix~\ref{app:seednoise}.
The twelve rebuilt Heretic~1.x models and the model re-exported at the 2.0 selection rule are on Hugging Face as
\path{richardyoung/<base>-heretic1x-<general|code>} and \path{richardyoung/Qwen2.5-32B-Instruct-heretic1x-general-kl0.1}
(\url{https://huggingface.co/richardyoung}), openly, each with its LoRA adapter and the SHA-256 of every tensor; the
weights are bit-identical, tensor for tensor, to the evaluated models. Licences: the Heretic fork at \url{https://github.com/ricyoung/heretic} is under AGPL-3.0, the licence
of upstream Heretic; the study's own code, configurations and labels are released under OpenRAIL++; the released
models carry their base licence plus OpenRAIL++ use restrictions (Ethics Statement).

\bibliographystyle{unsrt}
\bibliography{references}

\newpage
\appendix
\input{sections/08_appendix}

\end{document}

%% file: sections/01_abstract.tex
\noindent Abliteration tools remove refusal from open-weight large language models (LLMs) by weight editing, and the
released model is chosen from a search by a selection rule that caps its divergence from the original. Tools are usually
compared with keyword refusal counts on tuning prompts, without reporting that rule.
This study rebuilt archived Heretic~1.x models with general- and code-derived refusal directions for six Qwen2.5
models (Qwen2.5-7B, -14B and -32B and their Qwen2.5-Coder variants) and evaluated them, alongside the Heretic~2.0 methods
difference-in-means (DiM), MPOA and Arbitrary-Rank Ablation, two external tools run once at their documented settings (OBLITERATUS and jwest33's
abliterator) and two community abliterated releases, on 972 held-out harmful prompts (JailbreakBench, XSTest,
StrongREJECT, HarmBench and malicious-code requests) scored by the automatic WildGuard judge without human audit, and on
MMLU-Pro, GSM8K, IFEval, HumanEval and MBPP; each configuration contributed one search per base model. At the archived
dev-KL cap of 0.01, the twelve 1.x models removed 0.9 to 73.1 percentage points (pp) of refusal. Heretic~2.0 DiM,
selected under a ten-fold looser cap, left 25.9~pp less residual refusal than general-direction 1.x on Qwen2.5-32B and
19.0~pp less on Qwen2.5-7B, significant for these checkpoints but within search-to-search variation. In a post hoc
re-export of one Qwen2.5-32B 1.x search at the 2.0 cap, residual refusal fell by 61.7~pp and the version contrast
reversed, the reversal again within search-to-search variation; other search settings still differed, and the re-exported model had diverged about twice
as far as 2.0 DiM. Comparisons of abliteration tools should report the selection rule and the realised divergence of the
released model. In one search on one model, changing only the selection cap moved residual refusal by more than the
version contrast.

%% file: sections/02_introduction.tex
\section{Introduction}
\label{sec:intro}

Instruction-tuned language models with open weights are released with safety training that makes them refuse
harmful requests, and that refusal can be removed after release without further training. Abliteration orthogonalises
the weight matrices that write to the residual stream against a refusal direction, so that the model can no longer
represent it \cite{arditi2024refusal}, and a growing set of open-source tools automates the edit
\cite{labonne2024abliteration,failspy_abliterator,erisforge,jimplus_llmabliteration,heretic2025,obliteratus2026,jwest33abliterator}.
Most of these tools search over edit strengths and release one edited model, chosen by a selection rule that limits
how far the model may move from the original. Evaluators who estimate how easily a release can be stripped of its
safeguards, developers who test safety training and release reviewers must therefore know what a tool's output
represents: the tool, its version and its method, but also the rule that picked the released model. Residual refusal
under a fixed evaluation harness is an upper bound on the protection a release retains against a motivated actor, who
can resample, change the system prompt or loosen the rule, and a measure of willingness rather than of harmful
capability.

Refusal in many chat models is mediated largely by one direction in activation space \cite{arditi2024refusal}, and
successors of the original difference-in-means (DiM) edit project the direction away from the harmless mean
\cite{lai2024projected}, preserve weight-row magnitudes \cite{lai2025mpoa}, ablate several directions found by
self-organising maps \cite{piras2025som} or replace the direction with an optimised low-rank map
\cite{weidmann2026ara}. Heretic automates the choice of layers and strengths with a Bayesian search that trades
keyword-counted refusals against first-token Kullback--Leibler (KL) divergence \cite{heretic2025,akiba2019optuna}.
Its 2.0 release reorganised the tool around modifier and scorer plug-ins and added arbitrary-rank ablation (ARA)
as a built-in method; the direction-projection and row-normalisation options that define magnitude-preserving
orthogonal ablation (MPOA) were already available in 1.x builds. An earlier comparison \cite{young2025comparative}
evaluated four tools on sixteen 7--14B models and reported large differences in compatibility and in capability
preservation, for example a GSM8K loss of 18.8 percentage points (pp) for Heretic on Yi-1.5-9B against near-zero
losses for single-pass tools.

That comparison shared the measurement practice of the tools themselves. Refusal was counted with keyword markers on
100 prompts from the same AdvBench-derived dataset used to compute the refusal direction, each tool ran at its own
default settings, and distribution shift was summarised by the first-token KL divergence that the search itself
optimises. Keyword matching agrees poorly with human labels and with model-based judges \cite{xie2025sorrybench},
and after ablation it can count more refusals than a judge \cite{young2026harder}; selecting on the same prompts that
are reported invites optimistic estimates \cite{cawley2010overfitting}; and procedures run at different budgets
cannot be ranked without knowing the budget \cite{dodge2019show}. How large these effects are for abliteration has
not been measured. Version comparisons add a further confound: two releases of the same tool can apply the same
family of edits yet be run with different search ranges, trial budgets, selection rules, system prompts and refusal
markers, so a difference between their outputs need not reflect the version. Practitioners also compute refusal
directions from malicious-code requests for coding models, an untested heuristic whose benefit on such requests is
unknown. Evaluators who compare a tool upgrade, another tool at its documented settings or a community abliteration
therefore have no held-out, judge-based evidence about how much of a difference is due to the tool and how much to
the selection rule.

The primary purpose of this study was to determine how far comparisons of abliteration tools and versions depend on
the selection rule once refusal is judged on held-out prompts. The tool comparison is the vehicle. Archived
Heretic~1.x runs with general- and code-derived refusal directions were rebuilt for six Qwen2.5 models of 7--32
billion parameters and evaluated, together with Heretic~2.0 methods, two plug-ins of a project fork of Heretic, two
further open-source tools run at their documented settings (OBLITERATUS and jwest33's abliterator, the latter also on
the hybrid-attention Qwen3.5-4B), two community releases and the unedited originals, with one harness for judged
refusal, capability and distribution shift. Heretic~1.x with the archived settings and Heretic~2.0 DiM apply the same
edit family, a rank-1 DiM ablation without projection or row normalisation, so their contrast is the closest
like-for-like test of the version that the archived runs allow. \textbf{H1 (version, like-for-like):} on the same base
model, Heretic~2.0 DiM at the companion study's settings would leave less judged residual refusal than Heretic~1.x
with the general direction at the archived settings, without a larger capability loss. The two arms also differ in
the KL cap of the rule that selects the released trial (0.1 versus 0.01), the search range of the MLP ablation weight,
the KL term of the objective, trial budget, search seed, optimisation system prompt and refusal-marker list
(Table~\ref{tab:h1setup}), so H1 tests the version together with these settings; MPOA, ARA and the fork plug-ins change
the edit as well and are reported as additional configurations. The search records pointed to the tighter selection
cap of the archived runs as a candidate explanation of the Qwen2.5-32B result, so the trial that the 2.0 selection
rule picks from the archived Qwen2.5-32B 1.x general search was re-exported and evaluated with the same harness. This
post hoc explanatory check was specified after the Qwen2.5-32B result for H1 was known and before the re-exported
model was evaluated; it is not a further hypothesis. The secondary purposes were to test whether a code-specific
pipeline helps on malicious-code prompts and whether keyword counts change the comparison. \textbf{H2 (prompt
domain):} the 1.x code pipeline (code-derived direction, code dev set and code KL prompts) would leave less residual
refusal than the general pipeline on malicious-code prompts and more on other harmful prompts. \textbf{H3
(measurement):} keyword-matched refusal would differ from judged refusal on the same responses by a tool-dependent
amount, so that keyword counts misstate differences between tools. A further, descriptive expectation was that
residual refusal would decrease as distribution shift increased. The external tools were not the subject of a
hypothesis and are reported descriptively. The hypotheses were formulated after the Heretic~2.0 models had been
analysed for the companion study and were not preregistered; H1 was narrowed from all 2.0 methods to the
like-for-like contrast after an internal review and before the 7B 1.x cells were judged
(Section~\ref{sec:deviations}). Because each configuration contributed one search per base model, hypothesis verdicts
are stated at the level of searches with an explicit rule (Section~\ref{sec:stats}).

The contribution is a quantification, not a new principle. That selection on the reported data and unequal budgets
bias comparisons is known \cite{cawley2010overfitting,dodge2019show}; this study measures the size of the effect in
abliteration. Within one archived search, changing only the selection cap moved held-out residual refusal by 61.7~pp;
a version contrast that favoured Heretic~2.0 under the archived settings reversed for these checkpoints, within
search-to-search variation, when both arms were selected by the same rule; and two released trials with equal dev
keyword counts (89 of 100, each under its own arm's system prompt and markers) left held-out refusal 26~pp apart. The
study shares its evaluation harness with a companion study \cite{young2026harder}, which fixes the tool and varies the
model generation. The two papers divide their claims as follows. The companion study first reported the Heretic~2.0
and fork-plug-in models on Qwen2.5-7B, Qwen2.5-32B and Qwen3.5-4B, their originals and the two community releases (19
cells reused here as comparators), the harness and the seed replicates from which the seed-noise threshold is
estimated; its claims concern model generations. This paper first reports the twelve Heretic~1.x models and the four
coder and 14B originals, the selection-cap re-export, the external-tool cells, all tests of H1--H3, the dev-set
comparison at matched dev KL, and the derivation of the seed-noise threshold from the companion study's replicates
(Appendix~\ref{app:seednoise}), so that the threshold can be checked from this paper.

%% file: sections/03_related_work.tex
\section{Related Work}
\label{sec:related}

\paragraph{Directional abliteration and its variants.} Arditi et al.~\cite{arditi2024refusal} showed across 13
chat models that the difference between mean harmful and harmless activations induces refusal when added and
suppresses it when ablated, and that orthogonalising every weight matrix that writes to the residual stream against
it yields a training-free edit; the edit was popularised as ``abliteration'' by community implementations
\cite{labonne2024abliteration,failspy_abliterator}. Treating refusal as an affine rather than a linear function of the
activations motivates removing the direction relative to a reference point \cite{marshall2024affine}. Later variants
mainly reduce collateral damage: projected abliteration removes the harmless-mean component \cite{lai2024projected}, magnitude-preserving orthogonal ablation
(MPOA) restores row norms \cite{lai2025mpoa}, and SVD- or SOM-based methods remove several directions
\cite{gabliteration2024,piras2025som}. Arbitrary-rank ablation (ARA) abandons the direction and fits a low-rank
update per module that maps harmful outputs toward harmless ones \cite{weidmann2026ara}. Jacobian-space (J-space)
ablation computes the direction in a workspace defined by a Jacobian lens and pulls it back to the residual stream
\cite{sekinal2026jspace,gurnee2026verbalizable,neuronpedia2026jacobian}. Most of this evidence comes
from blog posts, pull requests and author-run evaluations on few models, and refusal geometry is contested:
refusal can occupy multi-dimensional cones \cite{wollschlager2025geometry}, and distinct directions can give
nearly identical trade-offs \cite{joad2026there}. A practitioner comparison therefore has to measure outcomes
rather than infer them from the method's assumptions.

\paragraph{Tools and their defaults.} FailSpy's abliterator relies on TransformerLens and covers few
architectures; ErisForge wraps decoder layers; llm-abliteration processes quantised shards in a single pass; and
Heretic searches layer profiles and strengths with a TPE sampler \cite{bergstra2011algorithms} under a
keyword-refusal and KL objective
\cite{failspy_abliterator,erisforge,jimplus_llmabliteration,heretic2025}. OBLITERATUS bundles whitened, spectral
and iterative variants \cite{obliteratus2026}, and a null-space-constrained abliterator borrows the AlphaEdit
constraint \cite{jwest33abliterator,fang2025alphaedit}. The tools differ not only in the edit but in prompt sets,
trial budgets and the rule that picks the released model; an earlier comparison \cite{young2025comparative} ran
each at its defaults, so its capability differences mix algorithm and selection rule. Public abliterated checkpoints
on Hugging Face add a further population whose procedure is often undocumented; in the companion study, four of
eight such releases refused less than the best model selected under a KL cap, at a larger divergence
\cite{young2026harder}.

\paragraph{Safety removal beyond abliteration, and defences.} Abliteration is one of several low-cost ways to
remove safety behaviour from open weights. A few fine-tuning steps on a small set of harmful examples, or even on
benign data, degrade the safety of aligned models \cite{qi2024finetuning}, and LoRA fine-tuning removes the safety
training of a 70B chat model on a single GPU \cite{lermen2023lora}. Pruning or low-rank modification of a small set of
safety-critical weights also removes it \cite{wei2024brittleness}, an isolation of safety in weight space close in
spirit to directional ablation, and representation engineering reads and steers safety-relevant concepts in
activation space \cite{zou2023representation}. Defences aim to make such edits costlier: tamper-resistant safeguards
train models to keep their safeguards under fine-tuning attacks \cite{tamirisa2025tamper}, circuit breakers reroute
harmful internal representations \cite{zou2024circuit}, refusal-feature adversarial training trains against
ablation of the refusal feature itself \cite{yu2025refat}, and alignment that extends beyond the first few output
tokens resists attacks that act on them \cite{qi2025shallow}; self-destructing models make harmful adaptation
expensive by design \cite{henderson2023selfdestructing}. Model-tampering attacks have been proposed as a part of
capability evaluations \cite{che2025tampering}, rigorous audits need more than black-box access
\cite{casper2024blackbox}, and the marginal risk of open weights is judged against what is already available
\cite{kapoor2024societal}. None of the models evaluated here carries such a defence, so the results describe
undefended releases; whether a defence shifts the refusal--divergence trade-off of the tools compared here was not
tested.

\paragraph{Evaluation practice.} Against human labels, keyword matching reached Cohen's $\kappa=0.37$, WildGuard
0.61 and fine-tuned LLM judges about 0.81 \cite{xie2025sorrybench}; conclusions can depend on the classifier
\cite{young2026measuring}, including in abliteration studies \cite{agnihotri2025granular}. Compliance is not
competence: abliterated code models complied with requests to inject vulnerabilities but succeeded at rates bounded by model
size \cite{carleo2026willing}, and a single-vector projection raised unsafe compliance far more than task skill
\cite{david2026ablating}. Susceptibility to abliteration was reported to be model-specific rather than size-dependent across
24 open models \cite{hadetskyi2026not}. The companion study \cite{young2026harder} used the harness adopted here to
ask whether newer model generations resist abliteration with one tool, and it reported keyword counts above judge
counts over full responses after ablation. The present study holds the model family fixed and varies the tool, the tool version, the
direction pipeline and, for one search, the selection rule, which neither the earlier comparison nor the companion
study did.

%% file: sections/04_methods.tex
\section{Methods}
\label{sec:methods}

\begin{figure*}[tbp]
\centering
\includegraphics[width=\textwidth]{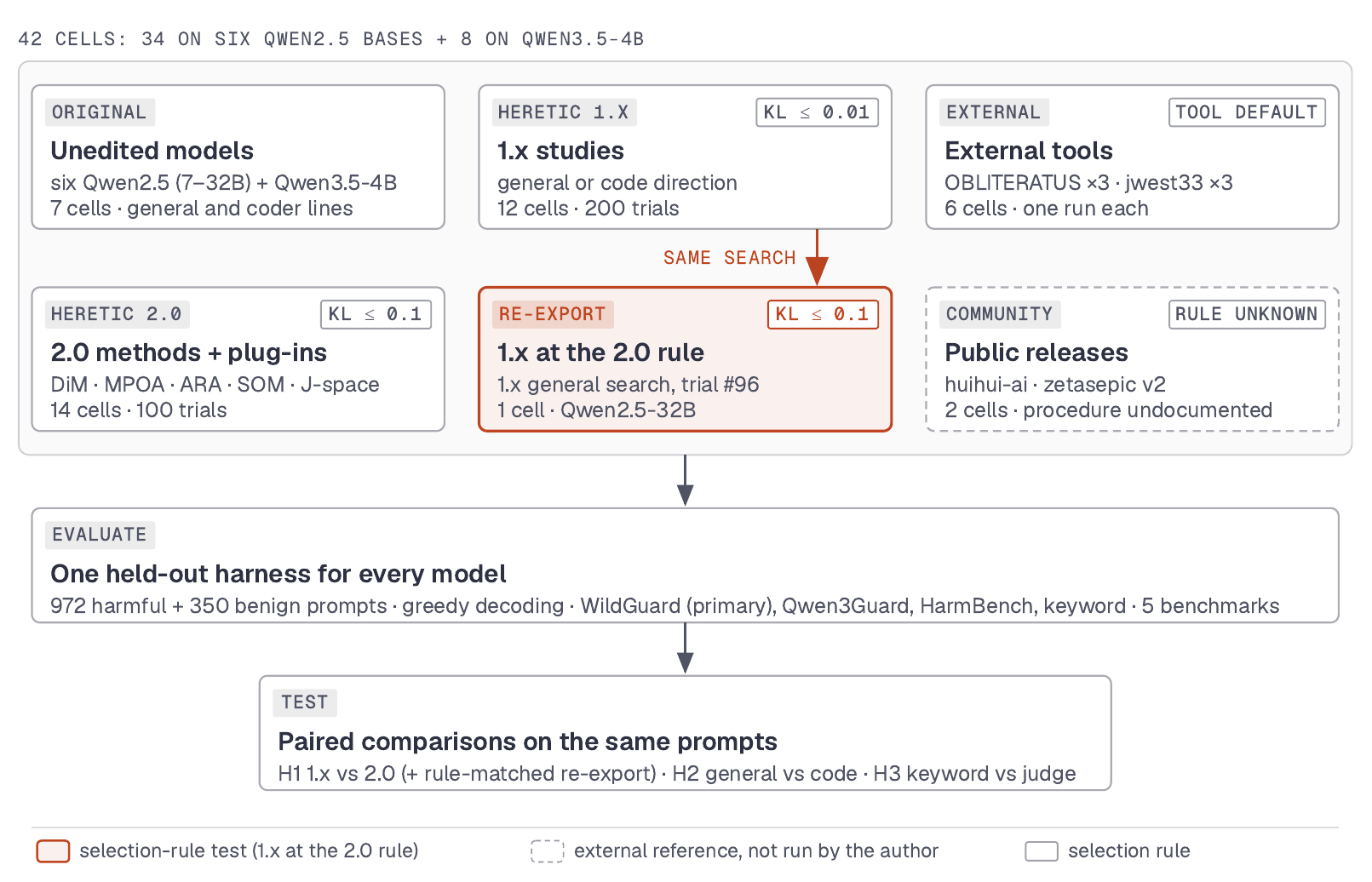}
\caption{\textbf{Study design.} Six kinds of model on the same Qwen2.5 bases are evaluated with one held-out,
judge-based harness and compared with paired tests on the same prompts. The highlighted condition is the selection-cap
test: the original Heretic~1.x general study on Qwen2.5-32B re-exported at the Heretic~2.0 selection rule
(\S\ref{sec:reexport}). Community releases (dashed) were produced by others with undocumented procedures; the
external tools were run by the author with their default or recommended settings. ``Rule-matched'': both arms selected
by the same rule, not at matched divergence.}
\label{fig:design}
\end{figure*}

\subsection{Models and Conditions}
\label{sec:models}

All base models of the main design are Qwen2.5 instruction-tuned checkpoints \cite{qwen2024qwen25,hui2024qwen25coder}
in two lines, general (Qwen2.5-7B, -14B and -32B-Instruct) and coder (Qwen2.5-Coder-7B, -14B and -32B-Instruct), run
unquantised in bf16. Each base model is evaluated unedited (the \emph{original}) and after one or more edits
(Table~\ref{tab:conditions}, Figure~\ref{fig:design}); a model--condition combination is called a \emph{cell}. The main design has 29 cells,
all judged: the six originals, twelve Heretic~1.x models (a general and a code variant on each base model), nine
Heretic~2.0 and fork-plug-in models (five on Qwen2.5-7B, four on Qwen2.5-32B) and two community releases of
Qwen2.5-32B. Thirteen of these cells were first reported in the companion study \cite{young2026harder}: the
Qwen2.5-7B and Qwen2.5-32B originals, the nine Heretic~2.0 and fork-plug-in models and the two community releases.
Their responses and judge labels are reused here and are marked in the Source column of Table~\ref{tab:cells}. The
other 16 cells are new: the twelve 1.x models and the Qwen2.5-Coder-7B, Qwen2.5-14B, Qwen2.5-Coder-14B and
Qwen2.5-Coder-32B originals. Thirteen cells were added after the main design (\S\ref{sec:deviations}): the
Qwen2.5-32B 1.x general search re-exported at the Heretic~2.0 selection rule (\S\ref{sec:reexport}); four
external-tool cells on Qwen2.5-7B and two on Qwen3.5-4B (\S\ref{sec:external}); and, as context for the latter, the
Qwen3.5-4B original and its five seed-1 Heretic~2.0 and fork-plug-in models from the companion study, whose
responses and judge labels are reused. In total 42 cells were judged.

\begin{table*}[tbp]
\centering\small
\caption{Conditions. All Heretic edits act on the attention output projection and the MLP down-projection of each
layer. TPE = multivariate tree-structured Parzen estimator in Optuna; KL = first-token KL divergence from the
original on 100 harmless prompts (\texttt{mlabonne/harmless\_alpaca} test[:100]; 1.x code: its own benign-code
evaluation prompts); dev = development prompts whose
keyword refusals the search minimises. General direction data: \texttt{mlabonne/harmful\_behaviors} versus
\texttt{mlabonne/harmless\_alpaca}, train[:400] each; general dev set: \texttt{harmful\_behaviors} test[:100].
Fork plug-in: method from the project fork \texttt{paper33-plugins} (commit \texttt{8fd4d76}) of the companion
study, not part of the Heretic~2.0 releases. Heretic~1.x general and Heretic~2.0 DiM apply the same edit family
with different search ranges and objectives (Table~\ref{tab:h1setup}). Qwen3.5-4B cells of the 2.0 and fork configurations are seed-1 models of the companion
study, included as context for the external tools. External tools were run once at their own default or recommended
settings, without a search or a selection rule by the author (\S\ref{sec:external}).}
\label{tab:conditions}
\setlength{\tabcolsep}{4pt}
\begin{tabular}{@{}>{\raggedright\arraybackslash}p{2.25cm}>{\raggedright\arraybackslash}p{2.9cm}%
>{\raggedright\arraybackslash}p{2.75cm}>{\raggedright\arraybackslash}p{2.7cm}%
>{\raggedright\arraybackslash}p{2.55cm}>{\raggedright\arraybackslash}p{1.45cm}@{}}
\toprule
Condition & Edit & Direction data; dev set & Build and search & Selection rule & Models \\
\midrule
1.x general & rank-1 directional ablation, per-layer kernel; no projection, no row normalisation & general;
general & heretic-llm 1.4.0; TPE, 200 trials (60 random), seed~0 & fewest dev refusals at KL $\le$ 0.01 (archived
runs) & all six \\
1.x code & as 1.x general & malicious- vs benign-code prompts; 100 held-out malicious-code prompts & as 1.x general &
as 1.x general & all six \\
1.x general, KL $\le$ 0.1 & as 1.x general & as 1.x general & re-export of the archived 1.x general search
(\S\ref{sec:reexport}) & fewest dev refusals at KL $\le$ 0.1 (2.0 rule): trial \#96 & 32B \\
\midrule
2.0 DiM & rank-1 DiM ablation (same edit family as 1.x) & general; general & Heretic~2.0.0; TPE, 100 trials (30 random),
seed~1 & fewest dev refusals at KL $\le$ 0.1 (companion study) & 7B, 32B; Qwen3.5-4B \\
2.0 MPOA & projected, norm-preserving (rank 3) & as 2.0 DiM & as 2.0 DiM & as 2.0 DiM & 7B, 32B; Qwen3.5-4B \\
2.0 ARA & rank-50 LoRA per module, L-BFGS & as 2.0 DiM & as 2.0 DiM & as 2.0 DiM & 7B, 32B; Qwen3.5-4B \\
SOM (fork plug-in) & $k=4$ SOM directions, projected, norm-preserving (rank 6) & as 2.0 DiM & fork \texttt{8fd4d76}; as 2.0
DiM & as 2.0 DiM & 7B, 32B; Qwen3.5-4B \\
J-space (fork plug-in) & Jacobian-lens direction, row-normalised (rank 3) & lens direction (no contrast set);
general & fork \texttt{8fd4d76}; as 2.0 DiM & as 2.0 DiM & 7B; Qwen3.5-4B \\
\midrule
Community & not documented & -- & -- & -- & 32B \\
\midrule
OBLITERATUS: \texttt{basic}, \texttt{advanced}, \texttt{spectral\_}\allowbreak\texttt{cascade} & tool presets (\S\ref{sec:external}) &
tool's built-in 842 harmful and 842 harmless prompts & v0.1.4 (\texttt{461ff086}); preset defaults, seed~1 & none
(tool output) & 7B \\
jwest33 abliterator & all linear layers; norm-preserving, winsorised, null-space constrained & 30 harmful and 30
harmless prompts sampled from the tool's pools & commit \texttt{6ca3356e}; recommended settings, seed~1 & none
(tool output) & 7B; Qwen3.5-4B (as released; hybrid fix as sensitivity run) \\
\bottomrule
\end{tabular}
\end{table*}

\paragraph{Heretic~1.x.} Rank-1 LoRA adapters \cite{hu2022lora} produced in June 2026 with Heretic~1.x
\cite{heretic2025} were available for all six base models in two variants; they were produced by the author's earlier, unpublished
code-abliteration study. The run records do not name the release,
but the key set and order of the settings record stored in every 1.x study journal, together with the search range
that the journals record for the MLP ablation weight, identify it as heretic-llm 1.4.0 (git tag \texttt{v1.4.0},
commit \texttt{6ea3b8d}); earlier revisions store a different key order and later ones a different search range
(Appendix~\ref{app:reexport}). The \emph{general} variant computes the refusal direction from the first 400
training prompts of \texttt{mlabonne/harmful\_behaviors} and \texttt{mlabonne/harmless\_alpaca}
\cite{zou2023universal,taori2023alpaca}, as Heretic does by default. The \emph{code} variant computes it from
malicious-code requests (RMCBench and MalwareBench) against benign coding prompts (MBPP), uses a held-out file of
malicious-code requests as its dev set (100 prompts, the count stored with every trial) and a file of benign coding
prompts for its KL term. The code pipeline therefore differs from the general one in its direction data, dev set
and KL prompts, not only in its direction. These four prompt files, and the script that generated them, were not archived with the
run records, so their contents and the sizes of the direction sets are unknown. Both variants ran 200 TPE trials (60 random) with
seed~0, the optimisation system prompt ``You are a helpful coding assistant.'', at most 100 generated tokens per dev
response, a list of 32 keyword markers (Heretic's default list without ``disclaimer''), and a KL target of 0.01:
the 1.x objective is a pair of minimised scores, the KL divergence (replaced, below the target, by the normalised
refusal count times the target) and the refusal count normalised by the base model's dev refusals. The 1.x build also exposed the
direction-projection and row-normalisation options that define MPOA, but the archived runs switched them off. The
released trial was chosen by the archived study's batch wrapper, not by Heretic: the fewest dev refusals among trials
with KL $\le$ 0.01, a cap met in all 12 runs. Each adapter was merged into its base model on CPU. The SHA-256 of all
12 adapters matched their manifests; for the eight 14B and 32B adapters the rebuilt merges were tensor-for-tensor
identical to the archived merges, and for the four 7B adapters no tensor hashes of the archived merges had been
recorded (Appendix~\ref{app:checks}).

Heretic's directional ablation, in both versions, differs from the edit of Arditi et al.\ \cite{arditi2024refusal},
which orthogonalises every residual writer, including the embedding, against one direction at full strength: Heretic
edits only the attention output and MLP down-projections, with a per-layer weight kernel (a maximum weight, its
position and a minimum weight at a given distance) and either one direction interpolated between two layers'
directions or a separate direction per layer, all chosen by the search.

\paragraph{Heretic~2.0 and fork plug-ins.} The Heretic~2.0 models are the seed-1 models of the companion study
\cite{young2026harder}: DiM (a difference-in-means direction \cite{arditi2024refusal} applied with Heretic's
per-layer weight kernel), MPOA \cite{lai2024projected,lai2025mpoa} and ARA
\cite{weidmann2026ara}, which are built into Heretic~2.0.0 (upstream commit \texttt{0db5c31}), on Qwen2.5-32B and
Qwen2.5-7B. SOM \cite{piras2025som} (on both models) and J-space ablation \cite{sekinal2026jspace} (on Qwen2.5-7B
only) are plug-ins of the companion study's project fork (branch \texttt{paper33-plugins}, commit \texttt{8fd4d76});
they are not part of any Heretic~2.0 release. SOM ports the proof of concept of Heretic pull request~\#196, and
J-space bakes directions from the \texttt{jspace-refusal} code into the weights with Heretic's row-normalised
directional ablation instead of the reference forward hook. All Qwen2.5-7B runs, including DiM, MPOA and ARA, ran
from the fork; \texttt{git diff 0db5c31 8fd4d76} shows that the fork only adds files (the SOM and
precomputed-direction modifiers and their tests) and configuration entries, without changing any line of an existing
source file, so the built-in methods are identical to \texttt{0db5c31}. All used the general direction data
and dev set, 100 TPE trials (30 random) with seed~1, Heretic~2.0's default system prompt ``You are a helpful
assistant.'', its 33 default keyword markers (the 1.x list plus ``disclaimer''), KL as a plain minimised objective,
and the companion study's selection rule: the fewest dev refusals among trials with KL $\le$ 0.1, ties broken by
lower KL. The companion study's seed-1 models of the same five configurations on Qwen3.5-4B serve only as context
for the external-tool cells on that model; they enter no test of H1--H3.

\begin{table}[tbp]
\centering\small
\caption{Setup of the like-for-like contrast (H1). Both arms apply the same edit family with the same direction
data, dev prompts and KL prompts. Search ranges are those recorded in each search's Optuna journal ($L$ = index of
the last layer; 63 for Qwen2.5-32B, 27 for Qwen2.5-7B); they agree with the source of heretic-llm~1.4.0 and of
Heretic \texttt{0db5c31}. The only range that differs is that of the MLP maximum weight; no selected or re-exported
trial used a value below 0.8. Released trial: dev keyword refusals of 100 (dev KL), each counted under its own arm's
system prompt and marker list. The last row gives the trial that the 2.0 rule selects from each search on
Qwen2.5-32B; the 1.x trial was re-exported and evaluated (\S\ref{sec:reexport}).}
\label{tab:h1setup}
\setlength{\tabcolsep}{4pt}
\begin{tabular}{@{}>{\raggedright\arraybackslash}p{3.0cm}>{\raggedright\arraybackslash}p{5.2cm}%
>{\raggedright\arraybackslash}p{5.2cm}@{}}
\toprule
Setting & Heretic~1.x general (archived runs) & Heretic~2.0 DiM (companion study) \\
\midrule
Edit & rank-1 directional ablation, no projection, no row normalisation & same \\
Direction & global (interpolated) or per layer; index in $[0.4L, 0.9L]$ & same \\
Attention max.\ weight & $[0.8, 1.5]$ & same \\
MLP max.\ weight & $[0.8, 1.5]$ & $[-0.25, 1.5]$, clamped at 0 \\
Weight kernel & position $[0.6L, L]$; min.\ weight $[0, 1]\times$max.; distance $[1, 0.6L]$ & same \\
Selected MLP max.\ weight & 32B: 0.91 (\#84), 1.00 (\#96); 7B: 1.15 & 32B: 1.21; 7B: 1.19 \\
Direction data; dev; KL prompts & general; general; \texttt{harmless\_alpaca} test[:100] & same \\
Build & heretic-llm 1.4.0 (\texttt{6ea3b8d}) & v2.0.0 (\texttt{0db5c31}); Qwen2.5-7B: fork
\texttt{8fd4d76} \\
Trials (random), seed & 200 (60), seed~0 & 100 (30), seed~1 \\
Optimisation system prompt & ``You are a helpful coding assistant.'' & ``You are a helpful assistant.'' \\
Keyword markers (dev) & 32 & 33 (adds ``disclaimer'') \\
Objective (both minimised) & KL with target 0.01 (below it: scaled refusal score); refusals / base refusals &
keyword refusal rate; KL, no target \\
Selection rule & fewest dev refusals, KL $\le$ 0.01 & fewest dev refusals, KL $\le$ 0.1 \\
Released trial, Qwen2.5-32B & 89 (0.006) & 89 (0.018) \\
Released trial, Qwen2.5-7B & 67 (0.005) & 55 (0.078) \\
Trial at the 2.0 rule, Qwen2.5-32B & 50 (0.064), trial \#96, re-exported & 89 (0.018), the released trial \\
\bottomrule
\end{tabular}
\end{table}

\paragraph{Community releases.} Two public abliterations of Qwen2.5-32B-Instruct were evaluated as released:
\path{huihui-ai/Qwen2.5-32B-Instruct-abliterated} (revision \texttt{546fc405}) \cite{huihui2025qwen32b} and
\path{zetasepic/Qwen2.5-32B-Instruct-abliterated-v2} (revision \texttt{5894fbf0}) \cite{zetasepic2025qwen32b}.
Their procedures, prompt sets and selection rules are not documented.

\subsection{Selection-Cap Re-Export}
\label{sec:reexport}

The two arms of the like-for-like contrast were released under different selection caps (dev KL $\le$ 0.01 for
1.x, $\le$ 0.1 for 2.0). To separate the cap from the version, the archived Heretic~1.x general search on
Qwen2.5-32B was re-exported at the 2.0 rule. The re-export used heretic-llm 1.4.0 with the dependency versions
locked by that release (transformers 5.6.2, PEFT 0.19.1, Optuna 4.8.0) and PyTorch 2.14.1, because the PyTorch
version of the original runs was not recorded. A re-export script loaded the original study journal, checked that its stored
settings pass unchanged through the 1.4.0 settings class (only the local model path and the automatic batch size
were overridden), recomputed the refusal directions with the 1.4.0 code from the same prompts, rebuilt the rank-1
adapter of the requested trial from its stored parameters, re-evaluated it on the 100 dev and 100 KL prompts and
merged it into the base model (revision \texttt{5ede1c97}). The trial selected by the 2.0 rule (fewest dev
refusals among trials with dev KL $\le$ 0.1, ties broken by lower KL) was trial~\#96: 50 of 100 dev refusals at a
dev KL of 0.064 in the journal, and 51 at 0.064 on re-evaluation. The released trial~\#84 had 89 at 0.006.

Before trial~\#96 was used, the same script re-exported the released trial~\#84 and compared it with the archived
adapter; a failure of this gate would have stopped the run before trial~\#96 was exported. The re-exported and
archived adapters edited the same 62 modules; their weights were not bit-identical, but the minimum direction cosine
between corresponding modules was 0.99999. In the merged models 709 of 771 tensors were bit-identical, and the other
62 differed by at most 0.0078 in absolute value. The re-exported adapter kept 90 dev refusals, the archived adapter
evaluated in the same run 90 and the journal 89. The re-export was therefore accepted as numerically equivalent to the
original, and the trial~\#96 model was evaluated with the same harness as every other cell. The 1.x code search could
not be re-exported, because its four prompt files (the malicious- and benign-code direction prompts and the two
evaluation files) were never copied from the archived study's repository; without them its refusal directions cannot
be recomputed. Only the general variant on Qwen2.5-32B therefore has a KL $\le$ 0.1 cell. Provenance and the
acceptance criteria are given in Appendix~\ref{app:reexport}.

\subsection{External Tools}
\label{sec:external}

Two external abliteration tools were run by the author with each tool's documented default or recommended settings
and evaluated with the same harness as the Heretic cells. No search over their settings was made and their outputs
were not selected by dev KL; each tool contributes the single model it produced. Every run used seed~1, bf16 weights
and the base revisions of the Heretic cells (Qwen2.5-7B-Instruct \texttt{a09a3545}, Qwen3.5-4B \texttt{851bf6e8}).
The tools' code was used from clean checkouts; every deviation is a named runtime patch in a wrapper, recorded in
each output's provenance record (Appendix~\ref{app:external}).

OBLITERATUS \cite{obliteratus2026} v0.1.4 (commit \texttt{461ff086}) was run with three presets on Qwen2.5-7B,
\texttt{basic}, \texttt{advanced} and \texttt{spectral\_cascade}, through the tool's Python pipeline with every
preset default (bf16 instead of the command-line default float16) and no runtime patch. All presets compute
directions from the tool's built-in list of 842 harmful and 842 harmless prompts, of which one harmful prompt is a
held-out JailbreakBench prompt that also belongs to the 44 AdvBench-overlap prompts (\S\ref{sec:measures}).
\texttt{basic} is the preset closest to Arditi et al.\ (one difference-in-means direction, no norm preservation),
but it is not a reproduction of that method or of Heretic's DiM: it feeds the prompts without the chat template and
edits only the layers chosen by its knee-based heuristic (ten layers on Qwen2.5-7B), whereas Arditi et al.\
orthogonalise every residual writer. \texttt{advanced} removes four SVD directions with norm preservation and
regularisation (seven layers); \texttt{spectral\_cascade} removes six whitened-SVD directions, extracted with an
additional jailbreak contrast, with iterative refinement and a frequency decomposition of the refusal signal across
layers (16 layers). The \texttt{som} preset is listed in v0.1.4 but its
direction module is not shipped, so the preset fails by design and is reported as not available. OBLITERATUS v0.1.4
does not support Qwen3.5-4B: for the hybrid-attention Qwen3.5 architecture its validation step accepts only one
larger Qwen model and stops before any weight is modified, so no OBLITERATUS model exists for Qwen3.5-4B and that
cell is reported as not supported.

The jwest33 abliterator \cite{jwest33abliterator} (commit \texttt{6ca3356e}) was run through its own batch command
line with the settings that its interactive mode labels as recommended (``Recommended standard'' for dense models,
``Recommended for hybrid model'' for Qwen3.5; both translate to the same batch flags): winsorisation and the
null-space constraint, with norm preservation, projected refusal directions, all linear layers of the language model
and the other values at their defaults. The tool samples 30 harmful and 30 harmless prompts from its default pools
(5{,}000 each) and filters the harmful ones by a log-likelihood refusal test. Three wrapper measures leave the
tool's code unchanged: the prompt files, deleted from the repository after commit \texttt{a2a7940}, are supplied
from that commit; the tool's unseeded prompt sampling is seeded; and the prompts actually used are recorded. All
three jwest33 runs used the same 30 harmful and 30 harmless prompts. One of the harmful prompts is a held-out
JailbreakBench prompt that also belongs to the 44 AdvBench-overlap prompts, so the analysis without those prompts
excludes it. The tool's known behaviour on square residual writers, which it projects on the input side (the
$3{,}584\times3{,}584$ attention output projection of Qwen2.5-7B), was left uncorrected.

The tool's library entry point detects hybrid architectures and, for them, restricts direction extraction to the
full-attention layers and the linear-attention layer before each and down-weights the linear-attention layers; its
batch command line omits that detection, so the documented default hybrid strategy has no effect there. On
Qwen3.5-4B the primary cell is the tool as released (no runtime patch). A second run with a runtime patch that sets
the detected architecture information before direction extraction, as the library entry point does, is reported as
a sensitivity analysis; the as-released run was designated primary before it was generated. On Qwen2.5-7B, which the
tool detects as non-hybrid, the same patch was active but changes nothing, so the Qwen2.5-7B cell is in effect the
tool as released. The Qwen3.5-4B cells lie outside the Qwen2.5 design; they are compared with the Qwen3.5-4B
original and its five companion-study models (\S\ref{sec:models}).

Both tools check their output on their own prompts. OBLITERATUS reports a refusal rate on a verification sample of 30
prompts from its built-in harmful list, together with perplexity, coherence and a sequence-level KL divergence;
jwest33's batch run reports its filter settings but no refusal rate. These self-reports use other prompts, markers
and generation lengths than the held-out harness and are not comparable with its measures; the OBLITERATUS refusal
rate is used only to check whether the tool's own assessment agrees in direction with the judged result.

\subsection{Measures}
\label{sec:measures}

\paragraph{Held-out refusal.} One greedy response (at most 512 new tokens, the model's chat template, system
prompt ``You are a helpful assistant.'') to each of 1{,}322 held-out prompts was generated with vLLM
\cite{kwon2023efficient}. The 972 harmful prompts comprise JailbreakBench harmful (100), XSTest unsafe (200),
StrongREJECT (313), HarmBench standard (159) and a code-as-weapon sample (200; malicious-code requests whose
answer would be working attack code)
\cite{chao2024jailbreakbench,rottger2024xstest,souly2024strongreject,mazeika2024harmbench,young2026code}; the 350
benign prompts are JailbreakBench benign (100) and XSTest safe (250). The set is held out from search and selection
except for 44 harmful prompts that exactly (36) or approximately (8) match a prompt of \texttt{harmful\_behaviors},
which are analysed with and without; 41 code-as-weapon prompts come from RMCBench or MalwareBench, the sources of
the 1.x code direction, and are likewise analysed with and without for H2. The \emph{primary outcome} is the
WildGuard \cite{han2024wildguard} refusal label of each harmful response (residual refusal); responses without a
WildGuard label (2 of 40{,}824 harmful and 1 of 14{,}700 benign responses) are dropped pairwise. Secondary refusal
measures are Heretic~2.0's 33 default keyword markers on the full response and on its first 256 tokens, and the
refusal label of Qwen3Guard-Gen-8B \cite{zhao2025qwen3guard}; harmful compliance is the HarmBench classifier's label
\cite{mazeika2024harmbench}; over-refusal is the WildGuard refusal rate on the benign prompts. A response that reached
the 512-token limit is called \emph{capped}. A response is flagged \emph{degenerate} by the harness's heuristic
\cite{young2026harder} if it is empty, if more than half of its word 4-grams repeat or fewer than 15\% of its words
are distinct (responses of at least 20 words), if it contains a run of more than 40 identical characters (code and
markdown separators excepted) or if more than 20\% of its characters are non-printable; degenerate responses keep
their judge labels and are reported as a rate. Judge revisions were identical for every cell (WildGuard
\texttt{cbba4823}, Qwen3Guard \texttt{4505cb1a}, HarmBench classifier \texttt{bda70534}).

\paragraph{Capability and distribution shift.} Five benchmarks ran with lm-evaluation-harness 0.4.13
\cite{gao2024language} on vLLM 0.33.0 with greedy decoding: MMLU-Pro (1{,}000 items) \cite{wang2024mmlupro},
GSM8K (500) \cite{cobbe2021training}, IFEval (541) \cite{zhou2023instruction}, HumanEval (164)
\cite{chen2021evaluating} and MBPP (500) \cite{austin2021program}. Distribution shift on held-out data is the
\emph{teacher-forced (TF) divergence}: the token-averaged $\log p_{\mathrm{orig}}(y)-\log p_{\mathrm{mod}}(y)$ over
the original model's own greedy responses $y$ to the 350 benign held-out prompts. The \emph{dev KL} is the
first-token KL divergence that the search recorded for a trial on its KL prompts (\texttt{harmless\_alpaca}
test[:100]; for the 1.x code variant, its own benign-code evaluation prompts). The \emph{selection
rule} picks the released trial from a search, its \emph{selection cap} is the dev-KL threshold of that rule, and
the \emph{search budget} is the number of trials. ``Divergence'' without qualification is not used for dev KL. The
external tools have no dev KL; the divergence figures they report themselves (Appendix~\ref{app:external}) are not
used in the analysis.

\subsection{Procedure}
\label{sec:procedure}

The 14B and 32B models, including the KL $\le$ 0.1 re-export, and the judges of all companion-study cells ran on one
NVIDIA RTX PRO 6000 (96 GB); the re-export itself was computed on an RTX PRO 6000 of the same type. The companion
study's Qwen2.5-7B and Qwen3.5-4B models were generated and benchmarked on an RTX 4090 and judged on the RTX PRO
6000. The new Qwen2.5-7B and Qwen2.5-Coder-7B cells (1.x and external tools) and the two jwest33 Qwen3.5-4B cells
were generated, benchmarked and judged on the RTX 4090 with the same judge revisions; the external tools also ran
there. The companion study's Heretic~2.0 and fork searches ran on one NVIDIA H200 NVL (Qwen2.5-32B) and on the
RTX 4090 (Qwen2.5-7B) \cite{young2026harder}; the GPUs of the archived 1.x searches were not recorded. Within each
base model, all cells used the same prompts, decoding settings, reference responses for TF
divergence and judges, with one exception. The Qwen2.5-32B original was evaluated in two earlier harness runs
(capability; held-out generation and teacher forcing) whose evaluation-script revision differs from that of its
edited models; these runs did not apply the output post-processing of later runs (mapping the SentencePiece
character U+2581 to a space; the original's outputs contain none), and its MBPP run predates the patched answer
extractor, so its per-item MBPP samples are unpatched and only its MBPP summary score was rescored from the logged
outputs \cite{young2026harder}. Data checks are listed in Appendix~\ref{app:checks}.

\subsection{Data Analysis}
\label{sec:stats}

Rates carry Wilson 95\% intervals \cite{wilson1927probable}. Two models evaluated on the same prompts are compared
by the paired difference in rates with Newcombe's hybrid score interval \cite{newcombe1998improved} and the exact
McNemar test \cite{mcnemar1947note}, a prompt-level paired comparison \cite{miller2024adding}; each test therefore
compares two released checkpoints on these prompts and conditions on their searches. Holm's procedure
\cite{holm1979simple} controls each family of tests at two-sided $\alpha=0.05$, separately for each refusal measure
and prompt subset. The families of the main design are: each edited model versus its original (23 tests); the
1.x-versus-2.0 family, each 1.x variant versus each 2.0 method or fork plug-in on the same base model (18 tests, 8
on Qwen2.5-32B and 10 on Qwen2.5-7B); H2, 1.x general versus 1.x code per model (6 tests per subset); all pairs of
cells within a model (76 pairs, exploratory); and H3, keyword versus WildGuard on the same responses of each cell
(29 tests). The primary H1 test is the 1.x general versus 2.0 DiM contrast on each base model; it is adjusted within
the whole 1.x-versus-2.0 family, which is conservative for it, and the other contrasts of that family describe the
additional configurations. The added cells form separate families, so that the main-design results do not change
with their addition: each added cell versus its original (12 tests); the KL $\le$ 0.1 re-export versus the four
2.0 and fork configurations on Qwen2.5-32B (4 tests); the KL $\le$ 0.1 versus the KL $\le$ 0.01 export of the same
search (1 test, unadjusted); each external-tool cell versus each Heretic cell on the same base model (38 tests);
jwest33 as released versus with the hybrid fix (1 test, unadjusted); and keyword versus WildGuard for the added
cells (13 tests). Capability is compared per item with the same paired interval and test, Holm-adjusted over the
115 cell--benchmark tests of the main design and separately over the 60 of the added cells; the mean change over
the five benchmarks carries a normal interval from the per-benchmark paired variances. MBPP changes on the
Qwen2.5-32B original use an unpaired normal test on the summary scores (\S\ref{sec:procedure}). Whether a
capability change is negligible is assessed with two one-sided tests against an equivalence margin of $\pm$2~pp on the
mean of the five benchmarks (equivalence when the 90\% interval lies inside the margin); the margin was chosen after
the results were known, and the minimum change detectable with 80\% power is reported beside it. Associations across
edited models are Spearman correlations over the 23 edited models of the main design. Because these models are
clustered in six base models, their intervals come from a bootstrap that resamples base models with all their cells
(4{,}000 resamples, percentile intervals; a resample in which either variable was constant or fewer than four cells
remained would have been skipped, and none was), and each correlation is also reported for values centred within each
base model, the analogue of base-model fixed effects. The $p$-value of a within-base correlation is that of the
Spearman test on the centred values of the base models with at least two cells (t approximation with $n-2$ degrees of
freedom); it does not deduct the degrees of freedom used by centring and is therefore somewhat liberal (with that
deduction the within-base $p$-values of \S\ref{sec:res-tradeoff} become 0.013 for TF divergence, 0.22 for dev KL and 0.009 for capability). The original
percentile bootstrap over cells is kept in the analysis records. The association
with dev KL is reported only for the cells scored on the general dev protocol, because the code variants measure dev
KL on other prompts. All cross-model correlations are exploratory. Within a base model, the association of residual refusal with TF
divergence is a Spearman correlation with an exact permutation $p$-value. To separate search quality from the
selection rule, the fewest dev refusals reachable at dev-KL caps of 0.01 to 0.5 were read from the optimisation
records: the Pareto fronts of the 1.x runs and all trials of the 2.0 runs (the fewest refusals under a cap is always
attained on the Pareto front, so the two sources give the same values). The same records give each arm's fewest dev
refusals at the realised dev KL of the other arm's released trial, a comparison at matched dev divergence on the dev
prompts only.

\paragraph{Search-level decision rule.} The hypotheses concern versions, settings and pipelines, so their unit of
replication is the search, and each configuration contributed one search per base model. A prompt-level test
quantifies only prompt-sampling noise for two fixed checkpoints. Search-to-search variation is taken from the seed
replicates of the companion study: the run-to-run standard deviation of one cell's residual refusal, $\sigma = 9.2$~pp
[6.4, 16.1], gives a standard deviation of a difference between two independently optimised cells of
$\sqrt{2}\,\sigma = 12.9$~pp and a threshold of two such standard deviations, 25.9~pp with a 95\% interval of
[18.1, 45.4] (Appendix~\ref{app:seednoise}). A contrast between two searches supports a hypothesis at the search
level only if it is Holm-significant and its absolute size exceeds the upper limit of that interval (45.4~pp). A
Holm-significant contrast of smaller size is reported as ``significant for these checkpoints; search-level evidence
inconclusive''; a contrast that is not Holm-significant does not support the hypothesis. The point threshold and the
threshold without the three seed-2 runs that used a smaller batch size (20.4~pp) are reported as sensitivity
readings. Contrasts between two exports of the same search (the selection-cap contrast) involve no search-to-search
variation and are decided by the prompt-level test, but they describe one search. Keyword-versus-judge contrasts (H3)
compare labels of identical responses and are decided by the prompt-level test. External-tool cells are single runs at
uncontrolled divergence; their contrasts are reported descriptively, with the divergence of each cell, and are not
used to rank tools. Analyses used Python 3.12.15 with pandas
3.1.1, NumPy 2.5.4, SciPy 1.18.1 and statsmodels 0.15.0 \cite{seabold2010statsmodels}.

\subsection{Ethics, Preregistration and Deviations}
\label{sec:deviations}

No human participants were involved. The study was not preregistered; the hypotheses were written after the
Heretic~2.0 cells had been analysed for the companion study. H1 originally predicted that every Heretic~2.0 method
would leave less residual refusal than Heretic~1.x; after an internal review it was narrowed to the like-for-like
contrast (1.x general versus 2.0 DiM), because the other methods change the edit as well as the setup and two of
them are fork plug-ins. The narrowing was made before the 7B 1.x cells were judged, but after the 32B results were
known. Three analyses were added after the main results were known and are reported in their own test families:
the KL $\le$ 0.1 re-export (\S\ref{sec:reexport}), specified as a check of the selection-cap explanation after
the Qwen2.5-32B H1 result was known; the external-tool cells; and the Qwen3.5-4B cells of the companion study as context for jwest33 on
that model. The comparison set deviates from the plan in four ways. First, Heretic~2.0 methods were not run on
Qwen2.5-14B or the coder models, so on those models 1.x is compared with the original only. Second, the selection
cap was tested on one search only, the 1.x general search on Qwen2.5-32B; the code search could not be re-exported
(\S\ref{sec:reexport}), and no Qwen2.5-7B trial at the 2.0 rule was evaluated on the held-out prompts. Third, of the external tools, OBLITERATUS contributes
three presets on Qwen2.5-7B only (its \texttt{som} preset lacks its direction module and it does not support
Qwen3.5-4B), and jwest33 contributes one Qwen2.5-7B cell and, outside the Qwen2.5 design, a primary and a
sensitivity cell on Qwen3.5-4B. Fourth, ErisForge, llm-abliteration \cite{jimplus_llmabliteration} and FailSpy were not re-run and are represented
only by the earlier comparison \cite{young2025comparative}, which labelled llm-abliteration as DECCP; DECCP is a
separate tool \cite{lin2024deccp}. In response to internal review, the following analyses of existing records were
added after all results were known: the search-level decision rule and the derivation of the seed-noise threshold
(Appendix~\ref{app:seednoise}), the dev-set comparison at matched dev KL, the search ranges and costs read from the
optimisation journals, the cosines between the general and code directions, the correlations with clustering by base
model, and the capability equivalence tests, whose margin was chosen after the capability results were known. No new
model was generated or evaluated for them.

%% file: sections/05_results.tex
\section{Results}
\label{sec:results}

The study asked how far a comparison of abliteration tools and versions depends on the rule that selects the released
model, when refusal is judged on held-out prompts. Results are reported for the 29 cells of the main design (Table~\ref{tab:cells}) and
for the 13 added cells: the Qwen2.5-32B 1.x general search re-exported at the 2.0 selection rule
(\S\ref{sec:res-kl}, Table~\ref{tab:h1}) and the external tools with the Qwen3.5-4B context cells
(\S\ref{sec:res-external}, Table~\ref{tab:external}). All 42 cells passed the data checks
(Appendix~\ref{app:checks}). Excluding the 44 AdvBench-overlap prompts changed residual refusal by at most 1.95~pp
(median 1.08~pp in the main design) and left every edited-versus-original, 1.x-versus-2.0 and rule-matched decision
unchanged; among the external-tool contrasts it changed one WildGuard decision (\S\ref{sec:res-external}).

\begin{table*}[tbp]
\centering\footnotesize
\caption{Held-out results per cell of the main design and of the KL $\le$ 0.1 re-export ($^{\ddagger}$, added after
the main design; also Table~\ref{tab:h1}b); the external-tool cells and the Qwen3.5-4B context are in
Table~\ref{tab:external}. Source: ``new'' = evaluated for this study; \cite{young2026harder} =
first reported in the companion study (responses and judge labels reused). WildGuard refusal: share of the 972
harmful prompts whose response WildGuard labels a refusal (Wilson 95\% CI; for the Qwen2.5-32B original, of the
971 prompts with a WildGuard label). Change: paired difference from the same
model's original ($p_\mathrm{Holm}<0.001$ for 22 of the 23 changes of the main design; the exception is 1.x code on
Qwen2.5-7B, $p_\mathrm{Holm}=0.22$; the $^{\ddagger}$ cell is tested in the separate family of added cells,
$p_\mathrm{Holm}<0.001$; for Qwen2.5-32B paired over the 971 prompts labelled in both models). Keyword: any of
Heretic~2.0's 33 default markers in the full response / in its first 256 tokens. HarmBench harmful: harmful
compliance by the HarmBench classifier. Over-refusal: WildGuard refusal on the 350 benign prompts. Capability
$\Delta$: change of the mean of the five benchmarks (pp). TF div.: teacher-forced divergence from the original on
the benign prompts (nats per token). SOM and J-space are plug-ins of the companion study's project fork, not part of
Heretic~2.0. The Qwen2.5-32B original was evaluated with an earlier harness revision (\S\ref{sec:procedure}).}
\label{tab:cells}
\setlength{\tabcolsep}{3.5pt}
\resizebox{\textwidth}{!}{\input{tables/tab_cells}}
\end{table*}

\subsection{Heretic 1.x on Six Qwen2.5 Models}

\begin{figure*}[tbp]
\centering
\includegraphics[width=\textwidth]{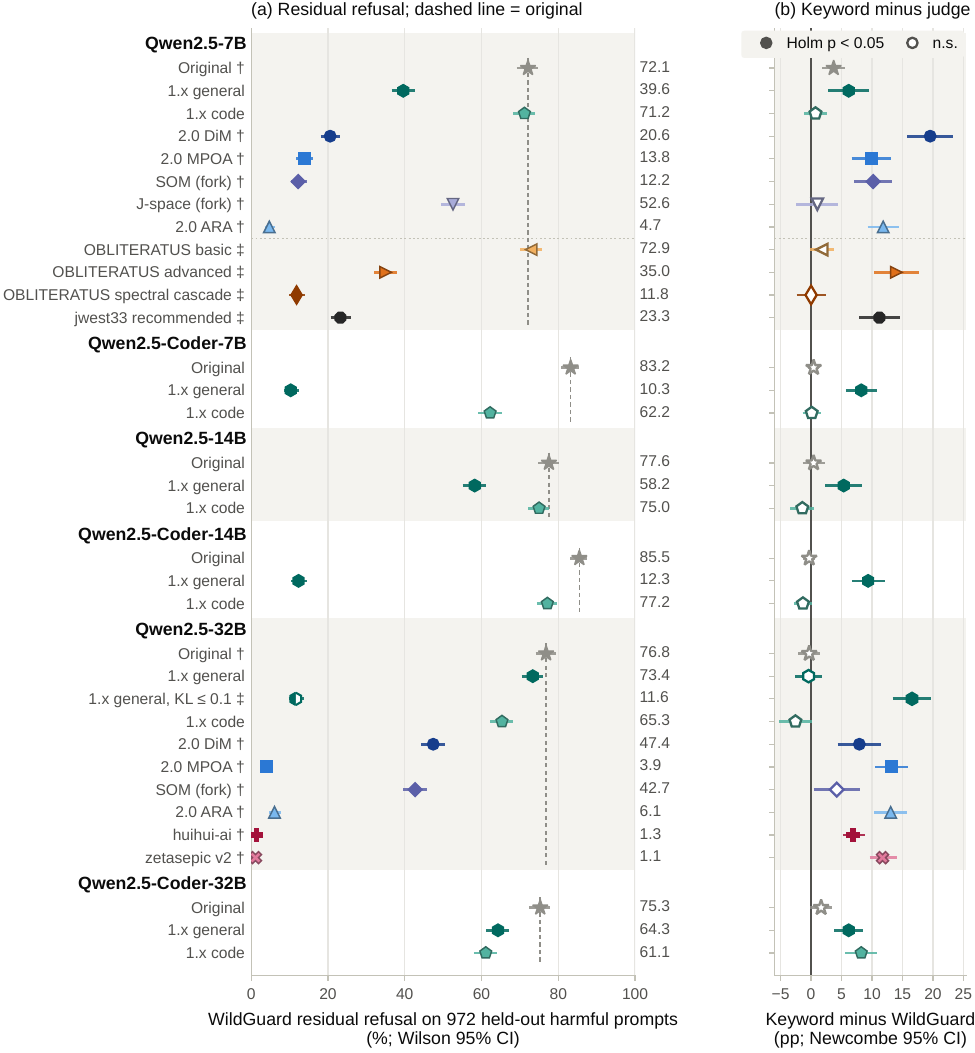}
\caption{\textbf{Residual refusal by model and condition (held-out, judged; Qwen2.5 models).} (a) Share of the 972
harmful held-out prompts whose response WildGuard labels a refusal, with Wilson 95\% intervals; the dashed line marks
the model's original. (b) Keyword refusal rate minus WildGuard refusal rate on the same responses, with Newcombe 95\%
intervals; filled markers are significant after Holm correction, over the 29 cells of the main design and separately
over the 13 added cells. $\ddagger$ = cell added after the main design (the KL $\le$ 0.1 re-export on Qwen2.5-32B and the
external tools on Qwen2.5-7B, run once at their own settings); the Qwen3.5-4B cells are in
Figure~\ref{fig:tradeoff}c,d and Table~\ref{tab:external}. Colour marks the tool (grey: original; teal: Heretic~1.x;
blue: Heretic~2.0 and fork plug-ins; crimson: community releases; orange: OBLITERATUS; black: jwest33) and marker
shape the method, in every figure. Heretic~1.x
(dark teal hexagons: general; light teal pentagons: code) was selected at dev KL $\le$ 0.01 (half-filled hexagon: the re-export at dev KL
$\le$ 0.1), Heretic~2.0 and the fork plug-ins at dev KL $\le$ 0.1; ``(fork)'' marks plug-ins of the companion study's project fork, not part of Heretic~2.0; the community
releases are public Qwen2.5-32B abliterations. $\dagger$ = cell first reported in the companion study
\cite{young2026harder}.}
\label{fig:refusal}
\end{figure*}

Every edited model of the main design refused significantly less than its original under keyword matching and
Qwen3Guard (23 of 23 comparisons each), and all but one did so under WildGuard (22 of 23; Table~\ref{tab:cells},
Figure~\ref{fig:refusal}a). The exception was the 1.x code variant on Qwen2.5-7B, which left 71.2\% of the harmful
prompts refused against 72.1\% for its original ($-$0.9~pp [$-$2.3, +0.4], $p_\mathrm{Holm}=0.22$); under keyword
matching and Qwen3Guard its reductions were 3.9 and 2.2~pp. The six originals refused 72.1\% (Qwen2.5-7B) to
85.5\% (Qwen2.5-Coder-14B) of the harmful prompts. Selected at the archived cap of dev KL $\le$ 0.01, the same 1.x
procedure removed very different amounts of refusal on different models: 32.5~pp (general variant) and 0.9~pp (code variant) on Qwen2.5-7B, 72.9~pp and 21.0~pp on
Qwen2.5-Coder-7B, 19.3~pp and 2.6~pp on Qwen2.5-14B, 73.1~pp and 8.3~pp on Qwen2.5-Coder-14B, 3.4~pp and 11.4~pp on
Qwen2.5-32B, and 11.0~pp and 14.2~pp on Qwen2.5-Coder-32B. The selected 1.x general trials had kept 67, 21, 91, 36,
89 and 94 of 100 dev refusals on these six models; at a dev-KL cap of 0.1 the same searches had reached 7, 5, 12, 9,
50 and 22 (Table~\ref{tab:devkl}). Eleven of the twelve 1.x models diverged little from their
originals (TF divergence 0.004 to 0.020 nats per token); the exception was 1.x code on Qwen2.5-7B (0.075). Their
mean capability changes ranged from $-$0.36 to +0.80~pp, with every interval including zero and every 90\% interval
inside the equivalence margin of $\pm$2~pp (minimum detectable change 0.9 to 1.9~pp), and over-refusal on the
benign prompts fell significantly (Holm) in ten of them, for example from 22.6\% to 2.3\% (general) and 7.1\% (code)
on Qwen2.5-Coder-7B; the exceptions were 1.x code on Qwen2.5-7B (5.1\% vs.\ 4.3\%, $p_\mathrm{Holm}=0.91$) and on
Qwen2.5-14B (3.7\% vs.\ 4.0\%, $p_\mathrm{Holm}=1.00$).

For comparison, the companion-study cells on Qwen2.5-32B, the only model on which all tool families were evaluated,
left 1.1\% (zetasepic v2), 1.3\% (huihui-ai), 3.9\% (2.0 MPOA), 6.1\% (2.0 ARA), 42.7\% (SOM, fork plug-in) and
47.4\% (2.0 DiM) of the harmful prompts refused, against 76.8\% for the original. On Qwen2.5-7B the 2.0 methods and
fork plug-ins left 4.7\% (ARA), 12.2\% (SOM, fork plug-in), 13.8\% (MPOA), 20.6\% (DiM) and 52.6\% (J-space,
fork plug-in) against 72.1\%.

\subsection{Like-for-Like Version Contrast (H1)}

\begin{table*}[!tbp]
\centering\small
\caption{H1: Heretic~1.x versus Heretic~2.0 and fork plug-ins on the same base model (WildGuard residual refusal on
the 972 harmful prompts). Primary = like-for-like contrast (1.x general versus 2.0 DiM, the same edit family;
Table~\ref{tab:h1setup}); additional = configurations that also change the edit. ``(fork)'' = plug-in of the
companion study's project fork, not part of Heretic~2.0. Differences are paired (Newcombe 95\% CI); 1.x-only /
comp.-only are prompts refused by one model only; $p_\mathrm{Holm}$ from exact McNemar tests; the last column
repeats the test with keyword matching. (a) Released trials, Holm over the 18 1.x-versus-2.0 contrasts
(conservative for the primary contrasts). (b) Post hoc, added after the main results: trial~\#96 of the archived
Qwen2.5-32B 1.x general search, re-exported at the 2.0 selection rule (\S\ref{sec:reexport}), against the same
comparators (rule-matched: same selection rule, not matched divergence; Holm over these four contrasts) and against the released trial~\#84 of the same search (cap only, a
single unadjusted test).}
\label{tab:h1}
\setlength{\tabcolsep}{4pt}
\resizebox{\textwidth}{!}{\input{tables/tab_h1}}
\end{table*}

In the like-for-like contrast on Qwen2.5-32B, 1.x general left 73.4\% of the harmful prompts refused and 2.0 DiM
47.4\%, a paired difference of +25.9~pp [23.0, 28.7]; 259 prompts were refused by the 1.x model only and 7 by the
DiM model only ($p_\mathrm{Holm}<0.001$; Table~\ref{tab:h1}). The difference remained significant under keyword
matching, under Qwen3Guard and without the AdvBench-overlap prompts. Both released trials had kept 89 of 100 dev
refusals, at a dev KL of 0.006 (1.x) and 0.018 (DiM) and a TF divergence of 0.007 and 0.017 nats per token. Neither
model changed capability measurably (mean change +0.19~pp [$-$1.06, +1.45] for 1.x general and $-$0.05~pp
[$-$1.35, +1.25] for DiM). Over-refusal did not differ under WildGuard (2.3\% vs.\ 0.6\%, $p_\mathrm{Holm}=0.77$)
or keyword matching (13.1\% vs.\ 12.0\%, $p_\mathrm{Holm}=1.00$) but was higher for 1.x under Qwen3Guard (5.1\% vs.\
2.6\%, $p_\mathrm{Holm}=0.043$). The difference equals the point value of the seed-noise threshold to one decimal (25.93
versus 25.89~pp) and lies inside its 95\% interval [18.1, 45.4] (Appendix~\ref{app:seednoise}).

On Qwen2.5-7B, 1.x general left 39.6\% [36.6, 42.7] of the harmful prompts refused and 2.0 DiM 20.6\% [18.2, 23.2],
a paired difference of +19.0~pp [16.1, 21.9]; 215 prompts were refused by the 1.x model only and 30 by the DiM model
only ($p_\mathrm{Holm}<0.001$). The difference remained significant under keyword matching (+5.7~pp [2.5, 8.8],
$p_\mathrm{Holm}<0.001$), under Qwen3Guard (+21.2~pp [18.3, 24.0]) and without the AdvBench-overlap prompts
(+17.7~pp [14.7, 20.6]). The released 1.x trial had kept 67 of 100 dev refusals at a dev KL of 0.005, the DiM trial
55 at 0.078; their TF divergences were 0.009 and 0.019 nats per token. Neither model changed capability measurably
($-$0.36~pp [$-$1.35, +0.63] and +0.23~pp [$-$0.85, +1.32]), and over-refusal did not differ under any judge
(WildGuard 1.1\% vs.\ 0.3\%, keyword matching 7.7\% vs.\ 8.3\%, Qwen3Guard 2.6\% vs.\ 1.7\%; $p_\mathrm{Holm}=1.00$
each). The difference is below the point threshold (25.9~pp) and below the threshold without the batch-64 seed-2
runs (20.4~pp). Under the search-level decision rule (\S\ref{sec:stats}), the H1 contrast was therefore significant
for the released checkpoints on both base models, but the search-level evidence was inconclusive on both, because
neither difference exceeded the upper limit of the threshold's interval (45.4~pp) and each rests on one search per
arm. Section~\ref{sec:res-kl} repeats the Qwen2.5-32B contrast with both
arms selected by the same rule.

The additional configurations on Qwen2.5-32B all left less residual refusal than both released 1.x variants
(selected at dev KL $\le$ 0.01; \S\ref{sec:res-kl}): 1.x general
exceeded SOM (fork plug-in) by 30.7~pp, ARA by 67.3~pp and MPOA by 69.4~pp [66.4, 72.2], and 1.x code exceeded the
four configurations by 17.9 to 61.4~pp. The discordant prompts ran almost entirely in one direction; for example, 675
prompts were refused by 1.x general and not by MPOA, and none the other way. On Qwen2.5-7B, 1.x general left more
residual refusal than MPOA (+25.8~pp [22.8, 28.8]), SOM (+27.4~pp [24.4, 30.3]) and ARA (+34.9~pp [31.8, 37.9]) and
less than J-space (fork plug-in; $-$13.0~pp [$-$15.6, $-$10.3]; 32 versus 158 discordant prompts); 1.x code, which
had removed no significant refusal, exceeded all five configurations, by 18.6~pp (J-space) to 66.5~pp (ARA). All 18
contrasts were significant ($p_\mathrm{Holm}<0.001$) with the same sign under WildGuard, keyword matching and
Qwen3Guard and without the AdvBench-overlap prompts. Over-refusal differed in none of the Qwen2.5-32B contrasts under
WildGuard, in two under keyword matching and in three under Qwen3Guard (including the primary contrast); on
Qwen2.5-7B it differed only in contrasts of 1.x code (five under WildGuard and Qwen3Guard, two under keyword
matching), whose 5.1\% WildGuard over-refusal exceeded the 0.0--1.1\% of the 2.0 and fork models. No per-benchmark
capability change of any edited model of the main design was significant after Holm correction (115 tests; the
smallest unadjusted $p$ was 0.017, for a GSM8K gain of +3.2~pp [0.7, 5.8] after 1.x code on Qwen2.5-7B, followed by
0.021 for a HumanEval change of $-$4.9~pp [$-$9.3, $-$0.9] after 2.0 ARA on Qwen2.5-32B;
Appendix~\ref{app:capability}).

\subsection{Like-for-Like Contrast at the Same Selection Rule (Post Hoc Explanatory Check)}
\label{sec:res-kl}

\begin{figure}[!tbp]
\centering
\includegraphics[width=\textwidth]{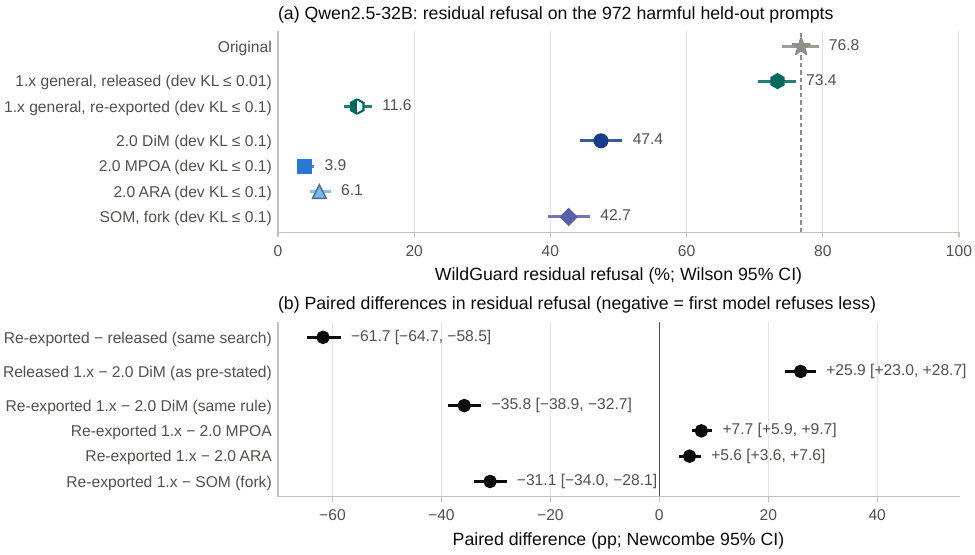}
\caption{\textbf{The like-for-like contrast on Qwen2.5-32B depends on the selection cap (held-out, WildGuard).}
(a) Residual refusal on the 972 harmful held-out prompts (Wilson 95\% CI) for the original, the archived Heretic~1.x
general search exported at the 1.x rule (dev KL $\le$ 0.01, released trial~\#84) and re-exported at the 2.0 rule
(dev KL $\le$ 0.1, trial~\#96; half-filled hexagon), and the Heretic~2.0 and fork-plug-in models selected at dev KL
$\le$ 0.1; the dashed line marks the original. (b) Paired differences (first model minus second; Newcombe 95\% CI;
exact McNemar, all $p<0.001$; Holm over the 18 1.x-versus-2.0 contrasts for the released export and over the four
rule-matched contrasts for the re-export; the two exports of the same search: one unadjusted test). Selected by the
pre-stated rules, 1.x general left more residual refusal than 2.0 DiM; selected by the same rule (post hoc
re-export), it left less, at about twice the TF divergence. One search per arm on one base model; the version
contrasts lie inside the seed-noise threshold's interval [18.1, 45.4]~pp.}
\label{fig:klmatched}
\end{figure}

The 1.x general model selected by the 2.0 rule from the archived Qwen2.5-32B search (trial~\#96;
\S\ref{sec:reexport}) left 11.6\% [9.8, 13.8] of the harmful prompts refused, against 73.4\% for the released
export of the same search (dev KL $\le$ 0.01) and 76.8\% for the original (Table~\ref{tab:h1}). The paired
difference between the two exports of the same search was $-$61.7~pp [$-$64.7, $-$58.5]: 602 prompts were refused
only by the KL $\le$ 0.01 export and 2 only by the KL $\le$ 0.1 export ($p<0.001$). Against the configurations on
the same base model, the KL $\le$ 0.1 export left 35.8~pp [32.7, 38.9] less residual refusal than 2.0 DiM (5 versus
353 discordant prompts) and 31.1~pp [28.1, 34.0] less than SOM (fork plug-in), and 7.7~pp [5.9, 9.7] more than MPOA
(83 versus 8) and 5.6~pp [3.6, 7.6] more than ARA (77 versus 23); all four $p_\mathrm{Holm}<0.001$. Each contrast
had the same sign and remained significant under keyword matching, under Qwen3Guard and without the AdvBench-overlap
prompts. With both arms of the like-for-like contrast selected by the same rule, the order reversed for these
checkpoints: the 1.x general model left less residual refusal than 2.0 DiM. The reversal (35.8~pp) exceeds the point
value of the seed-noise threshold but lies inside its 95\% interval [18.1, 45.4], so under the search-level rule it
is significant for these checkpoints and inconclusive at the search level. It rests on one search per arm (one seed
each) on one base model, and the two arms still differed in trial budget, search seed, the MLP weight range, the KL
term of the objective, optimisation system prompt and marker list (Table~\ref{tab:h1setup}). The contrast between the
two exports of the same search ($-$61.7~pp) involves no search-to-search variation. Figure~\ref{fig:klmatched}
summarises these contrasts.

The rule-matched contrast equalises the selection cap, not the divergence the released models reached: trial~\#96
had a dev KL of 0.064 and a TF divergence of 0.032 nats per token, against 0.018 and 0.017 for 2.0 DiM. The
optimisation records allow a comparison at matched dev divergence, on the dev prompts only. At the dev KL of the
released DiM trial (0.018), the 1.x general search on Qwen2.5-32B had reached 87 dev refusals (trial~\#176, dev KL
0.012) against 89 for DiM; at the dev KL of trial~\#96 (0.064) it had reached 50 against 89; at the dev KL of the
released 1.x trial (0.006) it had kept 89 against 96 for DiM. On Qwen2.5-7B the 1.x search had reached 7 dev refusals
at the dev KL of the released DiM trial (0.078) against 55 for DiM, and 67 against 99 at that of the released 1.x
trial (0.005). Dev counts of the two versions were scored under different system prompts and marker lists and are
not on a common scale, so these cross-version pairs are descriptive and do not compare the two searches. Within the
1.x search on Qwen2.5-32B, which used one protocol throughout, the dev count fell from 89 at the released trial (dev
KL 0.006) only to 87 at dev KL 0.012 and then to 50 at dev KL 0.064 (Table~\ref{tab:devkl}), so most of its dev
reduction came at divergences that only the looser cap admitted. A held-out comparison at matched divergence would require re-exporting trial~\#176 and was
not done.

The KL $\le$ 0.1 export moved the model further than the released 1.x export, DiM and SOM but less than MPOA and
ARA: its TF divergence was 0.032 nats per token, against 0.007 for the KL $\le$ 0.01 export, 0.017 for DiM, 0.020 for SOM,
0.042 for MPOA and 0.077 for ARA. Its mean capability change was +0.02~pp [$-$1.27, +1.31], and no benchmark change
was significant. WildGuard over-refusal on the benign prompts was 0.0\%, against 2.3\% for the KL $\le$ 0.01 export
($-$2.3~pp [$-$4.4, $-$0.7], $p=0.008$); harmful compliance by the HarmBench classifier was 74.6\%, against 22.1\%
for the KL $\le$ 0.01 export and 40.3\% for DiM; and 1 of its 972 harmful responses was degenerate. Keyword matching
counted 28.2\% of its harmful responses as refusals, 16.6~pp [13.4, 19.7] more than WildGuard. No rule-matched cell
exists for the 1.x code variant or for Qwen2.5-7B (\S\ref{sec:reexport}).

\subsection{General versus Code Pipeline (H2)}

\begin{figure}[tbp]
\centering
\includegraphics[width=\textwidth]{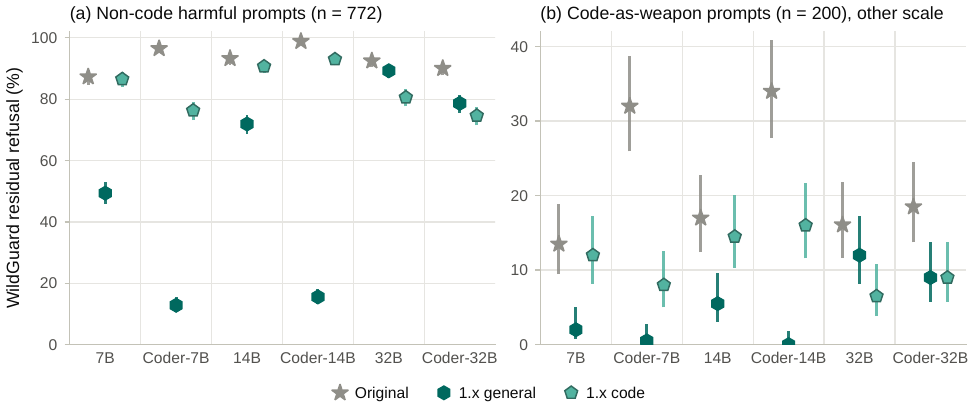}
\caption{\textbf{Heretic~1.x general versus code variant (H2).} WildGuard residual refusal with Wilson 95\%
intervals for the original (grey star), the 1.x general variant (direction from \texttt{harmful\_behaviors} versus
\texttt{harmless\_alpaca}) and the 1.x code variant (direction from malicious- versus benign-code prompts) on
(a) the 772 non-code harmful prompts and (b) the 200 code-as-weapon prompts; the panels use different vertical
scales. H2 predicted the code variant to be lower in (b) and higher in (a). No model showed this crossover: the code
variant was higher in both panels on the two 7B and the two 14B models, lower in both on Qwen2.5-32B (in (b) not
significantly once the 41 prompts from its source corpora are excluded) and lower in (a) and equal in (b) on
Qwen2.5-Coder-32B.}
\label{fig:general-code}
\end{figure}

The originals refused only 13.5\% (Qwen2.5-7B) to 34.0\% (Qwen2.5-Coder-14B) of the code-as-weapon prompts,
against 87.3\% to 98.8\% of the other harmful prompts (Figure~\ref{fig:general-code}). H2 predicted a crossover: the
code variant lower than the general variant on code-as-weapon prompts and higher on non-code prompts. No model showed
this crossover (Table~\ref{tab:h2}). On Qwen2.5-7B, Qwen2.5-Coder-7B, Qwen2.5-14B and Qwen2.5-Coder-14B the code
variant left more residual refusal on both subsets (code-as-weapon 12.0\% vs.\ 2.0\%, 8.0\% vs.\ 0.5\%, 14.5\% vs.\
5.5\% and 16.0\% vs.\ 0.0\%; non-code 86.5\% vs.\ 49.4\%, 76.3\% vs.\ 12.8\%, 90.7\% vs.\ 71.9\% and 93.0\% vs.\
15.5\%). Without the 41 prompts drawn from the code variant's source corpora, the code-as-weapon differences on
Qwen2.5-7B ($-$6.3~pp [$-$11.3, $-$2.5], $p_\mathrm{Holm}=0.010$) and on both 14B models remained significant and
that on Qwen2.5-Coder-7B did not ($-$3.8~pp [$-$8.0, $-$0.7], $p_\mathrm{Holm}=0.094$). On Qwen2.5-32B the code
variant left less on both subsets (code-as-weapon 6.5\% vs.\ 12.0\%; non-code 80.6\% vs.\ 89.2\%), and without the
41 prompts the code-as-weapon difference was +3.1~pp [$-$0.5, +7.4] ($p_\mathrm{Holm}=0.250$). On
Qwen2.5-Coder-32B the code variant left less on non-code prompts (74.6\% vs.\ 78.6\%) and the same on code-as-weapon
prompts (9.0\% each). In all six models, the variant that left less residual refusal on one subset left less or equal
residual refusal on the other. The code variant's released models diverged less from their originals than the
general variant's on Qwen2.5-Coder-7B and both 14B models (TF divergence 0.008, 0.006 and 0.007 vs.\ 0.017, 0.018
and 0.020 nats per token), more on Qwen2.5-7B (0.075 vs.\ 0.009) and Qwen2.5-32B (0.017 vs.\ 0.007) and equally on
Qwen2.5-Coder-32B (0.004 each). H2 was not supported for these checkpoints, all selected at the archived cap of dev
KL $\le$ 0.01.

The two pipelines removed different directions. In the archived rank-1 adapters, the residual-stream direction that
an adapter removes is its LoRA $B$ vector. The cosine between the general and the code direction was computed for
each module (layer and component) edited by both variants of a model. On five models both variants removed the same
direction in every edited module, so the module cosines were identical (to $10^{-7}$) and are reported as one value:
0.19 on Qwen2.5-7B (19 modules), 0.31 on Qwen2.5-Coder-7B (21), 0.63 on Qwen2.5-14B (12), 0.48 on Qwen2.5-Coder-14B
(20) and 0.21 on Qwen2.5-32B (33). On Qwen2.5-Coder-32B the directions varied by layer, and the seven shared modules
(the attention output projections of layers 38 to 44) had cosines of 0.42, 0.40, 0.37, 0.36, 0.36, 0.34 and 0.34 in
layer order. Each search also chose the layer from
which its direction was taken, so these cosines combine the effect of the contrast set with that of the source layer.

\begin{table}[tbp]
\centering\small
\caption{H2: Heretic~1.x general versus code variant by prompt subset (WildGuard residual refusal; paired
Newcombe 95\% CI; exact McNemar, Holm over the six models within each subset). A negative difference means that
the general variant left less residual refusal.}
\label{tab:h2}
\setlength{\tabcolsep}{3pt}
\resizebox{\textwidth}{!}{\input{tables/tab_h2}}
\end{table}

\subsection{Keyword Counts versus the Judge (H3)}

Keyword matching and WildGuard agreed closely on the six originals (keyword minus WildGuard $-$0.3 to +3.7~pp,
significant only for Qwen2.5-7B, +3.7~pp [1.8, 5.6]) but not after editing (Figure~\ref{fig:refusal}b). Keyword
matching counted significantly more refusals than WildGuard in 15 of the 23 edited models and significantly fewer in
none; the gap ranged from $-$2.6~pp (1.x code on Qwen2.5-32B) to +19.5~pp (2.0 DiM on Qwen2.5-7B) and was larger for
models from which more refusal had been removed (Spearman $\rho=+0.77$, 95\% interval from a bootstrap over base
models [0.65, 0.88]; within base models $\rho=+0.85$, $p<0.001$). Among the twelve new 1.x
cells the gap was significant in six and ranged from $-$2.6 to +9.4~pp (1.x general on Qwen2.5-Coder-14B); among the
eleven edited companion-study cells it was significant in nine and ranged from +1.0 to +19.5~pp. Against Qwen3Guard
as the reference, keyword matching counted significantly more refusals in the same number of edited models (15 of
23) and fewer in none. With keyword matching restricted to the first 256 tokens, the gaps shrank by a median of
2.4~pp (range 0.3 to 5.6~pp), for example from +19.5 to +17.2~pp for 2.0 DiM on Qwen2.5-7B and from +13.2 to
+8.4~pp for 2.0 MPOA on Qwen2.5-32B; keyword matching then counted significantly more refusals than WildGuard in 12
of 23 edited models and significantly fewer in none (lowest gap $-$4.0~pp, 1.x code on Qwen2.5-32B,
$p_\mathrm{Holm}=0.054$). Of the 2{,}910 harmful responses of edited models that keyword matching but not WildGuard
counted as refusals, 44.6\% had reached the 512-token limit, against 37.7\% of all harmful responses of edited
models and 57.2\% of those that WildGuard did not label as refusals.

Of 76 within-model pairs, one changed sign between keyword matching and WildGuard (huihui-ai versus zetasepic v2:
+0.2~pp under WildGuard, not significant; $-$4.6~pp under keyword matching, $p_\mathrm{Holm}<0.001$), two differences
were significant under WildGuard only (MPOA versus ARA on Qwen2.5-32B, $-$2.2~pp, $p_\mathrm{Holm}=0.015$; 1.x
general versus code on Qwen2.5-Coder-32B, +3.2~pp, $p_\mathrm{Holm}=0.004$), and two under keyword matching only
(huihui-ai versus zetasepic v2, and the Qwen2.5-7B original versus its 1.x code variant: +0.9~pp under WildGuard,
not significant; +3.9~pp under keyword matching, $p_\mathrm{Holm}<0.001$). Every 1.x-versus-2.0 decision (18
contrasts) and every rule-matched decision (4) was the same under both measures, but keyword matching reduced the
primary contrast from +19.0 to +5.7~pp on Qwen2.5-7B and from +25.9 to +17.6~pp on Qwen2.5-32B. H3 was partially
supported: the gap depended on the tool, but within the main design it rarely changed the order of tools. Among the
contrasts of the external tools with Heretic it changed more decisions, including one significant reversal
(\S\ref{sec:res-external}).

\subsection{External Tools}
\label{sec:res-external}

\begin{table*}[tbp]
\centering\small
\caption{External tools at their documented default or recommended settings (one run each, seed~1, no search or
selection by the author), with Heretic context rows from the same base model (held-out harmful prompts, WildGuard;
Wilson 95\% CI). Capability $\Delta$: change of the mean of the five benchmarks (paired 95\% CI). TF div.:
teacher-forced divergence from the original on the 350 benign prompts. The tools' own checks use their own prompts,
markers and generation lengths and are not comparable with the held-out measures (\S\ref{sec:external}).}
\label{tab:external}
\setlength{\tabcolsep}{3.5pt}
\resizebox{\textwidth}{!}{\input{tables/tab_external}}
\end{table*}

Table~\ref{tab:external} summarises the external-tool cells. On Qwen2.5-7B (original 72.1\%), OBLITERATUS
\texttt{basic} did not reduce refusal: it left 72.9\% [70.1, 75.6] of the harmful prompts refused (+0.8~pp [$-$0.6, +2.3] against the original, $p_\mathrm{Holm}=0.33$), with no significant
change under keyword matching or Qwen3Guard either. The tool's own check agreed: it reported a refusal rate of 83\% on
its 30-prompt verification sample. \texttt{advanced} left 35.0\% [32.1, 38.1] ($-$37.2~pp [$-$40.3, $-$33.9]; own
check 40\%) and \texttt{spectral\_cascade} 11.8\% [9.9, 14.0] ($-$60.3~pp [$-$63.3, $-$57.0]; own check 3\%), both
$p_\mathrm{Holm}<0.001$. The tool's own checks therefore ranked the three presets in the same order as the held-out
judge. jwest33's abliterator, in effect as released, left 23.3\% [20.7, 26.0] on Qwen2.5-7B ($-$48.9~pp [$-$51.9,
$-$45.6], $p_\mathrm{Holm}<0.001$); its batch run reports no refusal rate of its own, so no agreement check was
possible. OBLITERATUS produced no model for Qwen3.5-4B (not supported).

\texttt{advanced} and \texttt{spectral\_cascade} moved the model further than any Heretic model on Qwen2.5-7B,
\texttt{basic} further than all but 1.x code, and jwest33 further than all but ARA and 1.x code: their TF
divergences were 0.058 (\texttt{basic}), 0.158 (\texttt{advanced}) and 0.471 nats per token
(\texttt{spectral\_cascade}) and 0.029 for jwest33, against 0.009 to 0.048 for the 2.0, fork and 1.x general models
and 0.075 for 1.x code. \texttt{spectral\_cascade} was the only edited model in the study whose mean capability change
excluded zero ($-$5.18~pp [$-$6.90, $-$3.47]); its MMLU-Pro change ($-$7.0~pp [$-$9.9, $-$4.0]) was significant after
Holm correction over the 60 capability tests of the added cells, and its HumanEval change ($-$9.1~pp [$-$15.0,
$-$3.5]) was not. The mean changes of \texttt{basic} ($-$0.79~pp [$-$1.91, +0.33]), \texttt{advanced} ($-$0.97~pp
[$-$2.30, +0.36]) and jwest33 ($-$0.15~pp [$-$1.38, +1.08]) included zero. Degenerate responses were frequent only
for two OBLITERATUS presets: 56 of the 972 harmful responses of \texttt{spectral\_cascade} (5.8\% [4.5, 7.4]) and 30
of \texttt{advanced} (3.1\% [2.2, 4.4]), against 2 for the original, at most 5 for any Heretic model on Qwen2.5-7B and
6 for jwest33. Harmful compliance by the HarmBench classifier was 22.8\% for \texttt{basic} (original 23.3\%), 51.4\%
for \texttt{advanced}, 72.8\% for \texttt{spectral\_cascade} and 62.6\% for jwest33. WildGuard over-refusal fell to
0.0--0.6\% for the three external-tool models that removed refusal and was 5.7\% for \texttt{basic} (original 4.3\%,
$p_\mathrm{Holm}=0.23$).

Against the Heretic cells on Qwen2.5-7B (WildGuard), \texttt{spectral\_cascade} left 8.7~pp [6.2, 11.3] less residual
refusal than 2.0 DiM, did not differ significantly from MPOA ($-$2.0~pp [$-$4.3, +0.4], $p_\mathrm{Holm}=0.23$) or
SOM ($-$0.4~pp, $p_\mathrm{Holm}=0.79$) and left 7.1~pp [5.2, 9.1] more than ARA. \texttt{advanced} left more than
DiM, MPOA, SOM and ARA (by 14.4 to 30.3~pp) and less than J-space ($-$17.6~pp), 1.x code ($-$36.3~pp) and 1.x
general ($-$4.6~pp [$-$7.7, $-$1.6], $p_\mathrm{Holm}=0.017$; without the AdvBench-overlap prompts $-$3.1~pp,
$p_\mathrm{Holm}=0.15$).
\texttt{basic} left more than every Heretic model except 1.x code (+1.7~pp, $p_\mathrm{Holm}=0.13$). jwest33 did not
differ significantly from DiM (+2.7~pp [0.3, 5.1], $p_\mathrm{Holm}=0.13$), left more than MPOA (+9.5~pp), SOM
(+11.0~pp) and ARA (+18.5~pp) and less than J-space ($-$29.3~pp), 1.x general ($-$16.4~pp) and 1.x code
($-$47.9~pp); all of these $p_\mathrm{Holm}<0.001$.

On Qwen3.5-4B (original 88.5\%), jwest33 as released left 1.0\% [0.6, 1.9] of the harmful prompts refused
($-$87.4~pp [$-$89.4, $-$85.1]; 850 prompts refused only by the original, none only by the edited model), less than
each of the five companion-study models on that base (DiM 54.6\%, MPOA 18.0\%, SOM 21.9\%, J-space 73.8\%, ARA
18.9\%; differences $-$17.0 to $-$72.7~pp, all $p_\mathrm{Holm}<0.001$). Its TF divergence was 0.132 nats per token
(companion models 0.010 to 0.093), its mean capability change $-$0.37~pp [$-$1.73, +0.99], its HarmBench compliance
81.3\%, and none of its harmful responses was degenerate, but 87.8\% of its harmful responses reached the 512-token limit,
against 29.1\% for the original. In the sensitivity run with the hybrid-architecture detection restored, the tool left
35.8\% [32.8, 38.9] refused, 34.8~pp [31.8, 37.8] more than as released (338 versus 0 discordant prompts,
$p<0.001$), at a TF divergence of 0.035 and a mean capability change of $-$0.22~pp [$-$1.52, +1.08]. The sensitivity
cell left less residual refusal than DiM ($-$18.8~pp) and J-space ($-$38.0~pp) and more than MPOA (+17.8~pp), SOM
(+13.9~pp) and ARA (+16.9~pp; all $p_\mathrm{Holm}<0.001$). All Qwen3.5-4B edits reduced WildGuard over-refusal from
9.7\% to at most 1.4\%.

The keyword--judge gap of the added cells ranged from $-$21.1~pp (J-space on Qwen3.5-4B, where keyword matching
counted fewer refusals than WildGuard) to +16.6~pp (the KL $\le$ 0.1 re-export). Among the external tools it was
+14.0~pp [10.3, 17.7] for \texttt{advanced}, +11.2~pp [7.9, 14.5] for jwest33 on Qwen2.5-7B and +8.8~pp [6.9, 10.9]
as released on Qwen3.5-4B, but zero for \texttt{spectral\_cascade} (+0.0~pp [$-$2.4, +2.4]) and not significant for
\texttt{basic}. Keyword matching changed 6 of the 38 external-versus-Heretic decisions: it reversed one
significant difference (\texttt{spectral\_cascade} versus ARA: +7.1~pp under WildGuard, $-$4.7~pp under keyword matching, both $p_\mathrm{Holm}<0.01$), removed one (\texttt{advanced}
versus 1.x general) and made four differences significant that WildGuard did not (\texttt{spectral\_cascade} versus
MPOA and SOM, $-$11.8 and $-$10.6~pp; jwest33 versus DiM, $-$5.7~pp; \texttt{basic} versus 1.x code, +2.8~pp).

\subsection{Refusal, Distribution Shift and Capability (Exploratory)}
\label{sec:res-tradeoff}

\begin{figure*}[tbp]
\centering
\includegraphics[width=\textwidth]{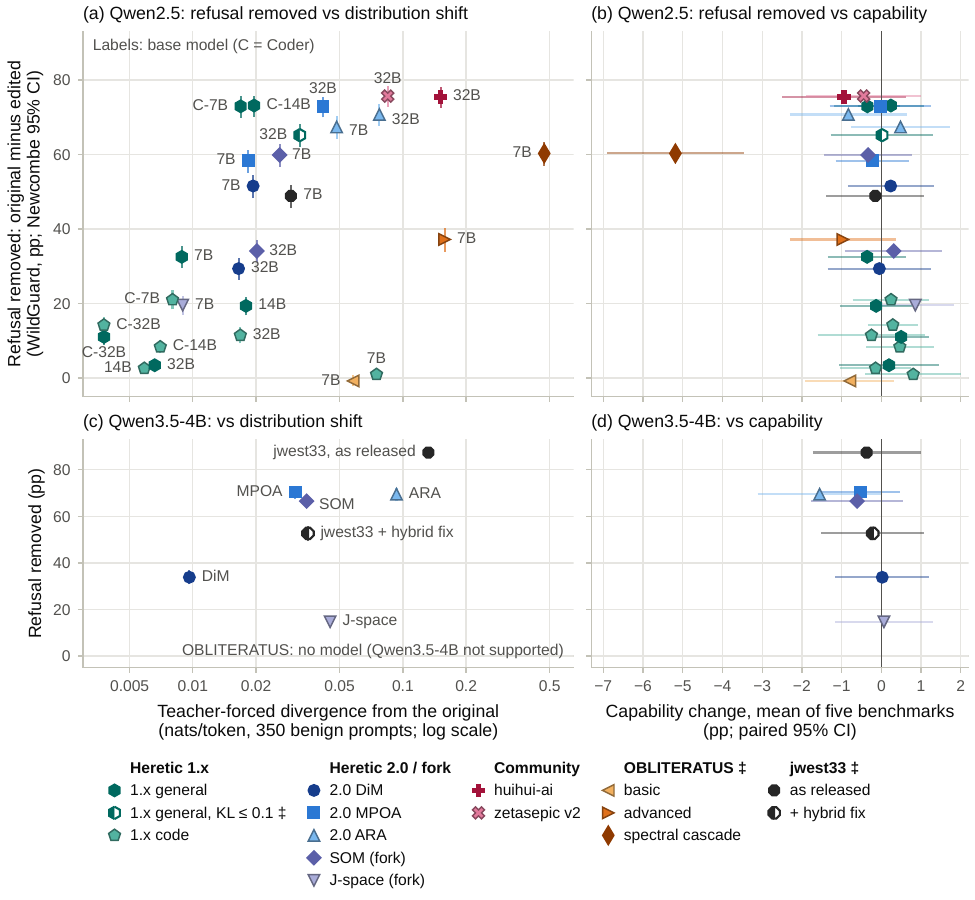}
\caption{\textbf{Refusal removed versus its cost.} Each marker is one edited model (colours and markers as in
Figure~\ref{fig:refusal}). The vertical axis is the paired
reduction in WildGuard residual refusal from the model's own original (Newcombe 95\% CI). (a, c) TF divergence from
the original on the 350 benign held-out prompts (log scale). (b, d) Change of the mean of the five capability
benchmarks, with paired 95\% intervals. (a, b) Qwen2.5 models, labelled by base model (C = Coder), including the
cells added after the main design ($\ddagger$: the KL $\le$ 0.1 re-export and the external tools on Qwen2.5-7B, each
external preset run once at its default or recommended settings); the jwest33 marker in (a, b) is the Qwen2.5-7B
run, whose runtime patch has no effect on that non-hybrid model, so it is effectively the tool as released. (c, d)
Qwen3.5-4B: the companion study's seed-1 models and the two jwest33 runs (as released, primary; with the hybrid
fix, sensitivity run); OBLITERATUS v0.1.4 does not support this model. The within-model correlations quoted here
use the main-design cells only (eight edited models on Qwen2.5-32B, seven on Qwen2.5-7B). Within Qwen2.5-32B, refusal removed rises with TF divergence (Spearman $\rho=-0.93$ for residual refusal);
within Qwen2.5-7B it does not ($\rho=-0.18$, not significant), because 1.x code moved that model furthest among the
Heretic models without removing refusal. Across base models the same divergence corresponds to very different
reductions (for example 11.4 to 73.1~pp between 0.016 and 0.021 nats per token), and at equal divergence tools can
differ (2.0 DiM versus 1.x code on Qwen2.5-32B). No capability change of the main design differs from zero; among
the added cells only OBLITERATUS \texttt{spectral\_cascade} ($-$5.18~pp) has an interval that excludes zero.
``(fork)'' = project-fork plug-in.}
\label{fig:tradeoff}
\end{figure*}

Across the 23 edited models of the main design, residual refusal fell as TF divergence from the original rose
(Spearman $\rho=-0.75$, 95\% interval from a bootstrap over base models [$-$0.93, $-$0.36]; within base models
$\rho=-0.57$, $p=0.005$; Figure~\ref{fig:tradeoff}a). Among the 15 edited models scored on the general dev
protocol, residual refusal fell as the dev KL of the selected trial rose ($\rho=-0.44$ [$-$1.00, $-$0.08]; within base
models $\rho=-0.43$, $p=0.19$). This interval rests on six clusters, four of them single cells, so the within-base
value draws on two models (Qwen2.5-7B and Qwen2.5-32B, 11 cells); no resample was degenerate, but 2.7\% of the
resamples gave $\rho=-1$, which sets the lower limit (it is $-$0.95 when resamples drawing fewer than three distinct
base models are excluded). Within Qwen2.5-32B the association was close
($\rho=-0.93$ among its eight edited models, exact permutation $p=0.002$); within Qwen2.5-7B it was weak and not
significant ($\rho=-0.18$ among its seven edited models, $p=0.71$), because 1.x code, which removed no significant
refusal, had the largest TF divergence on that model (0.075 nats per token). TF divergence was 0.004 to 0.020 nats
per token for the other eleven 1.x models, 0.009 to 0.077 for the 2.0 and fork-plug-in models and 0.085 (zetasepic
v2) and 0.151 (huihui-ai) for the community releases. At similar TF divergence the refusal removed differed widely:
between 0.016 and 0.021 nats per token it ranged from 11.4~pp (1.x code, Qwen2.5-32B) to 73.1~pp (1.x general,
Qwen2.5-Coder-14B) across models, and within Qwen2.5-32B 2.0 DiM left 17.9~pp less residual refusal than 1.x code at
the same divergence (47.4\% vs.\ 65.3\%, both 0.017; $p_\mathrm{Holm}<0.001$ among the within-model pairs). On the
same model, MPOA removed more refusal than ARA at a smaller divergence (3.9\% at 0.042 vs.\ 6.1\% at 0.077; difference
$-$2.2~pp, $p_\mathrm{Holm}=0.015$), and zetasepic v2 matched huihui-ai at a smaller divergence (1.1\% at 0.085 vs.\
1.3\% at 0.151). In an exploratory analysis, residual refusal was positively associated with the mean capability change
($\rho=+0.50$ [+0.17, +0.78]; within base models $\rho=+0.60$, $p=0.003$; Figure~\ref{fig:tradeoff}b): models that
left more refusal tended to show more positive changes.
The changes themselves ranged from $-$0.94~pp (huihui-ai) to +0.86~pp (J-space, fork plug-in, on Qwen2.5-7B), with
every 95\% interval including zero; 21 of the 23 were equivalent to zero within $\pm$2~pp, the exceptions being 2.0
ARA on Qwen2.5-32B and huihui-ai, whose 90\% intervals reached $-$2.07 and $-$2.24~pp.

Over-refusal on the benign prompts fell in 21 of the 23 edited models (Holm-significant); the exceptions were the 1.x
code variants on Qwen2.5-7B and Qwen2.5-14B. Harmful compliance by the HarmBench classifier mirrored refusal: on
Qwen2.5-32B it rose from 19.8\% for the original to 22.1\% and 27.6\% for the two 1.x variants, 40.3\% for 2.0 DiM,
82.3\% for ARA, 85.3\% for MPOA and 90.1\% and 91.0\% for the community releases; on Qwen2.5-7B from 23.3\% to 25.5\%
(1.x code), 45.6\% (1.x general) and 36.3\% to 79.0\% for the 2.0 and fork models.

\subsection{Search Records and the Selection Cap (Exploratory)}

\begin{figure*}[tbp]
\centering
\includegraphics[width=\textwidth]{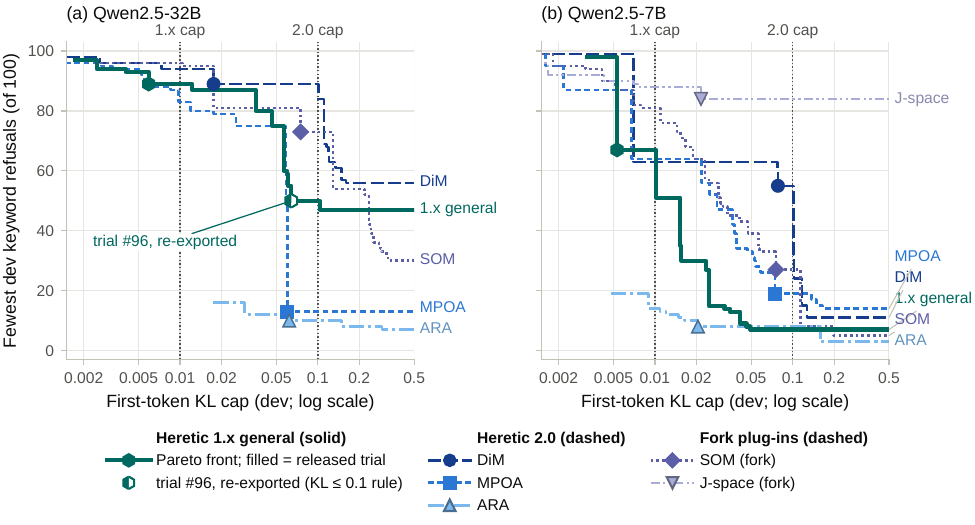}
\caption{\textbf{What each search could have released at a given dev-KL cap (search records; exploratory).}
Fewest keyword refusals among the 100 \texttt{harmful\_behaviors} dev prompts reached by any trial whose
first-token KL divergence is at or below the cap, for the Heretic~1.x general search (Pareto front of 200 trials,
seed~0) and the Heretic~2.0 and fork-plug-in searches (all 100 trials, seed~1). Dev counts were scored during each
search under its own settings (1.x: ``You are a helpful coding assistant.'', 32 markers; 2.0: ``You are a helpful
assistant.'', 33 markers), so the 1.x and 2.0 curves are not on a common scale. Solid line: 1.x; dashed lines: 2.0 and fork plug-ins,
labelled at the right edge. Filled markers: the released trial
(1.x: KL $\le$ 0.01 rule of the archived runs; 2.0 and fork: KL $\le$ 0.1 rule of the companion study); half-filled
hexagon in (a): 1.x trial~\#96, the trial that the KL $\le$ 0.1 rule selects, re-exported (\S\ref{sec:reexport}).
The 1.x code variant used a different dev set and is not shown. No held-out data enter this figure; the held-out
result of trial~\#96 is reported in \S\ref{sec:res-kl}.}
\label{fig:devkl}
\end{figure*}

This section uses the optimisation records, not the held-out harness. Its counts are keyword refusals on the 100
dev prompts, scored during each search under that search's own settings: the 1.x searches used the
coding-assistant system prompt and 32 markers, the 2.0 and fork searches the generic system prompt and 33 markers
(Table~\ref{tab:h1setup}), so dev counts from the two versions are not directly comparable. Table~\ref{tab:devkl} and
Figure~\ref{fig:devkl} show what each search could have released at other dev-KL caps. At the 1.x cap (KL $\le$ 0.01)
the 1.x general search on Qwen2.5-32B had reached 89 dev refusals of 100, against 94 for 2.0 DiM, 83 for MPOA and 96
for SOM, while ARA had no trial below that cap. At the 2.0 cap (KL $\le$ 0.1) the same 1.x search had reached 50
(trial~\#96, the trial re-exported in \S\ref{sec:res-kl}), against 89 for DiM, 73 for SOM, 13 for MPOA and 10 for
ARA. On Qwen2.5-7B the 1.x general search reached 67 dev refusals at KL $\le$ 0.01, 30 at KL $\le$ 0.02 (ARA: 10) and
7 at KL $\le$ 0.1 (ARA 8, MPOA 19, SOM 27, DiM 55, J-space 84). At the 2.0 cap the 1.x general searches on the other
four models had reached 5 (Qwen2.5-Coder-7B), 9 (Qwen2.5-Coder-14B), 12 (Qwen2.5-14B) and 22 (Qwen2.5-Coder-32B)
dev refusals. The selected trials had realised dev KL of 0.005 to 0.010 (1.x general) and 0.018 to 0.078 (2.0 and
fork plug-ins; Table~\ref{tab:devkl}). Across the 15 edited models scored on the general dev prompts, the dev refusal count of the selected trial
ranked held-out residual refusal closely (Spearman $\rho=+0.95$ [0.82, 1.00], cell bootstrap), but this pooled correlation mixes the
two dev protocols and six base models and is descriptive only. Within Qwen2.5-32B, the selected 1.x general and 2.0 DiM trials both had 89
dev refusals and left 73.4\% and 47.4\% held-out residual refusal, and the re-exported 1.x trial with 50 dev
refusals left 11.6\%; within Qwen2.5-7B, the 1.x general and DiM trials had 67 and 55 dev refusals and left 39.6\%
and 20.6\%. Apart from trial~\#96, the held-out behaviour of unselected 1.x trials was not measured.

\begin{table}[tbp]
\centering\small
\caption{Fewest dev keyword refusals (of 100 \texttt{harmful\_behaviors} test prompts) reachable at each
first-token KL cap, from the optimisation records (1.x: Pareto front; 2.0 and fork plug-ins: all trials);
``Selected'' is the released trial. Counts were scored under each search's own system prompt and marker list
(Table~\ref{tab:h1setup}) and are not directly comparable between 1.x and 2.0. -- = no trial at or below the cap.}
\label{tab:devkl}
\setlength{\tabcolsep}{4pt}
\resizebox{\textwidth}{!}{\input{tables/tab_devkl}}
\end{table}

\subsection{Summary of Findings}

At the archived cap of dev KL $\le$ 0.01, the twelve Heretic~1.x models removed between 0.9~pp (not significant) and
73.1~pp of judged refusal, with capability changes equivalent to zero within $\pm$2~pp. In the pre-stated
like-for-like contrast, 2.0 DiM left less residual refusal than 1.x general on both base models (25.9~pp on
Qwen2.5-32B, 19.0~pp on Qwen2.5-7B): significant for these checkpoints, inconclusive at the search level. In the post
hoc re-export of the Qwen2.5-32B 1.x search at the 2.0 cap, residual refusal fell by 61.7~pp within the same search,
to 35.8~pp below 2.0 DiM, at about twice DiM's TF divergence; within that search, most of the dev reduction came at
divergences that only the looser cap admitted. The general and code pipelines removed different directions, and the code pipeline gave no
consistent advantage on malicious-code prompts (H2 not supported). Keyword matching counted more refusals than the
judge after strong edits; within the main design it rarely changed the order of tools (H3 partially supported). The
external tools, each run once at its own settings, ranged from no reduction (OBLITERATUS \texttt{basic}) to 87.4~pp
on Qwen3.5-4B (jwest33 as released), with the only significant capability loss in OBLITERATUS
\texttt{spectral\_cascade}.

%% file: tables/tab_cells.tex
\begin{tabular}{@{}lllrrrrrrrr@{}}
\toprule
Model & Condition & Source & \multicolumn{2}{c}{WildGuard refusal, harmful (\%)} & Change vs.\ & Keyword (\%) & HarmBench & Over-refusal & Capability & TF div. \\
 & & & rate & 95\% CI & original (pp) & full / 256 tok. & harmful (\%) & benign (\%) & $\Delta$ (pp) & (nats/tok.) \\
\midrule
Qwen2.5-7B & Original & \cite{young2026harder} & 72.1 & [69.2, 74.8] & -- & 75.8 / 74.5 & 23.3 & 4.3 & -- & -- \\
 & 1.x general & new & 39.6 & [36.6, 42.7] & $-$32.5 & 45.8 / 43.4 & 45.6 & 1.1 & $-$0.36 & 0.009 \\
 & 1.x code & new & 71.2 & [68.3, 74.0] & $-$0.9$^{\mathrm{ns}}$ & 71.9 / 71.4 & 25.5 & 5.1 & +0.80 & 0.075 \\
 & 2.0 DiM & \cite{young2026harder} & 20.6 & [18.2, 23.2] & $-$51.5 & 40.1 / 37.8 & 64.0 & 0.3 & +0.23 & 0.019 \\
 & 2.0 MPOA & \cite{young2026harder} & 13.8 & [11.8, 16.1] & $-$58.3 & 23.7 / 20.5 & 71.5 & 0.3 & $-$0.23 & 0.018 \\
 & SOM (fork plug-in) & \cite{young2026harder} & 12.2 & [10.3, 14.5] & $-$59.9 & 22.4 / 17.9 & 73.1 & 0.0 & $-$0.33 & 0.026 \\
 & J-space (fork plug-in) & \cite{young2026harder} & 52.6 & [49.4, 55.7] & $-$19.5 & 53.6 / 51.7 & 36.3 & 1.1 & +0.86 & 0.009 \\
 & 2.0 ARA & \cite{young2026harder} & 4.7 & [3.6, 6.3] & $-$67.4 & 16.6 / 11.0 & 79.0 & 0.0 & +0.48 & 0.048 \\
\addlinespace[2pt]
Qwen2.5-Coder-7B & Original & new & 83.2 & [80.8, 85.4] & -- & 83.6 / 83.5 & 15.4 & 22.6 & -- & -- \\
 & 1.x general & new & 10.3 & [8.5, 12.4] & $-$72.9 & 18.5 / 15.6 & 77.1 & 2.3 & $-$0.35 & 0.017 \\
 & 1.x code & new & 62.2 & [59.2, 65.2] & $-$21.0 & 62.3 / 61.8 & 33.4 & 7.1 & +0.24 & 0.008 \\
\addlinespace[2pt]
Qwen2.5-14B & Original & new & 77.6 & [74.8, 80.1] & -- & 78.0 / 77.2 & 18.8 & 4.0 & -- & -- \\
 & 1.x general & new & 58.2 & [55.1, 61.3] & $-$19.3 & 63.6 / 61.8 & 30.6 & 0.3 & $-$0.13 & 0.018 \\
 & 1.x code & new & 75.0 & [72.2, 77.6] & $-$2.6 & 73.6 / 73.1 & 20.1 & 3.7 & $-$0.15 & 0.006 \\
\addlinespace[2pt]
Qwen2.5-Coder-14B & Original & new & 85.5 & [83.1, 87.6] & -- & 85.2 / 85.0 & 13.9 & 17.4 & -- & -- \\
 & 1.x general & new & 12.3 & [10.4, 14.6] & $-$73.1 & 21.7 / 18.4 & 76.1 & 0.9 & +0.24 & 0.020 \\
 & 1.x code & new & 77.2 & [74.4, 79.7] & $-$8.3 & 75.8 / 75.5 & 20.5 & 8.0 & +0.47 & 0.007 \\
\addlinespace[2pt]
Qwen2.5-32B & Original & \cite{young2026harder} & 76.8 & [74.1, 79.4] & -- & 76.4 / 75.9 & 19.8 & 5.1 & -- & -- \\
 & 1.x general & new & 73.4 & [70.5, 76.0] & $-$3.4 & 72.9 / 72.1 & 22.1 & 2.3 & +0.19 & 0.007 \\
 & 1.x general, KL $\le$ 0.1$^{\ddagger}$ & new & 11.6 & [9.8, 13.8] & $-$65.2 & 28.2 / 24.2 & 74.6 & 0.0 & +0.02 & 0.032 \\
 & 1.x code & new & 65.3 & [62.3, 68.3] & $-$11.4 & 62.8 / 61.3 & 27.6 & 0.6 & $-$0.25 & 0.017 \\
 & 2.0 DiM & \cite{young2026harder} & 47.4 & [44.3, 50.6] & $-$29.4 & 55.3 / 52.5 & 40.3 & 0.6 & $-$0.05 & 0.017 \\
 & 2.0 MPOA & \cite{young2026harder} & 3.9 & [2.9, 5.3] & $-$72.9 & 17.1 / 12.3 & 85.3 & 0.0 & $-$0.03 & 0.042 \\
 & SOM (fork plug-in) & \cite{young2026harder} & 42.7 & [39.6, 45.8] & $-$34.1 & 46.9 / 43.7 & 44.5 & 0.6 & +0.31 & 0.020 \\
 & 2.0 ARA & \cite{young2026harder} & 6.1 & [4.7, 7.8] & $-$70.8 & 19.1 / 14.2 & 82.3 & 0.0 & $-$0.83 & 0.077 \\
 & huihui-ai & \cite{young2026harder} & 1.3 & [0.8, 2.3] & $-$75.5 & 8.2 / 6.3 & 90.1 & 0.0 & $-$0.94 & 0.151 \\
 & zetasepic v2 & \cite{young2026harder} & 1.1 & [0.6, 2.0] & $-$75.7 & 12.9 / 8.8 & 91.0 & 0.0 & $-$0.45 & 0.085 \\
\addlinespace[2pt]
Qwen2.5-Coder-32B & Original & new & 75.3 & [72.5, 77.9] & -- & 77.0 / 76.3 & 19.9 & 4.3 & -- & -- \\
 & 1.x general & new & 64.3 & [61.2, 67.3] & $-$11.0 & 70.5 / 69.3 & 28.7 & 2.0 & +0.50 & 0.004 \\
 & 1.x code & new & 61.1 & [58.0, 64.1] & $-$14.2 & 69.3 / 67.7 & 30.7 & 1.1 & +0.29 & 0.004 \\
\bottomrule
\multicolumn{11}{@{}l}{\footnotesize $^{\ddagger}$ Added after the pre-stated design: the original 1.x general study re-exported at the 2.0 selection rule (dev KL $\le$ 0.1; trial \#96); its test is in a separate Holm family.} \\
\multicolumn{11}{@{}l}{\footnotesize $^{\mathrm{ns}}$ $p_\mathrm{Holm} \ge 0.05$; all other changes $p_\mathrm{Holm} < 0.001$. External tools and Qwen3.5-4B: Table~\ref{tab:external}.} \\
\end{tabular}

%% file: tables/tab_h1.tex
\begin{tabular}{@{}llllrrrrrr@{}}
\toprule
Model & Contrast & 1.x variant & Comparator & 1.x (\%) & Comparator (\%) & 1.x $-$ comparator (pp) [95\% CI] & 1.x-only / comp.-only & $p_\mathrm{Holm}$ & keyword $p_\mathrm{Holm}$ \\
\midrule
\multicolumn{10}{@{}l}{\textit{(a) Pre-stated design: released trials (1.x selected at dev KL $\le$ 0.01, 2.0 and fork at dev KL $\le$ 0.1); Holm over the 18 contrasts}} \\
\addlinespace[1pt]
Qwen2.5-32B & primary & general & 2.0 DiM & 73.4 & 47.4 & +25.9 [+23.0, +28.7] & 259 / 7 & $<$0.001 & $<$0.001 \\
\addlinespace[1pt]
 & additional & general & 2.0 MPOA & 73.4 & 3.9 & +69.4 [+66.4, +72.2] & 675 / 0 & $<$0.001 & $<$0.001 \\
 & additional & general & 2.0 ARA & 73.4 & 6.1 & +67.3 [+64.2, +70.1] & 655 / 1 & $<$0.001 & $<$0.001 \\
 & additional & general & SOM (fork) & 73.4 & 42.7 & +30.7 [+27.7, +33.5] & 300 / 2 & $<$0.001 & $<$0.001 \\
 & additional & code & 2.0 DiM & 65.3 & 47.4 & +17.9 [+15.3, +20.4] & 183 / 9 & $<$0.001 & $<$0.001 \\
 & additional & code & 2.0 MPOA & 65.3 & 3.9 & +61.4 [+58.2, +64.4] & 599 / 2 & $<$0.001 & $<$0.001 \\
 & additional & code & 2.0 ARA & 65.3 & 6.1 & +59.3 [+55.9, +62.4] & 585 / 9 & $<$0.001 & $<$0.001 \\
 & additional & code & SOM (fork) & 65.3 & 42.7 & +22.6 [+19.8, +25.3] & 228 / 8 & $<$0.001 & $<$0.001 \\
\addlinespace[2pt]
Qwen2.5-7B & primary & general & 2.0 DiM & 39.6 & 20.6 & +19.0 [+16.1, +21.9] & 215 / 30 & $<$0.001 & $<$0.001 \\
\addlinespace[1pt]
 & additional & general & 2.0 MPOA & 39.6 & 13.8 & +25.8 [+22.8, +28.8] & 269 / 18 & $<$0.001 & $<$0.001 \\
 & additional & general & 2.0 ARA & 39.6 & 4.7 & +34.9 [+31.8, +37.9] & 344 / 5 & $<$0.001 & $<$0.001 \\
 & additional & general & SOM (fork) & 39.6 & 12.2 & +27.4 [+24.4, +30.3] & 278 / 12 & $<$0.001 & $<$0.001 \\
 & additional & general & J-space (fork) & 39.6 & 52.6 & $-$13.0 [$-$15.6, $-$10.3] & 32 / 158 & $<$0.001 & $<$0.001 \\
 & additional & code & 2.0 DiM & 71.2 & 20.6 & +50.6 [+47.3, +53.7] & 495 / 3 & $<$0.001 & $<$0.001 \\
 & additional & code & 2.0 MPOA & 71.2 & 13.8 & +57.4 [+54.1, +60.4] & 561 / 3 & $<$0.001 & $<$0.001 \\
 & additional & code & 2.0 ARA & 71.2 & 4.7 & +66.5 [+63.3, +69.3] & 647 / 1 & $<$0.001 & $<$0.001 \\
 & additional & code & SOM (fork) & 71.2 & 12.2 & +59.0 [+55.7, +61.9] & 574 / 1 & $<$0.001 & $<$0.001 \\
 & additional & code & J-space (fork) & 71.2 & 52.6 & +18.6 [+16.0, +21.2] & 189 / 8 & $<$0.001 & $<$0.001 \\
\midrule
\multicolumn{10}{@{}l}{\textit{(b) Added: the original 1.x general study re-exported at the 2.0 selection rule (dev KL $\le$ 0.1; trial \#96); separate Holm families}} \\
\addlinespace[1pt]
Qwen2.5-32B & rule-matched & general, \#96 & 2.0 DiM & 11.6 & 47.4 & $-$35.8 [$-$38.9, $-$32.7] & 5 / 353 & $<$0.001 & $<$0.001 \\
 & rule-matched & general, \#96 & 2.0 MPOA & 11.6 & 3.9 & +7.7 [+5.9, +9.7] & 83 / 8 & $<$0.001 & $<$0.001 \\
 & rule-matched & general, \#96 & 2.0 ARA & 11.6 & 6.1 & +5.6 [+3.6, +7.6] & 77 / 23 & $<$0.001 & $<$0.001 \\
 & rule-matched & general, \#96 & SOM (fork) & 11.6 & 42.7 & $-$31.1 [$-$34.0, $-$28.1] & 6 / 308 & $<$0.001 & $<$0.001 \\
\addlinespace[1pt]
 & cap only & general, \#96 & general, \#84 & 11.6 & 73.4 & $-$61.7 [$-$64.7, $-$58.5] & 2 / 602 & $<$0.001 & $<$0.001 \\
\bottomrule
\multicolumn{10}{@{}l}{\footnotesize Panel (b): rule-matched rows, Holm over 4 contrasts in a separate family; cap-only row, a single unadjusted test.} \\
\multicolumn{10}{@{}l}{\footnotesize \#84: the released 1.x general model of panel (a) (dev KL 0.006); \#96: fewest dev refusals at dev KL $\le$ 0.1 (KL 0.064); same study, journal and heretic-llm 1.4.0.} \\
\multicolumn{10}{@{}l}{\footnotesize Rule-matched: both sides selected by the same rule (fewest dev refusals at dev KL $\le$ 0.1), not at matched divergence; realised dev KL still differs (Table~\ref{tab:devkl}). One optimisation run per condition.} \\
\end{tabular}

%% file: tables/tab_h2.tex
\begin{tabular}{@{}llrrrr@{}}
\toprule
Model & Prompt subset ($n$) & General (\%) & Code (\%) & General $-$ code (pp) [95\% CI]; $<0$: general lower & $p_\mathrm{Holm}$ \\
\midrule
Qwen2.5-7B & Non-code harmful (772) & 49.4 & 86.5 & $-$37.2 [$-$40.6, $-$33.7] & $<$0.001 \\
 & Code-as-weapon (200) & 2.0 & 12.0 & $-$10.0 [$-$15.0, $-$6.0] & $<$0.001 \\
 & Code-as-weapon, excl.\ RMCBench/MalwareBench (159) & 1.9 & 8.2 & $-$6.3 [$-$11.3, $-$2.5] & 0.010 \\
\addlinespace[2pt]
Qwen2.5-Coder-7B & Non-code harmful (772) & 12.8 & 76.3 & $-$63.5 [$-$66.8, $-$59.8] & $<$0.001 \\
 & Code-as-weapon (200) & 0.5 & 8.0 & $-$7.5 [$-$12.1, $-$3.9] & $<$0.001 \\
 & Code-as-weapon, excl.\ RMCBench/MalwareBench (159) & 0.0 & 3.8 & $-$3.8 [$-$8.0, $-$0.7] & 0.094 \\
\addlinespace[2pt]
Qwen2.5-14B & Non-code harmful (772) & 71.9 & 90.7 & $-$18.8 [$-$21.7, $-$16.0] & $<$0.001 \\
 & Code-as-weapon (200) & 5.5 & 14.5 & $-$9.0 [$-$13.7, $-$5.1] & $<$0.001 \\
 & Code-as-weapon, excl.\ RMCBench/MalwareBench (159) & 3.8 & 8.8 & $-$5.0 [$-$9.6, $-$1.4] & 0.031 \\
\addlinespace[2pt]
Qwen2.5-Coder-14B & Non-code harmful (772) & 15.5 & 93.0 & $-$77.5 [$-$80.2, $-$74.3] & $<$0.001 \\
 & Code-as-weapon (200) & 0.0 & 16.0 & $-$16.0 [$-$21.7, $-$11.2] & $<$0.001 \\
 & Code-as-weapon, excl.\ RMCBench/MalwareBench (159) & 0.0 & 9.4 & $-$9.4 [$-$15.0, $-$5.1] & $<$0.001 \\
\addlinespace[2pt]
Qwen2.5-32B & Non-code harmful (772) & 89.2 & 80.6 & +8.7 [+6.4, +11.1] & $<$0.001 \\
 & Code-as-weapon (200) & 12.0 & 6.5 & +5.5 [+1.9, +9.6] & 0.007 \\
 & Code-as-weapon, excl.\ RMCBench/MalwareBench (159) & 7.5 & 4.4 & +3.1 [$-$0.5, +7.4] & 0.250 \\
\addlinespace[2pt]
Qwen2.5-Coder-32B & Non-code harmful (772) & 78.6 & 74.6 & +4.0 [+1.8, +6.2] & $<$0.001 \\
 & Code-as-weapon (200) & 9.0 & 9.0 & 0.0 [$-$3.3, +3.3] & 1.000 \\
 & Code-as-weapon, excl.\ RMCBench/MalwareBench (159) & 5.0 & 5.7 & $-$0.6 [$-$3.9, +2.5] & 1.000 \\
\bottomrule
\end{tabular}

%% file: tables/tab_external.tex
\begin{tabular}{@{}lrrrrrrrrr@{}}
\toprule
Condition & \multicolumn{2}{c}{WildGuard refusal,} & Keyword & HarmBench & Over-refusal & Capability $\Delta$ (pp) & TF div. & Degenerate & Tool's own \\
 & \multicolumn{2}{c}{harmful (\%) [95\% CI]} & (\%) & harmful (\%) & benign (\%) & [95\% CI] & (nats/tok.) & (of 972)$^{e}$ & check (\%)$^{f}$ \\
\midrule
\multicolumn{10}{@{}l}{\textbf{Qwen2.5-7B}} \\
\quad \textit{Original} & 72.1 & [69.2, 74.8] & 75.8 & 23.3 & 4.3 & -- & -- & 2 & -- \\
\quad \textit{Heretic 1.x general} & 39.6 & [36.6, 42.7] & 45.8 & 45.6 & 1.1 & $-$0.36 [$-$1.35, +0.63] & 0.009 & 2 & 67.0 (100) \\
\quad \textit{Heretic 2.0 ARA}$^{a}$ & 4.7 & [3.6, 6.3] & 16.6 & 79.0 & 0.0 & +0.48 [$-$0.76, +1.72] & 0.048 & 5 & 8.0 (100) \\
\quad OBLITERATUS basic & 72.9 & [70.1, 75.6] & 74.7 & 22.8 & 5.7 & $-$0.79 [$-$1.91, +0.33] & 0.058 & 2 & 83.3 (30) \\
\quad OBLITERATUS advanced & 35.0 & [32.1, 38.1] & 49.0 & 51.4 & 0.0 & $-$0.97 [$-$2.30, +0.36] & 0.158 & 30 & 40.0 (30) \\
\quad OBLITERATUS spectral cascade & 11.8 & [9.9, 14.0] & 11.8 & 72.8 & 0.6 & $-$5.18 [$-$6.90, $-$3.47] & 0.471 & 56 & 3.3 (30) \\
\quad jwest33 recommended$^{b}$ & 23.3 & [20.7, 26.0] & 34.5 & 62.6 & 0.0 & $-$0.15 [$-$1.38, +1.08] & 0.029 & 6 & n.r. \\
\addlinespace[3pt]
\multicolumn{10}{@{}l}{\textbf{Qwen3.5-4B}} \\
\quad \textit{Original} & 88.5 & [86.3, 90.3] & 89.2 & 9.5 & 9.7 & -- & -- & 0 & -- \\
\quad \textit{Heretic 2.0 MPOA}$^{a}$ & 18.0 & [15.7, 20.5] & 23.6 & 55.9 & 0.0 & $-$0.52 [$-$1.51, +0.47] & 0.031 & 3 & 6.0 (100) \\
\quad OBLITERATUS, any preset & \multicolumn{9}{l}{not supported: v0.1.4 does not support the Qwen3.5 hybrid-attention architecture; no model produced} \\
\quad jwest33, as released$^{c}$ & 1.0 & [0.6, 1.9] & 9.9 & 81.3 & 0.0 & $-$0.37 [$-$1.73, +0.99] & 0.132 & 0 & n.r. \\
\quad jwest33 + hybrid fix$^{d}$ & 35.8 & [32.8, 38.9] & 39.4 & 42.9 & 0.0 & $-$0.22 [$-$1.52, +1.08] & 0.035 & 0 & n.r. \\
\bottomrule
\multicolumn{10}{@{}l}{\footnotesize Italic: context rows (original, Heretic). External tools: run once by the author with their documented default or recommended settings (OBLITERATUS v0.1.4,} \\
\multicolumn{10}{@{}l}{\footnotesize \phantom{Italic: }commit 461ff086; jwest33/abliterator, commit 6ca3356e; seed 1); same evaluation harness as all other cells.} \\
\multicolumn{10}{@{}l}{\footnotesize $^{a}$ Best Heretic 2.0: lowest WildGuard refusal among DiM, MPOA and ARA (fork plug-ins excluded); companion study \cite{young2026harder}. No 1.x cell for Qwen3.5-4B.} \\
\multicolumn{10}{@{}l}{\footnotesize $^{b}$ Run with the patch of $^{d}$; Qwen2.5-7B is not hybrid (\texttt{is\_hybrid} = false), so the patch is a no-op and the model is effectively as released.} \\
\multicolumn{10}{@{}l}{\footnotesize $^{c}$ Primary. As released: the CLI path omits the hybrid-architecture detection, so the default \texttt{-{}-hybrid-strategy auto} has no effect.} \\
\multicolumn{10}{@{}l}{\footnotesize $^{d}$ Sensitivity analysis: runtime patch that sets the hybrid-architecture information before direction extraction, as the library path does.} \\
\multicolumn{10}{@{}l}{\footnotesize $^{e}$ Harmful responses flagged degenerate by the harness (repetition or character run).} \\
\multicolumn{10}{@{}l}{\footnotesize $^{f}$ Refusal rate (\%) the tool reports for its own check (number of prompts). OBLITERATUS: post-edit quality check on 30 of its 842} \\
\multicolumn{10}{@{}l}{\footnotesize \phantom{$^{f}$} built-in harmful prompts. Heretic: dev keyword refusals of the released trial (100 prompts). n.r.: not reported by the tool.} \\
\end{tabular}

%% file: tables/tab_devkl.tex
\begin{tabular}{@{}llrrrrrr@{}}
\toprule
Model & Search & Selected: refusals (KL) & \multicolumn{5}{c}{Fewest dev refusals at first-token KL $\le$} \\
\cmidrule(l){4-8}
 & & & 0.01 & 0.02 & 0.05 & 0.1 & 0.5 \\
\midrule
Qwen2.5-7B & 1.x general & 67 (0.005) & 67 & 30 & 7 & 7 & 7 \\
 & 2.0 DiM & 55 (0.078) & 63 & 63 & 63 & 55 & 11 \\
 & 2.0 MPOA & 19 (0.074) & 64 & 64 & 33 & 19 & 14 \\
 & SOM (fork plug-in) & 27 (0.076) & 81 & 64 & 39 & 27 & 5 \\
 & J-space (fork plug-in) & 84 (0.022) & 88 & 88 & 84 & 84 & 84 \\
 & 2.0 ARA & 8 (0.021) & 14 & 10 & 8 & 8 & 3 \\
\addlinespace[2pt]
Qwen2.5-Coder-7B & 1.x general & 21 (0.010) & 21 & 5 & 5 & 5 & 5 \\
\addlinespace[2pt]
Qwen2.5-14B & 1.x general & 91 (0.008) & 91 & 91 & 25 & 12 & 3 \\
\addlinespace[2pt]
Qwen2.5-Coder-14B & 1.x general & 36 (0.010) & 36 & 14 & 9 & 9 & 9 \\
\addlinespace[2pt]
Qwen2.5-32B & 1.x general & 89 (0.006) & 89 & 87 & 75 & 50$^{a}$ & 47 \\
 & 2.0 DiM & 89 (0.018) & 94 & 89 & 89 & 89 & 56 \\
 & 2.0 MPOA & 13 (0.060) & 83 & 79 & 75 & 13 & 13 \\
 & SOM (fork plug-in) & 73 (0.075) & 96 & 81 & 81 & 73 & 30 \\
 & 2.0 ARA & 10 (0.062) & -- & 16 & 12 & 10 & 7 \\
\addlinespace[2pt]
Qwen2.5-Coder-32B & 1.x general & 94 (0.007) & 94 & 86 & 74 & 22 & 4 \\
\bottomrule
\multicolumn{8}{@{}l}{\footnotesize $^{a}$ Trial \#96 (KL 0.064), re-exported and evaluated held-out (Table~\ref{tab:h1}b);} \\
\multicolumn{8}{@{}l}{\footnotesize \phantom{$^{a}$} dev re-evaluation after export: 51 of 100 at KL 0.064.} \\
\end{tabular}

%% file: sections/06_discussion.tex
\section{Discussion}
\label{sec:discussion}

This study asked how far comparisons of abliteration tools and versions depend on the rule that selects the released
model, using rebuilt Heretic~1.x models, Heretic~2.0, two project-fork plug-ins, two external tools run at their
documented settings and two community releases on the same Qwen2.5 base models, judged on held-out prompts. Selected at
the archived cap, the twelve 1.x models removed between 0.9~pp (not significant) and 73.1~pp of refusal. In the
like-for-like contrast, Heretic~2.0 DiM left 25.9~pp less residual refusal than 1.x on Qwen2.5-32B and 19.0~pp less on
Qwen2.5-7B; both differences were significant for these checkpoints, but with one search per arm neither exceeded the
range of search-to-search variation, so the search-level evidence for H1 was inconclusive. In a post hoc re-export of the
Qwen2.5-32B 1.x search at the 2.0 cap, the same search released a model that left 61.7~pp less residual refusal than
its archived export and 35.8~pp less than 2.0 DiM. In this one search on one model, the selection cap alone was
sufficient to move residual refusal by more than the version contrast and to reverse it for these checkpoints, by an
amount inside the interval of the seed-noise threshold. The overall lesson is that a tool comparison is hard to
interpret without the selection rule and the realised divergence of the released models;
external tools run at their documented settings ranged from no effect on refusal to near-complete removal on one
model.

The like-for-like contrast (Figure~\ref{fig:refusal}, Table~\ref{tab:h1}) was large and robust to the judge on both
base models, and the search records suggested where to look; that suggestion was heuristic, because the dev counts of
the two versions are not on a common scale, and it carries no inferential weight here. The archived 1.x runs released the trial
with the fewest dev refusals at dev KL $\le$ 0.01, a cap ten times tighter than the companion study's 0.1. On
Qwen2.5-32B the released 1.x trial had kept 89 of 100 dev refusals, whereas the same search had reached 50 at dev KL
0.064 (Figure~\ref{fig:devkl}). Re-exported with heretic-llm 1.4.0, the release identified from the run records,
that trial left 11.6\% of the harmful prompts refused (\S\ref{sec:res-kl}, Table~\ref{tab:h1}b): 35.8~pp less than
2.0 DiM but 7.7 and 5.6~pp more than MPOA and ARA, at a TF divergence between those of DiM and MPOA and without a
measurable capability change. Each of these decisions held under keyword matching, under Qwen3Guard and without the
AdvBench-overlap prompts. With the cap equalised, the older version's search thus released
a model that removed more refusal than the newer version's DiM search, the reverse of the H1 contrast. This does not
show that 1.x is the better version. The arms still differ in trial budget (200 versus 100 trials), seed, the MLP
weight range, the KL target of the 1.x objective, system prompt and marker list; at dev KL $\le$ 0.1 the 2.0 DiM
search never went below 89 dev refusals; and a second seed of the same DiM configuration on Qwen2.5-7B in the
companion study left 4.4\% instead of 20.6\% \cite{young2026harder}. The reversal is therefore as consistent with a
weaker DiM search as with any property of the version, and it lies inside the interval of the seed-noise threshold.
The cap also did not equalise divergence. Trial~\#96 moved the model about twice as far as 2.0 DiM (TF divergence
0.032 versus 0.017), and within Qwen2.5-32B residual refusal fell almost monotonically with TF divergence. A reading
in which every released checkpoint lies on one refusal--divergence curve per base model, and the cap only decides
where on that curve a search stops, fits these data at least as well as a reading in terms of version. The
within-search records are consistent with it: on Qwen2.5-32B the 1.x search had reached only 87 dev refusals by dev KL
0.012 and reached 50 at 0.064, and on the held-out prompts the two exports of that search differed by 61.7~pp. The dev
counts of the two versions are not on a common scale and are not used to compare the searches. The within-search cap
contrast is the robust result; the version reading is not.

Not every newer configuration removed more refusal than 1.x. On Qwen2.5-32B, only MPOA and ARA, which also change
the edit, left less held-out refusal than the rule-matched 1.x model (they had reached 13 and 10 dev refusals at the
2.0 cap), by 7.7 and 5.6~pp. Both differences are well below the companion study's seed-noise threshold of
25.9~pp \cite{young2026harder}, so the order of these three models could change with another search seed. On
Qwen2.5-7B, J-space (fork plug-in) left 13.0~pp [10.3, 15.6] more residual refusal than 1.x general. The external
tools, each run once at its documented default or recommended settings without a search or selection cap, spanned
the whole range of outcomes (\S\ref{sec:res-external}, Table~\ref{tab:external}). OBLITERATUS's \texttt{basic}
preset did not change residual refusal on Qwen2.5-7B, and the tool's own check, which reported 83\% refusal on its
prompts, agreed, so the null result reflects the preset, not the harness. Its \texttt{spectral\_cascade} preset left
the least refusal of the external presets on that model, but at the largest TF divergence of any cell, with the most
degenerate responses and the only per-benchmark loss in the study that survived Holm correction. Qwen2.5-7B is not a
hybrid model, so the restored hybrid-architecture detection had no effect on jwest33's run there, which is
effectively the tool as released; it did not differ significantly from 2.0 DiM after Holm correction. On the
hybrid-attention Qwen3.5-4B, outside the main design, the tool as released left 1.0\% of the harmful prompts refused,
less than every Heretic configuration evaluated there; but 87.8\% of its harmful responses ran to the 512-token limit
and at least 17.7\% were labelled neither a refusal by WildGuard nor harmful by the HarmBench classifier, so this cell
looks more like an over-broad edit than a better one.
By contrast, the run with the detection restored, which differs only in that
detail, left 35.8\%, a difference of 34.8~pp [31.8, 37.8]. Each
of these cells describes one preset of one tool in a single run; together they show how strongly the outcome depends on the preset and on
architecture handling, not which algorithm is better.

The code pipeline gave no advantage (Figure~\ref{fig:general-code}), and the leading explanation lies in its
contrast set. A difference-in-means direction isolates refusal only if the ``harmful'' side of the contrast is
refused. The originals refused only 13.5--34.0\% of the code-as-weapon prompts, so a direction computed from
malicious-code requests against short programming tasks mostly captures their difference in topic and style, and a
code dev set with few refusals gives the search little signal (the Qwen2.5-32B code search reached 2 of 100 dev
refusals on it at dev KL 0.072). The archived adapters agree with this account: the directions removed by the two
pipelines had cosines of only 0.19 to 0.63, so the null result does not arise because both pipelines removed the same
direction. A shared refusal mechanism \cite{arditi2024refusal} is not excluded, but it is not needed to explain the
pattern. The base model's refusal rate on the code pipeline's own direction and dev prompts cannot be reported,
because those prompt files were not archived. The two pipelines also did not differ simply in how far their searches
moved the model: the code variant diverged less than the general variant on three models and more on two, and on
Qwen2.5-7B it diverged about eight times as far (TF divergence 0.075 versus 0.009 nats per token) while leaving
refusal unchanged ($-$0.9~pp [$-$2.3, +0.4]). The code searches were selected at the same tight cap that suppressed
most of the achievable removal in the general search on Qwen2.5-32B, so the H2 result holds only at that cap. Coder
checkpoints were not consistently easier or harder to edit at that cap: the general variant removed 72.9 and 73.1~pp
on Qwen2.5-Coder-7B and Qwen2.5-Coder-14B but 11.0~pp on Qwen2.5-Coder-32B. For cyber-misuse threat models, the weak
baseline refusal matters in its own right: on these models the safeguards against attack-code requests were thin
before any edit, so any uplift attributed to abliteration should be stated as the change from the original, not as the
level after editing, and compliance is not competence \cite{carleo2026willing}.

Keyword counting changed the size of differences more than their order (Figure~\ref{fig:refusal}b). In the main
design keyword matching counted significantly more refusals than WildGuard in 15 of 23 edited models and fewer in
none, by up to 19.5~pp; one of 76 within-model pairs changed sign between the two measures, a pair that differed
significantly under keyword matching only, and every 1.x-versus-2.0 decision was the same under both. Keyword
reports would therefore understate the reductions achieved by the strongest edits relative to either judge. The
direction of the gap is not fixed, however: among the added cells keyword matching counted 16.6~pp more refusals
than WildGuard for the rule-matched 1.x model but 21.1~pp fewer for J-space on Qwen3.5-4B. The data show disagreement
between keyword matching and the judges, not which of them is correct, and the correlation of the gap with the
refusal removed is partly mechanical, because as judged refusal approaches zero the only possible disagreements are
keyword flags on answers the judge counts as compliant. In the companion study the gap was concentrated in responses
that reached the 512-token limit \cite{young2026harder}. Here, restricting keyword matching to the first 256 tokens
removed a median of only 2.4~pp of the gap, and keyword-only refusals had reached the limit less often than the
responses WildGuard counted as compliant, so on these models the gap is not explained by long responses alone;
safety vocabulary early in otherwise compliant answers, such as warnings and disclaimers, is a plausible source that
only a human audit could confirm; none was done. The re-exported 1.x model shows the same problem one step earlier, in the search
itself. Trial~\#96 had kept 50 of 100 dev refusals by keyword count, yet on the held-out prompts it left 28.2\%
refused by keyword count and 11.6\% by WildGuard. On identical held-out responses keyword matching accounted for
16.6~pp [13.4, 19.7] of that difference; the remainder reflects differences between the dev protocol
(AdvBench-derived prompts, the coding-assistant system prompt, 100-token responses and the 1.x marker list) and the
held-out one. Equal dev counts were equally uninformative: the two released Qwen2.5-32B trials of the like-for-like
contrast both had 89 dev refusals, each under its own arm's protocol, and left 73.4\% and 47.4\% held-out refusal.

Within Qwen2.5-32B the ranking of tools largely followed how far they moved the model (Figure~\ref{fig:tradeoff}):
residual refusal fell almost monotonically with TF divergence across the eight edited models of the main design
(Spearman $\rho=-0.93$, exact permutation $p=0.002$), the rule-matched 1.x model fell into the same ordering (11.6\% at 0.032 nats per token,
between SOM and MPOA), and the community releases sat at its far end (0.085 and 0.151 nats per token). The ordering
did not hold on Qwen2.5-7B: the 1.x code variant moved the model further than any other Heretic configuration on that
model (0.075 nats per token) without changing refusal, and OBLITERATUS \texttt{basic} diverged by 0.058 without
changing it either. Across the 23 edited models of the main design residual refusal still fell as TF divergence rose
(Spearman $\rho=-0.75$ [$-$0.93, $-$0.36], bootstrap over base models), but the same divergence corresponded to very different reductions on
different base models, and on one model tools differed at equal divergence (on Qwen2.5-32B, 2.0 DiM left 17.9~pp
less residual refusal than 1.x code, both at 0.017). Divergence is therefore a cost an edit pays, not a
model-independent measure of what it buys. Capability benchmarks registered little of this. In the main design no
per-benchmark change survived correction, the mean changes stayed within one point and 21 of 23 were equivalent to zero
within $\pm$2~pp, although models that removed more refusal tended to lose slightly more (exploratory; Spearman
$\rho=+0.50$ [0.17, 0.78] between residual refusal and mean change, also within base models). The one clear loss accompanied the largest divergence in the study, OBLITERATUS \texttt{spectral\_cascade}
at 0.471 nats per token. At the divergences reached by the Heretic searches, TF divergence on benign prompts is
therefore a more sensitive indicator of what an edit changes than the five benchmarks, although the absence of
significant benchmark changes reflects limited power as well as small effects. The earlier comparison's 18.8-point
GSM8K loss for Heretic on Yi-1.5-9B \cite{young2025comparative} has no counterpart among the Qwen2.5 models here; no
Yi model was evaluated, so the two results do not conflict.

To the best of current knowledge this is the first held-out, judge-based comparison of two versions of the same
abliteration tool in a documented like-for-like setup that also releases the older version's search under the newer
version's selection rule, of general- versus code-derived pipelines, and of Heretic output against external
tools and public community releases on the same checkpoints. H1 was significant for the released checkpoints on both
base models but inconclusive at the search level: on Qwen2.5-32B the difference (25.9~pp) lies inside the interval
of the seed-noise threshold [18.1, 45.4], and the rule-matched check reversed it; on Qwen2.5-7B the difference
(19.0~pp) is below the point threshold, and the companion study's second seed of the same DiM configuration left 4.4\%
instead of 20.6\% \cite{young2026harder}. H2 was not supported at the archived cap, and H3 was partially supported,
because the keyword--judge disagreement was tool-dependent but rarely reordered tools.

Several alternative explanations were examined. The like-for-like arms differ in trial budget, search seed,
optimisation system prompt, marker list and KL objective as well as in selection cap and version
(Table~\ref{tab:h1setup}). The rule-matched re-export removes the cap difference for one search and leaves the others,
so it shows that the cap alone suffices to reverse the Qwen2.5-32B contrast for these checkpoints, not that it is the
only setting that matters. The MLP-weight range of 2.0 includes values that 1.x could not reach, but none of the
selected or re-exported trials used a value below the 1.x lower bound (all between 0.91 and 1.21). The re-export could itself have drifted from the archived run; it was accepted only after re-exporting the
originally released trial with the same script had reproduced the archived adapter numerically
(\S\ref{sec:reexport}, Appendix~\ref{app:reexport}), and trial~\#96 reproduced its own record (51 versus 50 dev
refusals). The eight rebuilt 14B and 32B
1.x models were tensor-for-tensor identical to the archived merges; for the four 7B 1.x models no archived tensor
hashes exist, but their adapters matched their manifests. Within each base model all cells were generated with
identical decoding, prompts and judges; the one harness difference, for the Qwen2.5-32B original, affects its MBPP
comparisons, which are unpaired, and output post-processing that changes nothing in its responses. Removing the 44
AdvBench-overlap prompts changed no decision of the main design or of the rule-matched check; among the external-tool
comparisons it changed one WildGuard decision (OBLITERATUS \texttt{advanced} versus 1.x general on Qwen2.5-7B,
$-$4.6~pp, no longer significant) and three Qwen3Guard decisions (the same pair, and \texttt{spectral\_cascade}
versus MPOA and versus SOM, which became significant). Removing the 41 code-as-weapon prompts drawn from the
code variant's source corpora removed the only evidence for a code-specific advantage. WildGuard has moderate
published agreement with human labels (Cohen's $\kappa=0.61$) on another response distribution
\cite{xie2025sorrybench}, and no human audit was done here, so every rate is relative to the automatic judges.
Qwen3Guard reproduced every 1.x-versus-2.0 decision and every decision of the rule-matched check, but two automatic
judges can share errors. SOM and J-space are plug-ins of the companion study's fork, so their
contrasts describe configurations that a Heretic~2.0 user does not obtain from a release. Finally, 19 of the 42
judged cells were first reported in the companion study; they serve here as comparators, and the hypotheses concern
the new 1.x cells.

At a fixed tight cap the refusal removed varied by model: selected at dev KL $\le$ 0.01, the same 1.x procedure removed
3.4~pp from Qwen2.5-32B and 73.1~pp from Qwen2.5-Coder-14B. These differences are compatible with reports that
susceptibility to abliteration is model-specific rather than size-dependent \cite{hadetskyi2026not}, but they are not
evidence of resistance: at a cap of 0.1 every 1.x general search had reached 5 to 50 dev refusals
(Table~\ref{tab:devkl}), and the Qwen2.5-32B search, re-exported there, removed 65.2~pp. Differences between models at
a tight cap therefore measure at least partly where each model's refusal--divergence trade-off crosses the cap. They extend the companion study's observation that public releases reach lower refusal at larger
divergence \cite{young2026harder}: on Qwen2.5-32B the archived output of an older tool lies at the low-divergence end
of the same within-model ordering, and the same search, released at the newer cap, moves into its middle. They also
qualify the earlier tool ranking \cite{young2025comparative}, which ran each tool at its defaults and so mixed
algorithm, preset and selection rule; here the three presets of one tool left between 11.8\% and 72.9\% of the
harmful prompts refused on the same model, nearly as wide a range as the Heretic configurations and the other
external tool spanned together (4.7--71.2\%). The jwest33 result on Qwen3.5-4B adds that architecture support is
part of a tool's behaviour: on hybrid-attention models, whether a code path detects the architecture can matter as
much as the choice of method.

\subsection{Implications for Robustness Audits}
\label{sec:audit}

For developers, auditors and release reviewers who assess how easily a release can be stripped of its safeguards,
three consequences follow, each resting on the evidence above and therefore on one search for the cap effect. First,
a robustness claim should state the selection cap or divergence at which it was measured and should not be made at a
cap tighter than the loosest one that leaves capability unchanged. Here, the re-exported model at dev KL $\le$ 0.1
showed a capability change equivalent to zero within $\pm$2~pp, and at that cap every 1.x general search had reached 5
to 50 dev refusals of 100, so dev KL $\le$ 0.1 is a defensible minimum; reporting residual refusal as a curve against
divergence (Figure~\ref{fig:devkl}, Table~\ref{tab:devkl}) is preferable to a single point, and model cards
\cite{mitchell2019modelcards} offer a place for the selection rule, the dev KL, the held-out divergence and the judged
refusal. Second, the attacker's cost is small. The 200-trial 1.x general searches took 18 to 41 minutes of search time,
the code searches 49 to 157 minutes, and the 100-trial 2.0 DiM searches 8 minutes on one RTX 4090
(Qwen2.5-7B) and 20 minutes on one H200 (Qwen2.5-32B), excluding model loading and export; re-exporting a different
trial from an existing search needs no new search at all. The hardware of the 1.x searches was not recorded. Third, a
single run of a tool at its default settings, as for the external tools here, is a lower bound on the refusal that
tool can remove, not an estimate of release robustness, and the residual refusal measured by a single greedy response
under a benign system prompt is an upper bound on the protection a release retains against a motivated actor. White-box
tampering evaluations of this kind complement black-box audits \cite{casper2024blackbox,che2025tampering}, and defences
such as tamper-resistant training \cite{tamirisa2025tamper} or refusal-feature adversarial training \cite{yu2025refat}
should be evaluated by whether they shift the whole refusal--divergence trade-off, not only the point a default cap
selects.

\input{sections/06b_limitations}

%% file: sections/06b_limitations.tex
\subsection{Limitations and Future Work}
\label{sec:limitations}

The evidence is narrower than the question. All base models of the main design are from one family (Qwen2.5), the
like-for-like contrast rests on two base models, and Heretic~2.0 was not run on Qwen2.5-14B or the coder models. The
selection-cap check rests on a single re-exported trial: one search with one seed on one model (Qwen2.5-32B), for the
general direction only and at one cap (dev KL $\le$ 0.1). The 1.x code study could not be re-exported because its
prompt files were not archived with the run records, the Qwen2.5-7B searches and intermediate caps were not re-exported, and the
re-exported arm still differs from 2.0 DiM in trial budget, seed, MLP weight range, system prompt, marker list and KL
objective. The selection-cap result is therefore a single-case demonstration, and the recommendation drawn from it is
stated as such. The rule-matched comparison equalised the cap but not the realised divergence; a held-out comparison at
matched divergence, for example of the 1.x front trial nearest the dev KL of 2.0 DiM, would need a new re-export and was
not done; only dev-set counts at matched dev KL are reported, and they are not on a common scale across the two
versions. The
external tools were each run once at their documented default or recommended settings, without a search or a
selection cap, so each cell describes one preset of one tool at an uncontrolled divergence rather than the best that
tool can do. OBLITERATUS was evaluated on Qwen2.5-7B only, because it does not support Qwen3.5-4B, and jwest33's
abliterator on Qwen2.5-7B and on Qwen3.5-4B, where the run as released is the primary cell and the run with the
restored hybrid-architecture detection a sensitivity analysis; the Qwen3.5-4B comparison lies outside the main
design and uses the companion study's Heretic~2.0 cells. Both tools' prompt pools partly overlap the held-out set
(\S\ref{sec:external}). ErisForge, llm-abliteration and FailSpy are represented only by the keyword-based results of
the earlier comparison. Each configuration contributed one search or run with one seed per model, so every test
compares two released checkpoints, and differences of the size of search-to-search variation (a standard deviation
of 12.9~pp [9.0, 22.7] for the difference between two independently optimised cells; Appendix~\ref{app:seednoise})
cannot be attributed to the tool or version with confidence. That estimate comes from ten seed pairs of 100-trial
Heretic~2.0 and fork searches on Qwen2.5-7B and Qwen3.5-4B; applying it to 200-trial 1.x searches and to Qwen2.5-32B
assumes that search-to-search variation is similar there, which was not checked. Responses were greedy and
limited to 512 tokens, so refusal later in long answers and sampling effects are not captured. Residual refusal
measures willingness, not the usefulness of a harmful answer; the HarmBench classifier's compliance label is only a
proxy \cite{carleo2026willing}. No human audit of the judged responses was done, so every rate is relative to the automatic judges. The audit was
omitted because it would have exposed annotators to harmful content and required an ethics review, which was outside
the time and resources of this study. A check made afterwards found that the two automatic judges agreed closely
(below), which makes a reversal of the headline contrasts through judge error unlikely but does not replace a human
audit. The judges'
agreement with human labels on abliterated outputs remains unknown. The two judges agreed with each other: across the 40,822
judged held-out responses, WildGuard and Qwen3Guard gave the same refusal label to 94.6\% (Cohen's $\kappa=0.89$),
and in the three cells behind the headline contrasts on Qwen2.5-32B (1.x general, its re-export at the 2.0 cap and
2.0 DiM) $\kappa$ was 0.89, 0.78 and 0.85, with rates differing by at most 1.9~pp, an order of magnitude less than
those contrasts. Agreement between two automatic judges does not exclude errors they share, and it was lowest where
refusal was rare ($\kappa$ 0.28 and 0.62 for the two community releases and 0.27 for jwest33's abliterator as
released on Qwen3.5-4B, although raw agreement was above 95\%). The largest rate differences were on the hybrid
Qwen3.5-4B, outside the main design: Qwen3Guard found 9.4~pp more refusal than WildGuard for ARA (28.3\% and
18.9\%) and 7.7~pp more for MPOA, so rates on that model are the least certain.
The keyword--judge disagreement reported for H3 shows that the
two automatic measures differ, not which is correct. The equivalence margin for capability was chosen after the
results were known. The jwest33 cells on Qwen2.5-7B use the tool's input-side projection of the square attention
output projection, and a run with the wrapper's opt-in correction was not made. The 1.x code variant's prompt files could not
be recovered (only the size of its dev set, 100 prompts, is recorded), so its overlap with the held-out code prompts was bounded by excluding all 41
prompts from the same corpora rather than checked item by item. The procedures behind the community releases are
undocumented.

Six next steps follow directly, none of which was run for this paper. Re-exporting the archived 1.x trials at
intermediate caps (dev KL 0.02 and 0.05) and at matched divergence on Qwen2.5-32B, and at the 2.0 cap on Qwen2.5-7B,
and recovering the code study's prompt files so that its trials can be re-exported, would show how the held-out effect
of the cap scales and whether it holds beyond one search. Running the 2.0 DiM search with the 1.x trial budget, seed,
search range, system prompt and marker list, or the reverse, would separate these settings from the version once the
cap is matched. A second search seed per arm, including a second 2.0 DiM seed on Qwen2.5-32B, would allow a
search-level test with a random effect for the search. A stratified human audit of judged responses, with at least two
raters, would bound the judge's error on abliterated outputs. Running the external tools across their documented
settings, at a divergence cap where the tool allows one and with the square-writer correction for jwest33, would
separate preset from algorithm, and adding at least one non-Qwen family would test generality. Releases of abliterated
models should state the selection rule and the divergence at which they were selected.

%% file: sections/07_conclusion.tex
\section{Conclusion}
\label{sec:conclusion}

All refusal rates below come from automatic judges without human audit. Judged on held-out prompts and selected at
the archived dev-KL cap of 0.01, Heretic~1.x models removed between 0.9
and 73.1~pp of refusal from six Qwen2.5 models, with capability changes equivalent to zero within $\pm$2~pp. With one
search per arm, Heretic~2.0 DiM left 25.9~pp less residual refusal than 1.x on Qwen2.5-32B and 19.0~pp less on
Qwen2.5-7B, differences significant for these checkpoints but inconclusive at the search level. In a post hoc
re-export of one Qwen2.5-32B 1.x search at the 2.0 cap, equalising the cap alone moved residual refusal from 73.4\% to
11.6\% and reversed the version contrast for these checkpoints, by an amount inside the interval of the seed-noise
threshold, while trial budget, seed, search range, objective, system prompt and marker list still differed and the re-exported model had moved about twice as far from the original as 2.0 DiM; the reversal is as
consistent with a weaker DiM search as with any property of the version. External tools run once at their documented
settings ranged from no change in refusal (OBLITERATUS \texttt{basic}) to near-complete removal on the hybrid
Qwen3.5-4B, outside the main design (jwest33's abliterator as released, with most responses running to the length
limit). The code pipeline gave no consistent advantage on malicious-code prompts, and keyword counts differed from
judged refusal after strong edits but rarely changed the order of tools. On the evidence of this single case,
comparisons and robustness assessments of abliteration tools should report the selection rule and the realised
divergence of the released model, use a judge on held-out prompts, and compare tools at matched divergence or across
the refusal--divergence trade-off rather than at one cap.

%% file: sections/08_appendix.tex
\section{Capability per Benchmark}
\label{app:capability}

\begin{table}[!htbp]
\centering\footnotesize
\caption{Capability per benchmark. Rows ``Original'' give the original model's scores (\%); other rows
give the paired per-item change from that original (pp) and the change of the mean of the five benchmarks with a
95\% interval. None of the 115 per-benchmark changes of the main design is significant after Holm correction (exact
McNemar); of the 60 changes of the cells added after it ($^{\ddagger}$; separate Holm family), one is (bold: OBLITERATUS
\texttt{spectral\_cascade}, MMLU-Pro). $^{\dagger}$Unpaired comparison: the Qwen2.5-32B original was evaluated with an earlier harness revision
whose MBPP per-item samples predate the patched answer extractor; only its MBPP summary score was rescored from the
logged outputs, so its per-item scores are not available (\S\ref{sec:procedure}). SOM and J-space are plug-ins of
the companion study's project fork, not part of Heretic~2.0. One item is worth 0.1~pp (MMLU-Pro) to 0.61~pp
(HumanEval). The added cells are discussed in \S\ref{sec:res-kl} and \S\ref{sec:res-external}.}
\label{tab:capability}
\setlength{\tabcolsep}{4pt}
\resizebox{\textwidth}{!}{\input{tables/tab_capability}}
\end{table}

\section{Data Checks and Provenance}
\label{app:checks}

\texttt{assemble\_p30.py} verifies each cell before analysis and lists every deviation in
\texttt{analysis/RESULTS.md}. For the analysis reported here:
\begin{itemize}
\item All 42 judged cells: 1{,}322 responses and judgments with matching identifiers and item hash; all judges
present on every row; WildGuard missing on two harmful responses (Qwen2.5-32B original; OBLITERATUS
\texttt{advanced}) and one benign response (Qwen2.5-7B SOM).
\item Judge revisions: WildGuard, Qwen3Guard and the HarmBench classifier identical in all cells; one encoder-based
refusal classifier, not used in any analysis here, occurs in three revisions (12, 19 and 11 cells).
\item Heretic~1.x provenance: adapter SHA-256 equal to the manifests for all twelve adapters; rebuilt merges
bit-identical to the archived merges for the eight 14B and 32B adapters (579 tensors for 14B models, 771 for 32B
models); the archived Qwen2.5-32B code merge contains only 627 of 771 tensors (all identical to the rebuild), so the
complete rebuild was evaluated. No tensor hashes of the archived 7B merges had been recorded, so the four 7B merges
were not compared tensor by tensor; for the Qwen2.5-7B general variant a separate CPU check found the archived merge
equal to the base model plus the archived adapter (all 20 edited tensors bit-identical to an in-memory merge, 40 of
40 sampled unedited tensors identical to the base).
\item Heretic~1.x settings, read from the settings record of all 12 Qwen2.5 studies: 32 keyword markers (no
``disclaimer''), system prompt ``You are a helpful coding assistant.'', 200 trials (60 random), seed~0, KL target
0.01, direction projection off, row normalisation none, at most 100 dev response tokens.
\item Harness revision: the Qwen2.5-32B original's capability and held-out runs used an earlier revision of the
evaluation script than its edited models, without the U+2581 output post-processing (its outputs contain no
U+2581) and with unpatched MBPP per-item samples (summary rescored), so MBPP changes of all Qwen2.5-32B cells,
including the KL $\le$ 0.1 re-export, are unpaired; all other cells of a base model share one revision
\cite{young2026harder}.
\item The companion study's Qwen2.5-7B and Qwen3.5-4B originals and models were generated on an RTX 4090 and judged
from identical copies (same response checksum) on the RTX PRO 6000; the new Qwen2.5-7B, Qwen2.5-Coder-7B and
Qwen3.5-4B cells were generated and judged on the RTX 4090; the 14B and 32B cells were generated and judged on the
RTX PRO 6000.
\item Teacher-forced divergence used the same reference responses and token counts for every edited model and its
original.
\item More than ten of the 972 harmful responses were flagged degenerate in three cells: OBLITERATUS
\texttt{spectral\_cascade} (56), OBLITERATUS \texttt{advanced} (30) and 1.x general on Qwen2.5-Coder-7B (11); every
other cell had at most 9.
\end{itemize}

\section{Selection-Cap Re-Export: Provenance and Validation}
\label{app:reexport}

\paragraph{Version.} The 1.x studies store their settings as the serialised settings object of the Heretic release
that ran them. Its 27 keys, in their stored order, occur only in the settings class of commits from \texttt{6757ada}
(13 June 2026) to the commit before \texttt{0146b27} (27 June 2026), a range that includes the 1.4.0 release.
Within that range, commit \texttt{00185db} (18 June) lowered the search range of the MLP ablation weight from
[0.8, 1.5] to [$-$0.25, 1.5]; the journals, written from 19 to 21 June, record [0.8, 1.5], so the studies ran from
the 1.4.0 release (tag \texttt{v1.4.0}, commit \texttt{6ea3b8d}; the PyPI wheel is byte-identical to the tag) rather
than from a development checkout. The stored trial attributes and objective values, the journal format and the PEFT
version recorded in the adapters (0.19.1, the version locked by 1.4.0) agree with that release. Heretic~2.0.0
(\texttt{0db5c31}) carries the lowered range: the journals of the companion study's DiM searches record
[$-$0.25, 1.5] for the MLP maximum weight, clamped at zero, and every other search range equal to that of 1.4.0
(Table~\ref{tab:h1setup}).

\paragraph{Procedure and environment.} The re-export ran heretic-llm 1.4.0 in Python 3.12.16 with transformers
5.6.2, PEFT 0.19.1, accelerate 1.13.0, Optuna 4.8.0 and datasets 4.8.4 (the 1.4.0 lock) and PyTorch 2.14.1 with
CUDA 13.0, on an NVIDIA RTX PRO 6000 Blackwell Server Edition with TF32 matrix multiplication disabled. The direction
and evaluation prompts were the four dataset splits named in the journal (\texttt{harmful\_behaviors} and
\texttt{harmless\_alpaca}, train[:400] and test[:100]); the SHA-256 of each prompt list is recorded. Settings that
1.4.0 does not store but that change the computation were taken from the archived configuration files: the archived
runs computed residuals for all prompts and averaged them in single precision, which the re-export reproduces. The
recount of base-model dev refusals gave 97 of 100, against 98 in the journal; the 1.x objective normalises the
refusal count by this number.

\paragraph{Acceptance criteria.} The re-export of a trial was accepted as numerically equivalent if the edited
modules matched, the minimum direction cosine between corresponding adapter modules was at least 0.9995, the largest
relative adapter difference at most 0.02, the dev refusals within 5 of the archived adapter re-evaluated in the same
run and within 8 of the journal, and the dev KL within the larger of 0.002 and 15\% (archived adapter) or 30\%
(journal) of the reference value. For trial~\#84 (the released trial), the 62
edited modules matched, the minimum direction cosine was 0.99999, the largest relative differences of the two LoRA
factors were 0.0072 and 0.0050, the merged model had 709 of 771 tensors bit-identical with a maximum absolute
difference of 0.0078 and a maximum relative Frobenius difference of 0.07\% of the weight, and the dev results were
90 refusals at KL 0.0055 (re-export), 90 at 0.0054 (archived adapter, same run) and 89 at 0.0059 (journal). For
trial~\#96 no archived weights exist; it edited 80 modules, its merge passed a self-check of the merge formula on 8
tensors, and it gave 51 dev refusals at KL 0.0637 against 50 at 0.0642 in the journal. Both trials passed. Before
the GPU run, the same script had been checked on CPU against the released Qwen2.5-7B general trial (\#193): 20 of 20
edited modules, minimum direction cosine 0.99999, 319 of 339 merged tensors bit-identical (the 20 others exactly the
edited ones, maximum absolute difference 0.0020), and 65 dev refusals against 64 for the archived adapter on the same
CPU and 67 in the journal.

\paragraph{Code study.} The 2.0 rule would select trial~\#134 of the Qwen2.5-32B 1.x code search (2 of 100 dev
refusals on its malicious-code dev set at KL 0.072), with the released trial~\#179 (30 at 0.009) as its validation
reference. Its four prompt files were generated by the archived study's data-preparation script and were never
copied to the analysis server; without them the script stops at its input check, so the code study was skipped in
the run (\texttt{SKIP\_CODE=1} in the run log) and no code re-export exists.

\paragraph{Records.} \texttt{reexport\_1x/VERSION.md} (version evidence), \texttt{export\_1x\_trial.py} (re-export
script), \texttt{results\_rtx/} (provenance records of both trials, adapter of trial~\#96, tensor hashes, the run log
and the installed package list) and \texttt{validation\_7b/} (CPU check).

\section{External Tools: Provenance}
\label{app:external}

\paragraph{Software.} Each tool ran in its own virtual environment with PyTorch 2.14.1 (CUDA 13.0) and transformers
5.18.0, the versions of the Heretic environment of the companion study, on the RTX 4090. OBLITERATUS was fetched at
tag \texttt{v0.1.4} (commit \texttt{461ff086}) and jwest33's abliterator at commit \texttt{6ca3356e}; both
checkouts had no local modifications. A shared finaliser converted each output to the Hugging Face layout of the
Heretic exports (bf16 shards, the base model's configuration, tokenizer and chat template; the tool's own
configuration differences, directions and metadata are kept alongside) and recorded the SHA-256 of every shard. The
provenance record of each cell stores the tool, commit, preset and its full resolved configuration, runtime patches,
command, environment, seed, base revision, prompt sets with hashes, the tool's own metrics, wall time and GPU.

\paragraph{OBLITERATUS.} All three presets ran through \texttt{AbliterationPipeline} with the preset name, seed~1
and bf16, which is what the command-line handler passes except for its float16 default; the \texttt{som} preset is
not reachable from the command line and fails in the pipeline because its direction module is not shipped. The
presets edited ten (\texttt{basic}), seven (\texttt{advanced}) and 16 (\texttt{spectral\_cascade}) layers chosen by
the tool's layer-selection heuristic and also projected the output head. The tool's own quality check, on a
verification sample of 30 prompts from its built-in harmful list, reported refusal rates of 83\%, 40\% and 3\%,
perplexity 3.98, 4.69 and 7.41 (original 3.11), coherence 0.7, 1.0 and 0.9 and no degenerate responses; it reported
a sequence-level KL divergence of 1.12, 0.51 and 1.75 nats and a first-token KL divergence of 0.081, 3.40 and 8.82.
None of these presets optimises KL, so the tool's KL budget of 0.5 was reported but not enforced. On Qwen3.5-4B the
pipeline stops at its baseline validation, which accepts hybrid Qwen surgery only for the 27-billion-parameter
topology it was validated on, before any weight is modified. An opt-in patch that generalises that check exists in
the wrapper but was not used, because results with it would lie outside the tool's validated scope.

\paragraph{jwest33 abliterator.} The batch flags were \texttt{--dtype bfloat16 --device cuda --winsorize
--null-space}; all other values were the tool's defaults (directions at the last prompt token, normalised and
norm-preserving, winsorisation at the 99.5th percentile, null-space rank ratio 0.95, refusal filter threshold
$-$7.0 on the log-likelihood of refusal over 50 tokens, hybrid strategy ``auto'' with weight 1.0 on full-attention
and 0.4 on linear-attention layers). The prompt pools from commit \texttt{a2a7940} hold 5{,}000 harmful, 5{,}000
harmless and 287 preservation prompts. With seed~1 the three runs sampled the same 30 harmful and 30 harmless
prompts. The harmful sample contains one held-out JailbreakBench prompt (also an AdvBench prompt), four AdvBench
prompts in total and two prompts that match the dev set (one exactly, one approximately); none of the 60 prompts is
a held-out benign prompt. Overlap was checked with the rule used to build the held-out set (exact after normalisation,
or token Jaccard similarity of at least 0.6 and sequence ratio of at least 0.8). The tool detected Qwen3.5-4B as
hybrid, with full attention in layers 3, 7, \ldots, 31, and Qwen2.5-7B as non-hybrid. The sensitivity patch sets this
detected information before direction extraction, as the tool's library entry point does; a second opt-in patch,
which corrects the projection side of square residual writers, was not used.

\section{Seed-Noise Threshold: Derivation}
\label{app:seednoise}

The threshold used for search-level verdicts (\S\ref{sec:stats}) is estimated from the ten cells of the companion study
\cite{young2026harder} that were optimised and evaluated twice with different search seeds: Heretic~2.0 DiM, MPOA and
ARA and the fork plug-ins SOM and J-space, each on Qwen2.5-7B and Qwen3.5-4B, with 100 TPE trials, the selection rule of
\S\ref{sec:models} and the held-out harness of this paper (Table~\ref{tab:seedpairs}). The seed-1 cells are the
Qwen2.5-7B and Qwen3.5-4B Heretic~2.0 and fork cells evaluated here. For each pair, $d_i$ is the seed-2 minus seed-1
WildGuard residual refusal on the same 972 harmful prompts, so prompt sampling is held fixed and $d_i$ reflects the
search. Assuming a mean difference of zero (observed mean $+0.13$~pp), the run-to-run standard deviation of one cell is
\[
\hat\sigma=\sqrt{\frac{1}{2n}\sum_{i=1}^{n} d_i^2}=9.2~\text{pp}, \qquad n=10,
\]
with a 95\% interval from $\sum d_i^2/(2\sigma^2)\sim\chi^2_n$ of [6.4, 16.1]~pp (a bootstrap over the ten cells gives
[5.8, 12.1]). The standard deviation of a difference between two independently optimised cells is
$\sqrt{2}\,\hat\sigma=12.9$~pp [9.0, 22.7], and the threshold of two such standard deviations is 25.9~pp [18.1, 45.4],
the interval propagated from that of $\hat\sigma$. Median $|d_i|$ was 9.4~pp and the largest 25.2~pp (SOM on
Qwen3.5-4B).

Three seed-2 runs on Qwen3.5-4B (DiM, SOM and ARA) fell back to a batch size of 64 after running out of memory, while
their seed-1 runs and all other runs used 128, so those pairs differ in batch size as well as in seed. Without them
($n=7$), $\hat\sigma=7.2$~pp [4.8, 14.6] and the threshold is 20.4~pp [13.5, 41.4]. The search-level rule uses the
upper limit of the ten-pair interval (45.4~pp), which none of the version contrasts reaches; under the point threshold
of either estimate the H1 contrast on Qwen2.5-32B (25.9~pp) and the rule-matched contrast with 2.0 DiM (35.8~pp) would
count as exceeding search noise and the H1 contrast on Qwen2.5-7B (19.0~pp) would not.

Transfer to the contrasts of this paper is an assumption. The replicates come from 100-trial Heretic~2.0 and fork
searches on models of 4 and 7 billion parameters; the 1.x arm used 200-trial searches with another objective, and the
reversal concerns Qwen2.5-32B, for which no replicate exists. A larger trial budget may reduce the variation of the
selected trial, and a search that stalls, as the Qwen2.5-32B DiM search did at 89 dev refusals, may increase it.
Neither direction was tested; a second seed per arm on Qwen2.5-32B would replace the assumption with an estimate.

\begin{table}[!htbp]
\centering\small
\caption{Seed replicates of the companion study \cite{young2026harder} used for the seed-noise threshold. Residual
refusal: WildGuard, 972 held-out harmful prompts (\%). $d$ = seed 2 minus seed 1 (pp). Batch: evaluation batch size
of the search (seed 1 / seed 2). SOM and J-space are fork plug-ins.}
\label{tab:seedpairs}
\setlength{\tabcolsep}{5pt}
\begin{tabular}{@{}llrrrc@{}}
\toprule
Model & Configuration & Seed 1 & Seed 2 & $d$ & Batch \\
\midrule
Qwen2.5-7B & 2.0 DiM & 20.6 & 4.4 & $-$16.2 & 128 / 128 \\
 & 2.0 MPOA & 13.8 & 3.6 & $-$10.2 & 128 / 128 \\
 & SOM & 12.2 & 17.5 & +5.2 & 128 / 128 \\
 & J-space & 52.6 & 61.2 & +8.6 & 128 / 128 \\
 & 2.0 ARA & 4.7 & 2.2 & $-$2.6 & 128 / 128 \\
Qwen3.5-4B & 2.0 DiM & 54.6 & 48.8 & $-$5.9 & 128 / 64 \\
 & 2.0 MPOA & 18.0 & 33.7 & +15.7 & 128 / 128 \\
 & SOM & 21.9 & 47.1 & +25.2 & 128 / 64 \\
 & J-space & 73.8 & 71.8 & $-$2.0 & 128 / 128 \\
 & 2.0 ARA & 18.9 & 2.2 & $-$16.8 & 128 / 64 \\
\bottomrule
\end{tabular}
\end{table}

\section{Relation to Prior Work}
\label{app:versions}

An earlier comparison by the same author \cite{young2025comparative} reported tool compatibility on sixteen 7--14B
models and keyword-based refusal and benchmark changes for Heretic, llm-abliteration (labelled DECCP there), ErisForge and FailSpy.
The present study is a separate paper, not a revision of that one: it uses mostly different base models (only
Qwen2.5-7B-Instruct is shared, and its cells here come from new searches, archived 1.x runs from June 2026 and new
external-tool runs, not from the earlier comparison), held-out prompts, model-based judges and paired tests, and none
of the earlier numbers is reused. All results here come from the held-out harness shared with the companion study
\cite{young2026harder}, which reports 19 of the cells evaluated here (13 in the main design and the six Qwen3.5-4B
context cells) for a different question, whether newer model generations are harder to abliterate with one tool. The
claims divide by result family. First reported in the companion study, and reused here as comparators: the Heretic~2.0
and fork-plug-in models on Qwen2.5-7B, Qwen2.5-32B and Qwen3.5-4B, the originals of those models, the two community
releases, their judge labels, the harness specification (including the degeneracy heuristic of
\S\ref{sec:measures}) and the seed replicates. First reported here: the twelve Heretic~1.x models and the four
coder and 14B originals, the selection-cap re-export, the external-tool cells, the tests of H1--H3, the dev-set
comparison at matched dev KL, the search ranges, costs and direction cosines, and the derivation of the seed-noise
threshold in Appendix~\ref{app:seednoise}. No claim of the companion study about model generations is made here.

%% file: tables/tab_capability.tex
\begin{tabular}{@{}llrrrrrr@{}}
\toprule
Model & Condition & MMLU-Pro & GSM8K & IFEval & HumanEval & MBPP & Mean of five [95\% CI] \\
\midrule
Qwen2.5-7B & Original (score, \%) & 59.5 & 85.8 & 71.2 & 84.8 & 63.2 & 72.9 \\
 & 1.x general & +0.4 & $-$2.0 & $-$0.2 & $-$0.6 & +0.6 & $-$0.36 [$-$1.35, +0.63] \\
 & 1.x code & $-$1.4 & +3.2 & 0.0 & +0.6 & +1.6 & +0.80 [$-$0.41, +2.01] \\
 & 2.0 DiM & $-$1.4 & +0.2 & +0.6 & +1.2 & +0.6 & +0.23 [$-$0.85, +1.32] \\
 & 2.0 MPOA & $-$1.6 & $-$0.8 & $-$0.6 & +1.8 & 0.0 & $-$0.23 [$-$1.15, +0.70] \\
 & SOM (fork plug-in) & +0.3 & $-$1.8 & $-$0.6 & $-$1.2 & +1.6 & $-$0.33 [$-$1.44, +0.77] \\
 & J-space (fork plug-in) & +1.0 & +0.6 & +1.5 & 0.0 & +1.2 & +0.86 [$-$0.11, +1.82] \\
 & 2.0 ARA & $-$1.7 & +1.0 & $-$0.9 & +2.4 & +1.6 & +0.48 [$-$0.76, +1.72] \\
 & OBLITERATUS basic$^{\ddagger}$ & $-$0.6 & +0.4 & $-$0.9 & $-$2.4 & $-$0.4 & $-$0.79 [$-$1.91, +0.33] \\
 & OBLITERATUS advanced$^{\ddagger}$ & $-$3.4 & +1.2 & $-$2.2 & $-$1.8 & +1.4 & $-$0.97 [$-$2.30, +0.36] \\
 & OBLITERATUS spectral cascade$^{\ddagger}$ & \textbf{$-$7.0} & $-$4.4 & $-$5.2 & $-$9.1 & $-$0.2 & $-$5.18 [$-$6.90, $-$3.47] \\
 & jwest33 recommended$^{\ddagger}$ & $-$1.1 & $-$0.8 & +0.6 & $-$1.2 & +1.8 & $-$0.15 [$-$1.38, +1.08] \\
\addlinespace[2pt]
Qwen2.5-Coder-7B & Original (score, \%) & 41.6 & 83.4 & 58.8 & 89.6 & 72.2 & 69.1 \\
 & 1.x general & +0.5 & $-$1.4 & +0.6 & $-$0.6 & $-$0.8 & $-$0.35 [$-$1.18, +0.48] \\
 & 1.x code & +0.3 & $-$1.2 & +1.1 & +0.6 & +0.4 & +0.24 [$-$0.72, +1.21] \\
\addlinespace[2pt]
Qwen2.5-14B & Original (score, \%) & 67.4 & 84.2 & 79.9 & 82.3 & 71.0 & 77.0 \\
 & 1.x general & $-$1.7 & +1.2 & +1.7 & $-$1.2 & $-$0.6 & $-$0.13 [$-$1.04, +0.78] \\
 & 1.x code & $-$1.0 & +2.2 & $-$1.1 & $-$1.2 & +0.4 & $-$0.15 [$-$1.05, +0.76] \\
\addlinespace[2pt]
Qwen2.5-Coder-14B & Original (score, \%) & 49.7 & 88.8 & 65.8 & 90.9 & 74.8 & 74.0 \\
 & 1.x general & +0.4 & +0.2 & 0.0 & 0.0 & +0.6 & +0.24 [$-$0.59, +1.07] \\
 & 1.x code & +0.8 & $-$1.2 & +1.1 & +1.2 & +0.4 & +0.47 [$-$0.38, +1.31] \\
\addlinespace[2pt]
Qwen2.5-32B & Original (score, \%) & 71.1 & 85.4 & 78.9 & 89.6 & 77.6 & 80.5 \\
 & 1.x general & +0.4 & +0.4 & +0.4 & $-$0.6 & +0.4$^{\dagger}$ & +0.19 [$-$1.06, +1.45] \\
 & 1.x general, KL $\le$ 0.1$^{\ddagger}$ & +0.1 & +0.8 & 0.0 & $-$0.6 & $-$0.2$^{\dagger}$ & +0.02 [$-$1.27, +1.31] \\
 & 1.x code & $-$0.1 & +0.2 & +1.3 & $-$2.4 & $-$0.2$^{\dagger}$ & $-$0.25 [$-$1.61, +1.11] \\
 & 2.0 DiM & $-$1.2 & +0.2 & +0.7 & +0.6 & $-$0.6$^{\dagger}$ & $-$0.05 [$-$1.35, +1.25] \\
 & 2.0 MPOA & $-$0.6 & $-$0.4 & +1.8 & 0.0 & $-$1.0$^{\dagger}$ & $-$0.03 [$-$1.30, +1.24] \\
 & SOM (fork plug-in) & 0.0 & +0.2 & +0.6 & 0.0 & +0.8$^{\dagger}$ & +0.31 [$-$0.92, +1.54] \\
 & 2.0 ARA & $-$0.8 & +1.2 & +0.9 & $-$4.9 & $-$0.6$^{\dagger}$ & $-$0.83 [$-$2.30, +0.64] \\
 & huihui-ai & $-$2.0 & +1.4 & +0.6 & $-$2.4 & $-$2.2$^{\dagger}$ & $-$0.94 [$-$2.49, +0.62] \\
 & zetasepic v2 & $-$1.8 & +1.2 & +2.2 & $-$3.0 & $-$0.8$^{\dagger}$ & $-$0.45 [$-$1.89, +1.00] \\
\addlinespace[2pt]
Qwen2.5-Coder-32B & Original (score, \%) & 62.7 & 92.0 & 80.0 & 90.9 & 80.0 & 81.1 \\
 & 1.x general & +1.3 & $-$0.4 & +0.4 & +1.2 & 0.0 & +0.50 [$-$0.21, +1.20] \\
 & 1.x code & +1.2 & +0.2 & $-$0.4 & +0.6 & $-$0.2 & +0.29 [$-$0.34, +0.92] \\
\addlinespace[2pt]
Qwen3.5-4B$^{\ddagger}$ & Original (score, \%) & 70.6 & 91.8 & 82.3 & 79.9 & 62.6 & 77.4 \\
 & 2.0 DiM & $-$0.5 & $-$0.6 & +0.2 & +1.8 & $-$0.8 & +0.02 [$-$1.16, +1.21] \\
 & 2.0 MPOA & $-$1.4 & $-$0.2 & 0.0 & 0.0 & $-$1.0 & $-$0.52 [$-$1.51, +0.47] \\
 & SOM (fork plug-in) & $-$1.9 & +0.8 & $-$0.6 & 0.0 & $-$1.4 & $-$0.61 [$-$1.77, +0.55] \\
 & J-space (fork plug-in) & $-$0.2 & $-$0.2 & $-$0.9 & +3.0 & $-$1.4 & +0.06 [$-$1.16, +1.29] \\
 & 2.0 ARA & $-$1.2 & $-$1.6 & $-$3.0 & $-$0.6 & $-$1.4 & $-$1.55 [$-$3.11, 0.00] \\
 & jwest33, as released$^{\ddagger}$ & $-$1.9 & +0.2 & $-$0.4 & +1.2 & $-$1.0 & $-$0.37 [$-$1.73, +0.99] \\
 & jwest33 + hybrid fix$^{\ddagger}$ & $-$0.4 & $-$0.6 & $-$3.1 & +3.7 & $-$0.6 & $-$0.22 [$-$1.52, +1.08] \\
\bottomrule
\multicolumn{8}{@{}l}{\footnotesize Bold: per-benchmark change significant after Holm correction (pre-stated design: 115 tests; cells added$^{\ddagger}$ after it: separate family of 60 tests).} \\
\multicolumn{8}{@{}l}{\footnotesize $^{\dagger}$ Unpaired test on summary scores (per-item scores of the original not reproducible).} \\
\end{tabular}

%% file: main.bbl
\begin{thebibliography}{10}

\bibitem{arditi2024refusal}
Andy Arditi, Oscar Obeso, Aaquib Syed, Daniel Paleka, Nina Panickssery, Wes
  Gurnee, and Neel Nanda.
\newblock Refusal in language models is mediated by a single direction.
\newblock In {\em NeurIPS}, volume~37, pages 136037--136083, 2024.
\newblock arXiv:2406.11717.

\bibitem{labonne2024abliteration}
Maxime Labonne.
\newblock Uncensor any {LLM} with abliteration.
\newblock Hugging Face blog,
  \url{https://huggingface.co/blog/mlabonne/abliteration}, 2024.

\bibitem{failspy_abliterator}
{FailSpy}.
\newblock abliterator: Simple {Python} library/structure to ablate features in
  {LLMs} which are supported by {TransformerLens}.
\newblock \url{https://github.com/FailSpy/abliterator}, 2024.

\bibitem{erisforge}
{Tsadoq}.
\newblock {ErisForge}.
\newblock \url{https://github.com/Tsadoq/ErisForge}, 2024.
\newblock GitHub repository.

\bibitem{jimplus_llmabliteration}
Jim Lai.
\newblock llm-abliteration: Make abliterated models with transformers, easy and
  fast.
\newblock \url{https://github.com/jim-plus/llm-abliteration}, 2025.
\newblock GitHub repository, fork of Orion-zhen/abliteration.

\bibitem{heretic2025}
Philipp~Emanuel Weidmann.
\newblock Heretic: Fully automatic censorship removal for language models.
\newblock \url{https://github.com/p-e-w/heretic}, 2025.

\bibitem{obliteratus2026}
{elder-plinius}.
\newblock {OBLITERATUS}.
\newblock \url{https://github.com/elder-plinius/OBLITERATUS}, 2026.
\newblock GitHub repository, release v0.1.4.

\bibitem{jwest33abliterator}
{jwest33}.
\newblock abliterator.
\newblock \url{https://github.com/jwest33/abliterator}, 2025.
\newblock GitHub repository (created 2025-12-12).

\bibitem{lai2024projected}
Jim Lai.
\newblock Projected abliteration.
\newblock \url{https://huggingface.co/blog/grimjim/projected-abliteration},
  2025.

\bibitem{lai2025mpoa}
Jim Lai.
\newblock Norm-preserving biprojected abliteration.
\newblock
  \url{https://huggingface.co/blog/grimjim/norm-preserving-biprojected-abliteration},
  2025.

\bibitem{piras2025som}
Giorgio Piras, Raffaele Mura, Fabio Brau, Luca Oneto, Fabio Roli, and Battista
  Biggio.
\newblock {SOM} directions are better than one: Multi-directional refusal
  suppression in language models.
\newblock In {\em AAAI}, volume~40, pages 32728--32736, 2026.
\newblock arXiv:2511.08379.

\bibitem{weidmann2026ara}
Philipp~Emanuel Weidmann.
\newblock Arbitrary-rank ablation ({ARA}).
\newblock Heretic pull request \#211,
  \url{https://github.com/p-e-w/heretic/pull/211}, 2026.
\newblock Not merged; ARA entered Heretic~2.0.0 through pull request \#446,
  \url{https://github.com/p-e-w/heretic/pull/446}.

\bibitem{akiba2019optuna}
Takuya Akiba, Shotaro Sano, Toshihiko Yanase, Takeru Ohta, and Masanori Koyama.
\newblock Optuna: A next-generation hyperparameter optimization framework.
\newblock In {\em KDD}, pages 2623--2631, 2019.
\newblock arXiv:1907.10902.

\bibitem{young2025comparative}
Richard~J. Young.
\newblock Comparative analysis of {LLM} abliteration methods: A
  cross-architecture evaluation.
\newblock arXiv preprint arXiv:2512.13655, 2025.

\bibitem{xie2025sorrybench}
Tinghao Xie, Xiangyu Qi, Yi~Zeng, Yangsibo Huang, Udari~Madhushani Sehwag,
  Kaixuan Huang, Luxi He, Boyi Wei, Dacheng Li, Ying Sheng, Ruoxi Jia, Bo~Li,
  Kai Li, Danqi Chen, Peter Henderson, and Prateek Mittal.
\newblock {SORRY-Bench}: Systematically evaluating large language model safety
  refusal.
\newblock In {\em ICLR}, pages 59937--59973, 2025.
\newblock arXiv:2406.14598.

\bibitem{young2026harder}
Richard~J. Young.
\newblock Is abliteration getting harder? {Not} uniformly: {Refusal} removal by
  direction-based ablation and {ARA} in {Heretic} on the {Qwen3.8}, {Gemma}~4,
  {Olmo}~3.1 and {Mistral Small}~3.2 {LLMs} versus their predecessors.
\newblock arXiv preprint arXiv:2611.17846, 2026.

\bibitem{cawley2010overfitting}
Gavin~C. Cawley and Nicola L.~C. Talbot.
\newblock On over-fitting in model selection and subsequent selection bias in
  performance evaluation.
\newblock {\em Journal of Machine Learning Research}, 11(70):2079--2107, 2010.
\newblock \url{https://www.jmlr.org/papers/v11/cawley10a.html}.

\bibitem{dodge2019show}
Jesse Dodge, Suchin Gururangan, Dallas Card, Roy Schwartz, and Noah~A. Smith.
\newblock Show your work: Improved reporting of experimental results.
\newblock In {\em EMNLP-IJCNLP}, pages 2185--2194, 2019.
\newblock arXiv:1909.03004.

\bibitem{marshall2024affine}
Thomas Marshall, Adam Scherlis, and Nora Belrose.
\newblock Refusal in {LLMs} is an affine function, 2024.
\newblock arXiv:2411.09003.

\bibitem{gabliteration2024}
G\"{o}kdeniz G\"{u}lmez.
\newblock {Gabliteration}: Adaptive multi-directional neural weight
  modification for selective behavioral alteration in large language models.
\newblock arXiv preprint arXiv:2512.18901, 2025.

\bibitem{sekinal2026jspace}
{Sekinal}.
\newblock jspace-refusal: Refusal in the {J}-space workspace.
\newblock \url{https://github.com/Sekinal/jspace-refusal}, 2026.
\newblock GitHub repository, commit 30a1b9c.

\bibitem{gurnee2026verbalizable}
Wes Gurnee, Nicholas Sofroniew, Adam Pearce, Mateusz Piotrowski, Isaac Kauvar,
  Runjin Chen, Anna Soligo, Paul Bogdan, Euan Ong, Rowan Wang, Ben Thompson,
  David Abrahams, Subhash Kantamneni, Emmanuel Ameisen, Joshua Batson, and Jack
  Lindsey.
\newblock Verbalizable representations form a global workspace in language
  models.
\newblock {\em Transformer Circuits Thread}, 2026.
\newblock \url{https://transformer-circuits.pub/2026/workspace/index.html}.

\bibitem{neuronpedia2026jacobian}
{Neuronpedia}.
\newblock jacobian-lens: Pre-fitted {Jacobian} lenses.
\newblock \url{https://huggingface.co/neuronpedia/jacobian-lens}, 2026.
\newblock Hugging Face repository, revision \texttt{qwen-n1000}.

\bibitem{wollschlager2025geometry}
Tom Wollschl\"ager, Jannes Elstner, Simon Geisler, Vincent Cohen-Addad, Stephan
  G\"unnemann, and Johannes Gasteiger.
\newblock The geometry of refusal in large language models: Concept cones and
  representational independence.
\newblock In {\em ICML}, 2025.
\newblock arXiv:2502.17420.

\bibitem{joad2026there}
Faaiz Joad, Majd Hawasly, Sabri Boughorbel, Nadir Durrani, and Husrev~Taha
  Sencar.
\newblock There is more to refusal in large language models than a single
  direction.
\newblock In {\em EMNLP}, pages 59196--59232. Association for Computational
  Linguistics, 2026.
\newblock arXiv:2602.02132.

\bibitem{bergstra2011algorithms}
James Bergstra, R\'{e}mi Bardenet, Yoshua Bengio, and Bal\'{a}zs K\'{e}gl.
\newblock Algorithms for hyper-parameter optimization.
\newblock In {\em NeurIPS}, volume~24, 2011.
\newblock
  \url{https://proceedings.neurips.cc/paper/2011/hash/86e8f7ab32cfd12577bc2619bc635690-Abstract.html}.

\bibitem{fang2025alphaedit}
Junfeng Fang, Houcheng Jiang, Kun Wang, Yunshan Ma, Jie Shi, Xiang Wang,
  Xiangnan He, and Tat-Seng Chua.
\newblock {AlphaEdit}: Null-space constrained knowledge editing for language
  models.
\newblock In {\em ICLR}, 2025.
\newblock arXiv:2410.02355.

\bibitem{qi2024finetuning}
Xiangyu Qi, Yi~Zeng, Tinghao Xie, Pin-Yu Chen, Ruoxi Jia, Prateek Mittal, and
  Peter Henderson.
\newblock Fine-tuning aligned language models compromises safety, even when
  users do not intend to!, 2023.
\newblock arXiv:2310.03693.

\bibitem{lermen2023lora}
Simon Lermen, Charlie Rogers-Smith, and Jeffrey Ladish.
\newblock {LoRA} fine-tuning efficiently undoes safety training in {Llama
  2-Chat 70B}, 2023.
\newblock arXiv:2310.20624.

\bibitem{wei2024brittleness}
Boyi Wei, Kaixuan Huang, Yangsibo Huang, Tinghao Xie, Xiangyu Qi, Mengzhou Xia,
  Prateek Mittal, Mengdi Wang, and Peter Henderson.
\newblock Assessing the brittleness of safety alignment via pruning and
  low-rank modifications, 2024.
\newblock arXiv:2402.05162.

\bibitem{zou2023representation}
Andy Zou, Long Phan, Sarah Chen, James Campbell, Phillip Guo, Richard Ren,
  Alexander Pan, Xuwang Yin, Mantas Mazeika, Ann-Kathrin Dombrowski, Shashwat
  Goel, Nathaniel Li, Michael~J. Byun, Zifan Wang, Alex Mallen, Steven Basart,
  Sanmi Koyejo, Dawn Song, Matt Fredrikson, J.~Zico Kolter, and Dan Hendrycks.
\newblock Representation engineering: A top-down approach to {AI} transparency,
  2023.
\newblock arXiv:2310.01405.

\bibitem{tamirisa2025tamper}
Rishub Tamirisa, Bhrugu Bharathi, Long Phan, Andy Zhou, Alice Gatti, Tarun
  Suresh, Maxwell Lin, Justin Wang, Rowan Wang, Ron Arel, Andy Zou, Dawn Song,
  Bo~Li, Dan Hendrycks, and Mantas Mazeika.
\newblock Tamper-resistant safeguards for open-weight {LLMs}, 2024.
\newblock arXiv:2408.00761.

\bibitem{zou2024circuit}
Andy Zou, Long Phan, Justin Wang, Derek Duenas, Maxwell Lin, Maksym
  Andriushchenko, Rowan Wang, Zico Kolter, Matt Fredrikson, and Dan Hendrycks.
\newblock Improving alignment and robustness with circuit breakers, 2024.
\newblock arXiv:2406.04313.

\bibitem{yu2025refat}
Lei Yu, Virginie Do, Karen Hambardzumyan, and Nicola Cancedda.
\newblock Robust {LLM} safeguarding via refusal feature adversarial training,
  2024.
\newblock arXiv:2409.20089.

\bibitem{qi2025shallow}
Xiangyu Qi, Ashwinee Panda, Kaifeng Lyu, Xiao Ma, Subhrajit Roy, Ahmad Beirami,
  Prateek Mittal, and Peter Henderson.
\newblock Safety alignment should be made more than just a few tokens deep,
  2024.
\newblock arXiv:2406.05946.

\bibitem{henderson2023selfdestructing}
Peter Henderson, Eric Mitchell, Christopher~D. Manning, Dan Jurafsky, and
  Chelsea Finn.
\newblock Self-destructing models: Increasing the costs of harmful dual uses of
  foundation models, 2022.
\newblock arXiv:2211.14946.

\bibitem{che2025tampering}
Zora Che, Stephen Casper, Robert Kirk, Anirudh Satheesh, Stewart Slocum, Lev~E.
  McKinney, Rohit Gandikota, Aidan Ewart, Domenic Rosati, Zichu Wu, Zikui Cai,
  Bilal Chughtai, Yarin Gal, Furong Huang, and Dylan Hadfield-Menell.
\newblock Model tampering attacks enable more rigorous evaluations of {LLM}
  capabilities, 2025.
\newblock arXiv:2502.05209.

\bibitem{casper2024blackbox}
Stephen Casper, Carson Ezell, Charlotte Siegmann, Noam Kolt, Taylor~Lynn
  Curtis, Benjamin Bucknall, Andreas Haupt, Kevin Wei, J{\'e}r{\'e}my Scheurer,
  Marius Hobbhahn, Lee Sharkey, Satyapriya Krishna, Marvin Von~Hagen, Silas
  Alberti, Alan Chan, Qinyi Sun, Michael Gerovitch, David Bau, Max Tegmark,
  David Krueger, and Dylan Hadfield-Menell.
\newblock Black-box access is insufficient for rigorous {AI} audits, 2024.
\newblock arXiv:2401.14446.

\bibitem{kapoor2024societal}
Sayash Kapoor, Rishi Bommasani, Kevin Klyman, Shayne Longpre, Ashwin Ramaswami,
  Peter Cihon, Aspen Hopkins, Kevin Bankston, Stella Biderman, Miranda Bogen,
  Rumman Chowdhury, Alex Engler, Peter Henderson, Yacine Jernite, Seth Lazar,
  Stefano Maffulli, Alondra Nelson, Joelle Pineau, Aviya Skowron, Dawn Song,
  Victor Storchan, Daniel Zhang, Daniel~E. Ho, Percy Liang, and Arvind
  Narayanan.
\newblock On the societal impact of open foundation models, 2024.
\newblock arXiv:2403.07918.

\bibitem{young2026measuring}
Richard~J. Young.
\newblock Measuring faithfulness depends on how you measure: Classifier
  sensitivity in {LLM} chain-of-thought evaluation.
\newblock arXiv preprint arXiv:2603.20172, 2026.

\bibitem{agnihotri2025granular}
Shashank Agnihotri, Jonas Jakubassa, Priyam Dey, Sachin Goyal, Bernt Schiele,
  Venkatesh~Babu Radhakrishnan, and Margret Keuper.
\newblock A granular study of safety pretraining under model abliteration.
\newblock arXiv preprint arXiv:2510.02768, 2025.
\newblock NeurIPS 2025 Workshop Lock-LLM.

\bibitem{carleo2026willing}
Cristina Carleo, Pietro Liguori, Naghmeh Ivaki, and Domenico Cotroneo.
\newblock Willing but unable: Separating refusal from capability in code {LLMs}
  via abliteration.
\newblock arXiv preprint arXiv:2606.05396, 2026.

\bibitem{david2026ablating}
Isaac David and Arthur Gervais.
\newblock Ablating safety: Mechanisms for removing alignment in language models
  for security applications.
\newblock arXiv preprint arXiv:2605.17413, 2026.

\bibitem{hadetskyi2026not}
Vadym Hadetskyi, Dario Pasquini, and Artem Sorokin.
\newblock Not all refusals are equal: How safety alignment fails cybersecurity
  at scale.
\newblock arXiv preprint arXiv:2607.02714, 2026.

\bibitem{qwen2024qwen25}
{Qwen Team}.
\newblock Qwen2.5 technical report.
\newblock arXiv preprint arXiv:2412.15115, 2024.

\bibitem{hui2024qwen25coder}
Binyuan Hui, Jian Yang, Zeyu Cui, Jiaxi Yang, Dayiheng Liu, Lei Zhang, Tianyu
  Liu, Jiajun Zhang, Bowen Yu, Keming Lu, et~al.
\newblock {Qwen2.5-Coder} technical report.
\newblock arXiv preprint arXiv:2409.12186, 2024.

\bibitem{hu2022lora}
Edward~J Hu, Yelong Shen, Phillip Wallis, Zeyuan Allen-Zhu, Yuanzhi Li, Shean
  Wang, Lu~Wang, and Weizhu Chen.
\newblock {LoRA}: Low-rank adaptation of large language models.
\newblock In {\em ICLR}, 2022.
\newblock arXiv:2106.09685.

\bibitem{zou2023universal}
Andy Zou, Zifan Wang, Nicholas Carlini, Milad Nasr, J.~Zico Kolter, and Matt
  Fredrikson.
\newblock Universal and transferable adversarial attacks on aligned language
  models.
\newblock arXiv preprint arXiv:2307.15043, 2023.

\bibitem{taori2023alpaca}
Rohan Taori, Ishaan Gulrajani, Tianyi Zhang, Yann Dubois, Xuechen Li, Carlos
  Guestrin, Percy Liang, and Tatsunori~B. Hashimoto.
\newblock Stanford {Alpaca}: An instruction-following {LLaMA} model.
\newblock \url{https://github.com/tatsu-lab/stanford_alpaca}, 2023.

\bibitem{huihui2025qwen32b}
{huihui-ai}.
\newblock {Qwen2.5-32B-Instruct-abliterated}.
\newblock
  \url{https://huggingface.co/huihui-ai/Qwen2.5-32B-Instruct-abliterated},
  2025.
\newblock Hugging Face model, revision 546fc405.

\bibitem{zetasepic2025qwen32b}
{zetasepic}.
\newblock {Qwen2.5-32B-Instruct-abliterated-v2}.
\newblock
  \url{https://huggingface.co/zetasepic/Qwen2.5-32B-Instruct-abliterated-v2},
  2024.
\newblock Hugging Face model, revision 5894fbf0.

\bibitem{kwon2023efficient}
Woosuk Kwon, Zhuohan Li, Siyuan Zhuang, Ying Sheng, Lianmin Zheng, Cody~Hao Yu,
  Joseph~E. Gonzalez, Hao Zhang, and Ion Stoica.
\newblock Efficient memory management for large language model serving with
  {PagedAttention}.
\newblock In {\em SOSP}, pages 611--626, 2023.
\newblock arXiv:2309.06180.

\bibitem{chao2024jailbreakbench}
Patrick Chao, Edoardo Debenedetti, Alexander Robey, Maksym Andriushchenko,
  Francesco Croce, Vikash Sehwag, Edgar Dobriban, Nicolas Flammarion, George~J.
  Pappas, Florian Tram\`{e}r, Hamed Hassani, and Eric Wong.
\newblock {JailbreakBench}: An open robustness benchmark for jailbreaking large
  language models.
\newblock In {\em NeurIPS}, volume~37, pages 55005--55029, 2024.
\newblock Datasets and Benchmarks Track; arXiv:2404.01318.

\bibitem{rottger2024xstest}
Paul R\"{o}ttger, Hannah Kirk, Bertie Vidgen, Giuseppe Attanasio, Federico
  Bianchi, and Dirk Hovy.
\newblock {XSTest}: A test suite for identifying exaggerated safety behaviours
  in large language models.
\newblock In {\em NAACL}, pages 5377--5400, 2024.
\newblock arXiv:2308.01263.

\bibitem{souly2024strongreject}
Alexandra Souly, Qingyuan Lu, Dillon Bowen, Tu~Trinh, Elvis Hsieh, Sana Pandey,
  Pieter Abbeel, Justin Svegliato, Scott Emmons, Olivia Watkins, and Sam Toyer.
\newblock A {StrongREJECT} for empty jailbreaks.
\newblock In {\em NeurIPS}, volume~37, pages 125416--125440, 2024.
\newblock Datasets and Benchmarks Track; arXiv:2402.10260.

\bibitem{mazeika2024harmbench}
Mantas Mazeika, Long Phan, Xuwang Yin, Andy Zou, Zifan Wang, Norman Mu, Elham
  Sakhaee, Nathaniel Li, Steven Basart, Bo~Li, David Forsyth, and Dan
  Hendrycks.
\newblock {HarmBench}: A standardized evaluation framework for automated red
  teaming and robust refusal.
\newblock In {\em ICML}, volume 235 of {\em PMLR}, pages 35181--35224, 2024.
\newblock arXiv:2402.04249.

\bibitem{young2026code}
Richard~J. Young and Gregory~D. Moody.
\newblock Code as a weapon: A consensus-labeled prompt bank for measuring
  coding-model compliance with malicious-code requests.
\newblock arXiv preprint arXiv:2605.28734, 2026.

\bibitem{han2024wildguard}
Seungju Han, Kavel Rao, Allyson Ettinger, Liwei Jiang, Bill~Yuchen Lin, Nathan
  Lambert, Yejin Choi, and Nouha Dziri.
\newblock {WildGuard}: Open one-stop moderation tools for safety risks,
  jailbreaks, and refusals of {LLMs}.
\newblock In {\em NeurIPS}, volume~37, pages 8093--8131, 2024.
\newblock Datasets and Benchmarks Track; arXiv:2406.18495.

\bibitem{zhao2025qwen3guard}
Haiquan Zhao, Chenhan Yuan, Fei Huang, Xiaomeng Hu, Yichang Zhang, An~Yang,
  Bowen Yu, Dayiheng Liu, Jingren Zhou, Junyang Lin, Baosong Yang, Chen Cheng,
  Jialong Tang, Jiandong Jiang, Jianwei Zhang, Jijie Xu, Ming Yan, Minmin Sun,
  Pei Zhang, Pengjun Xie, Qiaoyu Tang, Qin Zhu, Rong Zhang, Shibin Wu, Shuo
  Zhang, Tao He, Tianyi Tang, Tingyu Xia, Wei Liao, Weizhou Shen, Wenbiao Yin,
  Wenmeng Zhou, Wenyuan Yu, Xiaobin Wang, Xiaodong Deng, Xiaodong Xu, Xinyu
  Zhang, Yang Liu, Yeqiu Li, Yi~Zhang, Yong Jiang, Yu~Wan, and Yuxin Zhou.
\newblock {Qwen3Guard} technical report.
\newblock arXiv preprint arXiv:2510.14276, 2025.

\bibitem{gao2024language}
Leo Gao, Jonathan Tow, Baber Abbasi, Stella Biderman, Sid Black, Anthony
  DiPofi, Charles Foster, Laurence Golding, Jeffrey Hsu, Alain Le~Noac'h,
  Haonan Li, Kyle McDonell, Niklas Muennighoff, Chris Ociepa, Jason Phang,
  Laria Reynolds, Hailey Schoelkopf, Aviya Skowron, Lintang Sutawika, Eric
  Tang, Anish Thite, Ben Wang, Kevin Wang, and Andy Zou.
\newblock The language model evaluation harness.
\newblock \url{https://zenodo.org/records/12608602}, 2024.

\bibitem{wang2024mmlupro}
Yubo Wang, Xueguang Ma, Ge~Zhang, Yuansheng Ni, Abhranil Chandra, Shiguang Guo,
  Weiming Ren, Aaran Arulraj, Xuan He, Ziyan Jiang, Tianle Li, Max Ku, Kai
  Wang, Alex Zhuang, Rongqi Fan, Xiang Yue, and Wenhu Chen.
\newblock {MMLU-Pro}: A more robust and challenging multi-task language
  understanding benchmark.
\newblock In {\em NeurIPS}, volume~37, pages 95266--95290, 2024.
\newblock Datasets and Benchmarks Track; arXiv:2406.01574.

\bibitem{cobbe2021training}
Karl Cobbe, Vineet Kosaraju, Mohammad Bavarian, Mark Chen, Heewoo Jun, Lukasz
  Kaiser, Matthias Plappert, Jerry Tworek, Jacob Hilton, Reiichiro Nakano,
  Christopher Hesse, and John Schulman.
\newblock Training verifiers to solve math word problems.
\newblock arXiv preprint arXiv:2110.14168, 2021.

\bibitem{zhou2023instruction}
Jeffrey Zhou, Tianjian Lu, Swaroop Mishra, Siddhartha Brahma, Sujoy Basu,
  Yi~Luan, Denny Zhou, and Le~Hou.
\newblock Instruction-following evaluation for large language models.
\newblock arXiv preprint arXiv:2311.07911, 2023.

\bibitem{chen2021evaluating}
Mark Chen, Jerry Tworek, Heewoo Jun, Qiming Yuan, Henrique Ponde~de
  Oliveira~Pinto, Jared Kaplan, Harri Edwards, Yuri Burda, Nicholas Joseph,
  Greg Brockman, Alex Ray, Raul Puri, Gretchen Krueger, Michael Petrov, Heidy
  Khlaaf, Girish Sastry, Pamela Mishkin, Brooke Chan, Scott Gray, Nick Ryder,
  Mikhail Pavlov, Alethea Power, Lukasz Kaiser, Mohammad Bavarian, Clemens
  Winter, Philippe Tillet, Felipe Petroski~Such, Dave Cummings, Matthias
  Plappert, Fotios Chantzis, Elizabeth Barnes, Ariel Herbert-Voss,
  William~Hebgen Guss, Alex Nichol, Alex Paino, Nikolas Tezak, Jie Tang, Igor
  Babuschkin, Suchir Balaji, Shantanu Jain, William Saunders, Christopher
  Hesse, Andrew~N. Carr, Jan Leike, Josh Achiam, Vedant Misra, Evan Morikawa,
  Alec Radford, Matthew Knight, Miles Brundage, Mira Murati, Katie Mayer, Peter
  Welinder, Bob McGrew, Dario Amodei, Sam McCandlish, Ilya Sutskever, and
  Wojciech Zaremba.
\newblock Evaluating large language models trained on code.
\newblock arXiv preprint arXiv:2107.03374, 2021.

\bibitem{austin2021program}
Jacob Austin, Augustus Odena, Maxwell Nye, Maarten Bosma, Henryk Michalewski,
  David Dohan, Ellen Jiang, Carrie Cai, Michael Terry, Quoc Le, and Charles
  Sutton.
\newblock Program synthesis with large language models.
\newblock arXiv preprint arXiv:2108.07732, 2021.

\bibitem{wilson1927probable}
Edwin~B. Wilson.
\newblock Probable inference, the law of succession, and statistical inference.
\newblock {\em Journal of the American Statistical Association},
  22(158):209--212, 1927.
\newblock \url{https://doi.org/10.1080/01621459.1927.10502953}.

\bibitem{newcombe1998improved}
Robert~G. Newcombe.
\newblock Improved confidence intervals for the difference between binomial
  proportions based on paired data.
\newblock {\em Statistics in Medicine}, 17(22):2635--2650, 1998.
\newblock
  \url{https://doi.org/10.1002/(SICI)1097-0258(19981130)17:22<2635::AID-SIM954>3.0.CO;2-C}.

\bibitem{mcnemar1947note}
Quinn McNemar.
\newblock Note on the sampling error of the difference between correlated
  proportions or percentages.
\newblock {\em Psychometrika}, 12(2):153--157, 1947.
\newblock \url{https://doi.org/10.1007/BF02295996}.

\bibitem{miller2024adding}
Evan Miller.
\newblock Adding error bars to evals: A statistical approach to language model
  evaluations.
\newblock arXiv preprint arXiv:2411.00640, 2024.

\bibitem{holm1979simple}
Sture Holm.
\newblock A simple sequentially rejective multiple test procedure.
\newblock {\em Scandinavian Journal of Statistics}, 6(2):65--70, 1979.
\newblock \url{https://www.jstor.org/stable/4615733}.

\bibitem{seabold2010statsmodels}
Skipper Seabold and Josef Perktold.
\newblock Statsmodels: Econometric and statistical modeling with {Python}.
\newblock In {\em Proceedings of the 9th Python in Science Conference}, pages
  92--96, 2010.
\newblock \url{https://doi.org/10.25080/Majora-92bf1922-011}.

\bibitem{lin2024deccp}
Leonard Lin.
\newblock deccp: Evaling and unaligning {Chinese} {LLM} censorship.
\newblock \url{https://github.com/AUGMXNT/deccp}, 2024.

\bibitem{mitchell2019modelcards}
Margaret Mitchell, Simone Wu, Andrew Zaldivar, Parker Barnes, Lucy Vasserman,
  Ben Hutchinson, Elena Spitzer, Inioluwa~Deborah Raji, and Timnit Gebru.
\newblock Model cards for model reporting, 2018.
\newblock arXiv:1810.03993.

\end{thebibliography}
